\documentclass[12pt, a4paper]{article}

\usepackage[utf8]{inputenc}
\usepackage[left=2cm, right=2cm, top=2cm, bottom=2cm]{geometry}
\usepackage{titling}
\usepackage{graphicx}
\usepackage{lineno}

\usepackage{parskip} %

\newcommand{\subtitle}[1]{%
  \posttitle{%
    \par\end{center}
    \begin{center}\Large#1\end{center}
    \vskip0.5em}%
}

\usepackage{titling}
\usepackage[utf8]{inputenc}
\usepackage{setspace}

\usepackage[sort&compress]{natbib}
\usepackage{rotating}
\usepackage{bbm}
\usepackage{latexsym}

\usepackage{verbatim}

\usepackage{clipboard}

\usepackage{xr-hyper}
\newclipboard{output-maincb}

\usepackage{algorithm}
\usepackage{algpseudocode}

\usepackage{xcolor}

\usepackage{amsmath,amssymb,mathtools}
\usepackage{bbm}
\usepackage{xfrac}
\usepackage{wrapfig}
\usepackage{float}
\usepackage{caption}   %

\usepackage{placeins}

\usepackage{amsthm}

\usepackage[colorlinks]{hyperref}

\definecolor{mygrey}{RGB}{125, 125, 125}
\definecolor{mygrey2}{RGB}{100, 100, 100}
\definecolor{mygreen}{RGB}{0, 120, 0}
\definecolor{myred}{RGB}{120, 0, 0}
\definecolor{myblue}{RGB}{0, 0, 120}

\definecolor{RNNcolor}{RGB}{191, 100, 33}
\definecolor{CPcolor}{RGB}{125,142,181}
\definecolor{IDcolor}{RGB}{59, 73, 109}

\hypersetup{
    colorlinks,
    linkcolor={red!50!black},
    citecolor={mygrey2},
    urlcolor={blue!80!black}
}

\usepackage{pifont}%

\usepackage{setspace}

\newcommand{\appropto}{\mathrel{\vcenter{
  \offinterlineskip\halign{\hfil$##$\cr
    \propto\cr\noalign{\kern2pt}\sim\cr\noalign{\kern-2pt}}}}}

\usepackage{pgfplotstable}
\usepackage{booktabs}
\pgfplotsset{compat=1.18}

\title{Unsupervised Discovery of Individual Differences with Neural Networks\vspace{0.2cm}}

\author{Marvin Mathony$^{1,*}$, Alireza Modirshanechi$^{1,2,3, \dagger}$, and Eric Schulz$^{1, \dagger}$\vspace{0.2cm}}
\date{\vspace{-1cm}}

\begin{document}

\maketitle
\begin{center}
\small{$^1$ Helmholtz Munich, Munich, Germany}\\
\small{$^2$ Max Planck Institute for Biological Cybernetics, Tübingen, Germany}\\
\small{$^3$ University of Göttingen, Göttingen, Germany}\\
\small{$^*$ Corresponding author: marvin.mathony@helmholtz-munich.de}\\
\small{$^\dagger$ Equal contribution}
\end{center}
\vspace{0.5cm}

\begin{abstract}
The chief aim of many behavioural studies is to characterize individual differences from behaviour. Yet reliably disentangling the person from the situation remains difficult. Theory-driven cognitive models are interpretable but less predictive; neural network models predict well but entangle person and situation. We introduce the Disentangled Individual Variation Architecture (DIVA), in which one recurrent neural network (RNN) infers stable participant-specific representations and another implements a decision policy shared across participants. DIVA approaches the predictive accuracy of standard RNNs, while its interpretable representations track ground-truth individual differences, are disentangled from task variables, and carry diagnostic information in a clinical sample. Integrating information across three reward-learning tasks, DIVA uncovers, without supervision, a latent dimension linking exploration and exploitation to working-memory capacity, while unconstrained RNNs show no such integration. By separating the person from the situation, DIVA offers a scalable approach to computational phenotyping in psychology, neuroscience, and psychiatry.
\end{abstract}

\newpage
\section*{Introduction}
People contain multitudes. The same person may explore in one environment but exploit in another, or persevere after one setback yet pivot after the next. Viewed in isolation, such choices can seem erratic. Viewed together, they reveal a coherent individual profile. This poses a central challenge for the behavioural sciences: how can we recover stable phenotypes from complex behaviour that varies with context and time? 

Computational approaches to this challenge have coalesced around two paradigms: theory-driven cognitive models and predictively powerful neural networks.

Theory-driven cognitive models formalize psychological hypotheses as algorithms with interpretable parameters, such as a learning rate that determines how quickly a person updates their beliefs in response to new observations~\cite{wilson2019ten}. Fitted to each participant's behaviour, these parameters are often treated as phenotypes reflecting the latent mechanisms underlying individual behaviour~\cite{patzelt2018computational, huys2021advances}, and have been linked to age, neural activity, and psychiatric traits~\cite{christakou2013neural, huys2013mapping}. However, robust and generalizable phenotypes based on such parameters have proved elusive~\cite{patzelt2018computational, schurr2024dynamic, huys2021advances, eckstein2021reinforcement, eckstein2022interpretation}, and recent work has even questioned whether these parameters can be reliably identified~\cite{gershman2016empirical, eckstein2021reinforcement} or support the interpretations assumed when the models were designed~\cite{eckstein2022interpretation, witte_model-based_2025}. Both concerns are compounded by the way these models reduce human complexity to a small set of pre-selected dimensions rooted in psychological hypotheses, which risks misspecifying the mechanisms that generate behaviour~\cite{eckstein2026hybrid, binz2025foundation, miller2023cognitive}.

Neural networks, by contrast, learn rich behavioural regularities directly from data and routinely outperform handcrafted, theory-driven models in predictive accuracy~\cite{peterson2021using, ji2025discovering, song2021using}. However, this predictive power comes at the cost of interpretability: the cognitive mechanisms behind the predictions usually remain opaque~\cite{agrawal2020scaling, reichman2024machine, miller2023cognitive, eckstein2026hybrid}. Individual differences are a case in point. Sequential models such as recurrent neural networks (RNNs) can adapt to idiosyncratic behaviour implicitly~\cite{katahira2025excessive}, for example by using a participant's past choices to infer how quickly they learn. In doing so, RNNs entangle stable properties of the individual (e.g., their learning rate) with properties of the context in which behaviour is measured (e.g., the environment's average reward), because behavioural data alone cannot dissociate these sources of variance (the \textit{entanglement problem}; \autoref{fig:overview}a). In short, neural networks exploit individual differences to forecast behaviour but fail to represent them in a form that can be isolated, compared across people, integrated across tasks, or mapped onto clinical and psychological traits.

We introduce the Disentangled Individual Variation Architecture (DIVA), which retains the flexibility and predictive power of RNNs while explicitly representing individual differences, conceptually analogous to cognitive-model parameters. DIVA assumes that each participant is characterized by context-independent features and that all participants' behaviour in a given task follows a shared policy conditioned on these features. Two separate RNNs implement this structure (\autoref{fig:overview}b). The \emph{Individual Differences RNN} (IDRNN) infers a participant-specific representation of these features from the participant's behavioural history; the \emph{Common Process RNN} (CPRNN) implements the shared policy, which captures the common behavioural processes (e.g., a shared learning rule) that predict the behavior based on both the participant-specific features provided by IDRNN (e.g., capturing the learning rate) and the context in which behaviour is measured (e.g., task reward statistics inferred from the behavioural history). This architectural division gives stable individual differences an explicit representational locus, leaving the shared policy free to model task dynamics and common behavioural tendencies. Importantly, because this representation is not tied to any one environment, evidence about a person can be integrated across tasks.

Evaluated across several reinforcement-learning datasets, spanning diverse tasks and clinical and non-clinical populations, DIVA matches the predictive power of the best available models, isolates person-specific variance from environmental dynamics, and recovers more diagnostic signal than alternative approaches. Crucially, person-specific simulations from DIVA predict individual participants' behaviour in held-out tasks. Lastly, integrating information across contexts and entirely unsupervised, DIVA robustly discovers a single latent axis that links higher working-memory capacity to exploitation and lower working-memory capacity to exploration, a pattern that does not emerge in unconstrained neural networks. Taken together, these results establish a general framework for recovering stable, transferable behavioural phenotypes without sacrificing the expressive power of modern neural networks.

\begin{figure}[b!]
    \centering \includegraphics[width=\textwidth,height=0.92\textheight,keepaspectratio]{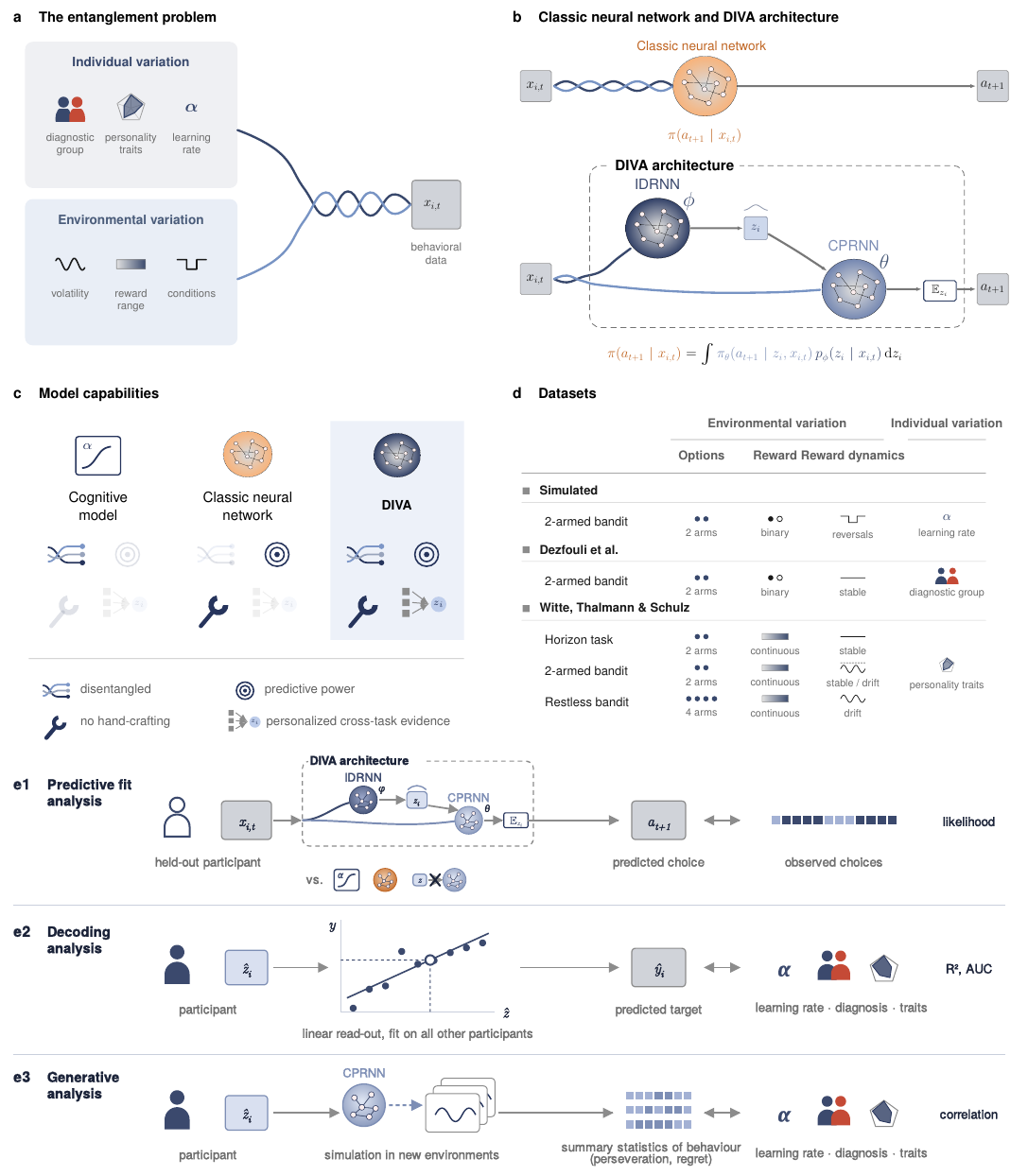}
    \singlespacing  \caption{ \footnotesize
    (Legend on the following page.)}
    \label{fig:overview}
\end{figure}
\begin{figure}[t!]
    \ContinuedFloat
    \singlespacing  \caption{ \footnotesize
    (Figure on the previous page)
    \textbf{DIVA retains the flexibility of RNNs while explicitly representing individual differences.} 
    \textbf{a}. Behavioural data is contingent on the way we measure it. Observed behaviour is not a function of only an individual's constitution, such as mental health, personality traits, or how fast the person integrates information. It is also influenced by the environmental dynamics that the individual experiences, such as the reward distribution and its dynamics over time. Behavioural data alone does not differentiate these two sources of variance. 
    \textbf{b}. The classic neural network models of behaviour directly learn the left side of \autoref{eq:latent_policy} and have no mechanism to disentangle the different sources of variance. DIVA uses the decomposition in \autoref{eq:latent_policy} to separate information about participants from information about context: It explicitly models between-subject variance in one network (IDRNN) and shared influences on behaviour (e.g., environmental condition, shared cognitive mechanisms) in another network (CPRNN; see \nameref{sec:methods}). 
    \textbf{c}. Overview of capabilities of different model classes used to model behaviour. Only DIVA simultaneously provides disentangled representations, predictive power, and the ability to model subject-specific representations informed across different tasks, with no need for handcrafting. 
    \textbf{d}. We test DIVA across 5 reward-learning tasks. These tasks have been chosen to cover broad environmental variation (e.g., different reward dynamics or numbers of actions) as well as individual variation (e.g., existence of mental health diagnosis or different personality traits). The Witte, Thalmann,$\And$Schulz dataset furthermore enables modelling behavioural data of the same participants across three tasks. \textbf{e}. The same model analyses are run across all datasets. \textbf{e1}. We compare all models' predictive performance on held-out participants based on negative log-likelihood (NLL). NLL of hierarchically fitted cognitive models is obtained by marginalizing over parameter values under the group prior fitted to the training set (see \nameref{sec:methods}). \textbf{e2}. After fitting, we obtain subject-specific representations $\hat{z}_i$ from DIVA and temporal averages of RNN hidden states $h_i$. To investigate representation quality, we train linear regressions from $\hat{z}$ or $h$ to variables describing the (simulated) participants. These differ from dataset to dataset (learning rate/mental health diagnosis/personality trait). All reported results are based on participants held out while fitting the regression. \textbf{e3} Conditioning on $\hat{z}$ allows to simulate subject-specific behaviour from DIVA. We use this to investigate the causal influence $\hat{z}$ has on DIVA's policy. We simulate from the population distribution of $\hat{z}$ and investigate whether the resulting behavioural variance is reflective of the distribution of other variables describing the individuals (learning rate/mental health diagnosis/behaviour in held-out tasks).
    }
\end{figure}

\section*{Results}
\newcommand{\CPRNN}{CPRNN}
\newcommand{\IDRNN}{IDRNN}

Computational phenotyping with theory-driven cognitive models starts from a shared model of learning and decision-making and captures individual differences through participant-specific parameters. 
These parameters provide interpretable descriptions of individual differences. %
Here, we develop a framework to generalize the analysis of individual differences to neural network models.

Consider the problem of choosing a restaurant for lunch. It is reasonable to assume that your previous experience of visiting different restaurants influences your decision on which restaurant to choose next. Modelling approaches to learning and decision making thus integrate past behaviour to predict future behaviour. Learning to predict the next choice at the time point $t$ therefore requires estimating the probability $\pi(a_{t+1} \mid x_t)$ of the next action $a_{t+1}$ based on past behavior $x_t$. In the example above, $a_{t+1}$ is your next restaurant choice and $x_t$ represents your past restaurant choices and how much you liked them. Characterizing $\pi(a_{t+1} \mid x_t)$ across different tasks and domains is one of the main goals of computational cognitive science.

In the laboratory, this problem is commonly studied using multi-armed bandit tasks, where each arm corresponds to a restaurant and delivers rewards at an unknown rate. The predominant approach to investigate behaviour in such tasks is to use handcrafted, symbolic models to describe $\pi(a_{t+1} \mid x_t)$. 
The canonical modelling approach to this is Q-learning, which pre-defines a common mechanism (value updating and action selection), while allowing \textit{unobserved} latent variables, like the learning rate, to vary across individuals. In our restaurant example, this translates to the hypothesis that all people update the value they assign to a given restaurant based on the same mechanism (the difference between predicted and obtained value), but differ in the weight they give to the new information after their most recent visit (learning rate). Formally, in cognitive modelling, we specify $\pi(a_{t+1} \mid z_i, x_t)$ explicitly to predict the next action $a_{t+1}$ of participant $i$ based on \textit{both} their past behavior $x_t$ and their learning rate $z_i$, where $z_i$ is then fitted to the participant's behaviour. 
Neural network models, by contrast, often learn $\pi(a_{t+1} \mid x_t)$ directly from data, without explicitly conditioning on $z_i$~\cite{katahira2025excessive, miller2023cognitive, binz2025foundation, eckstein2026hybrid}.

To make the connection between the two modelling approaches concrete, we focus on RNN models of behaviour, although our theoretical results extend to other sequence models, such as transformers~\cite{vaswani2017attention}.
Our framework builds on decomposing the RNN prediction target as
\begin{equation}
\label{eq:latent_policy}
\textcolor{RNNcolor}{\underbrace{\pi(a_{t+1} \mid x_t)}_{\text{RNN target}}}
= 
\underbrace{
\int 
\textcolor{CPcolor}{\underbrace{\pi(a_{t+1} \mid z, x_t)}_{\text{common process}}}
\;
\textcolor{IDcolor}{\underbrace{p(z \mid x_t)}_{\text{adaptive ID inference}}}
\, dz,
}_{\text{integrating over all possible IDs}}
\end{equation}
where ID stands for identity. This demonstrates that successful training of RNNs to directly approximate \textcolor{RNNcolor}{$\pi(a_{t+1} \mid x_t)$} results in an \textit{implicit} inference of individual differences \textcolor{IDcolor}{$p(z \mid x_t)$} together with the common behavioural algorithm \textcolor{CPcolor}{$\pi(a_{t+1} \mid z, x_t)$}. Translated into our restaurant example, predicting your next restaurant choice (\textcolor{RNNcolor}{RNN target}) requires the network to (i) implicitly infer how much weight you, as an individual, assign to new information from your last visit (\textcolor{IDcolor}{ID inference}) and (ii) apply that inference within a general account of how people update restaurant values (\textcolor{CPcolor}{common process}). Because both the shared mechanism and individual variation are learned directly from data rather than fixed by hand, neural networks can uncover behavioural mechanisms that handcrafted models miss~\cite{eckstein2026hybrid, ji2025discovering, peterson2021using}.
This formalization explains why RNNs implicitly capture individual differences without architectural modifications~\cite{katahira2025excessive}.
However, because RNNs encode computations within distributed, entangled representations, they never isolate shared mechanisms from individual variation. As a result, standard RNNs offer no direct way to extract, compare, or test between-subject variance, leaving a core question of cognitive science out of reach.

Using \autoref{eq:latent_policy} as a blueprint, we built the Disentangled Individual Variation Architecture (DIVA), which decomposes modelling the common process and adaptive ID inference into separate networks, explicitly conditioning the common policy process on the unobserved individual-specific latent variable $z_i$. This way, although we do not have to handcraft the model's mechanism, we can extract an explicit, participant-specific representation. In the lunch choice example, we could learn the mechanism with which people generally update their value estimates of restaurants from data, rather than predetermining it as Q-learning, while still obtaining explicit information on how people differ in this mechanism.

\subsection*{DIVA separates shared and individual-specific processes}

To explicitly model individual differences, DIVA uses two distinct neural networks to represent the common process and adaptive ID inference in \autoref{eq:latent_policy} (\autoref{fig:overview}b).
The first network (\CPRNN{}; parameterized by $\theta$) captures the shared policy $\pi_\theta(a_{t+1} \mid z, x_t)$, while receiving the participant-specific representation $z_i$ as input. For example, if there were a mechanism that describes people's general restaurant choices better than reward prediction error, CPRNN could learn this. In predicting the next choice of a given individual, it not only considers this discovered general mechanism, but also nuances in this mechanism, characteristic of that specific person.
The second network (\IDRNN{}; parameterized by $\phi$), in turn, infers these nuances $z_i$ based on the history $x_t$, learning $p_\phi(z \mid x_t)$. Then, we use the two networks together to evaluate $\pi(a_{t+1} \mid x_t)$ via sampling (approximating the integral in \autoref{eq:latent_policy}). The training procedure rests on the assumption that $z_i$ is stable across trials, analogous to a fixed participant-sepicific learning rate in Q-learning. We hence use a two-step procedure (\nameref{sec:methods}), with the first step consisting of learning the common process (CPRNN) together with a stable participant representation and the second step consisting of distilling the participant representation into a second network (IDRNN). The second step provides a network that has learned how to infer participant-specific representations and can make this inference adaptively, outside of training. This is what enables DIVA to infer representations of held-out participants. Because \IDRNN{} integrates information across time to infer participant-specific representations, its final latent estimate provides a posterior estimate of participant identity in terms of their behavioural phenotype.

Theoretically, the two-network architecture of DIVA (\autoref{fig:overview}b) should enable (i) predicting behaviour more accurately than theory-driven cognitive models, ideally approaching standard unconstrained RNNs, and (ii) unsupervised discovery of phenotypes that support interpretable inferences about participants' cognitive mechanisms (\autoref{fig:overview}c). To test whether these hold in practice, we tested DIVA across three datasets (\autoref{fig:overview}d): a simulation study with access to ground-truth individual differences (Simulation), a publicly available two-armed bandit experiment with mental health diagnoses of participants (Dezfouli et al.~\cite{dezfouli2019models}), and a second publicly available dataset comprising personality trait, working-memory capacity and behavioural data from the same participants in three decision-making studies (Witte et al.~\cite{witte_model-based_2025}). 

For each dataset, we evaluated DIVA according to three criteria. First, we evaluated its \textit{predictive performance} on \emph{held-out} participants. Second, we evaluated the \textit{representation quality} of its discovered individual differences by comparing them against either the ground truth (for the simulation study), the participants' mental health diagnoses (for the Dezfouli et al. dataset), or the participants' personality traits and working-memory capacity (for the Witte et al. dataset). Third, we evaluated the representations generatively, asking whether conditioning DIVA on a participant-specific representation $z$ produces \textit{simulated behaviour characteristic} of that individual. %

\subsection*{Recovering known individual differences from simulated data}

We first tested DIVA on synthetic data with known ground-truth individual differences. For this, we used a reversal bandit task in which simulated agents can choose between two arms and receive reward with probability $p_{option}$, while the reward rates reverse after a fixed amount of time~\cite{horvath2021human, cools2002defining, behrens2007learning, bartolo2020prefrontal}. Because agents choose repeatedly between the two options, collecting rewards requires attending to both the choice and reward history. Analyzing such behavioural data enables insights into, e.g., how quickly decision makers integrate reward information, a characteristic extensively studied in humans and commonly captured by a learning rate parameter in Q-learning models\cite{palminteri2016computational, nussenbaum2019reinforcement}. 

Building upon this literature, we created a synthetic dataset by repeatedly simulating a Q-learning algorithm (200 simulation runs, 200 trials each). We treated each run as a hypothetical participant and systematically varied the learning rate across runs to generate known individual differences (\nameref{sec:methods}). Additionally, to emphasize the entanglement problem (\autoref{fig:overview}a), we designed the task such that individual differences are not the only systematic source of variance. 
We randomly assigned each simulated participant to one of three environment conditions that varied in how discriminable the two options were (the difference in their reward probabilities) and how much reward was available overall in the environment (the sum of their reward probabilities); see \nameref{sec:methods} for details and~\cite{modirshanechi2025novelty} for similar experimental manipulations.

We compared DIVA against several models that differed across two dimensions: (i) whether they were neural networks or classic cognitive models and (ii) whether they captured individual differences. We considered two alternative neural network models: 1. a classic RNN that only implicitly accounts for individual differences (same as \autoref{fig:overview}b, top).
2. an ablation of DIVA that is blind to individual differences; this was obtained by only using the CPRNN component and silencing the ID output of IDRNN (\nameref{sec:methods}).
Additionally, we considered two cognitive models: the best available model, which for the simulated data is the generative model itself (forgetful Q-learning), and a simplified variant of it (Q-learning without forgetting; `best' and `simplified' prefixes in all figures; see \nameref{sec:methods}). The latter was included to demonstrate the risks involved in handpicking cognitive models for the task at hand, an aspect in the modelling pipeline that is bottlenecked by expertise and exposure of the researcher~\cite{rmus2026generating, eltetHo2026atlas, kasenberg2026ai, jagadish2026closing}.
In addition, we considered two versions of each cognitive model: one that assumed a single set of parameters shared across participants (\textit{common-process}) and a more flexible version that allowed the model parameters to vary across participants, inferred using hierarchical Bayesian inference (see \nameref{sec:methods}). The two versions are specified by suffixes CP and hier., respectively, in all figures.

\begin{figure}%
    \centering 
    \includegraphics[width=\textwidth]{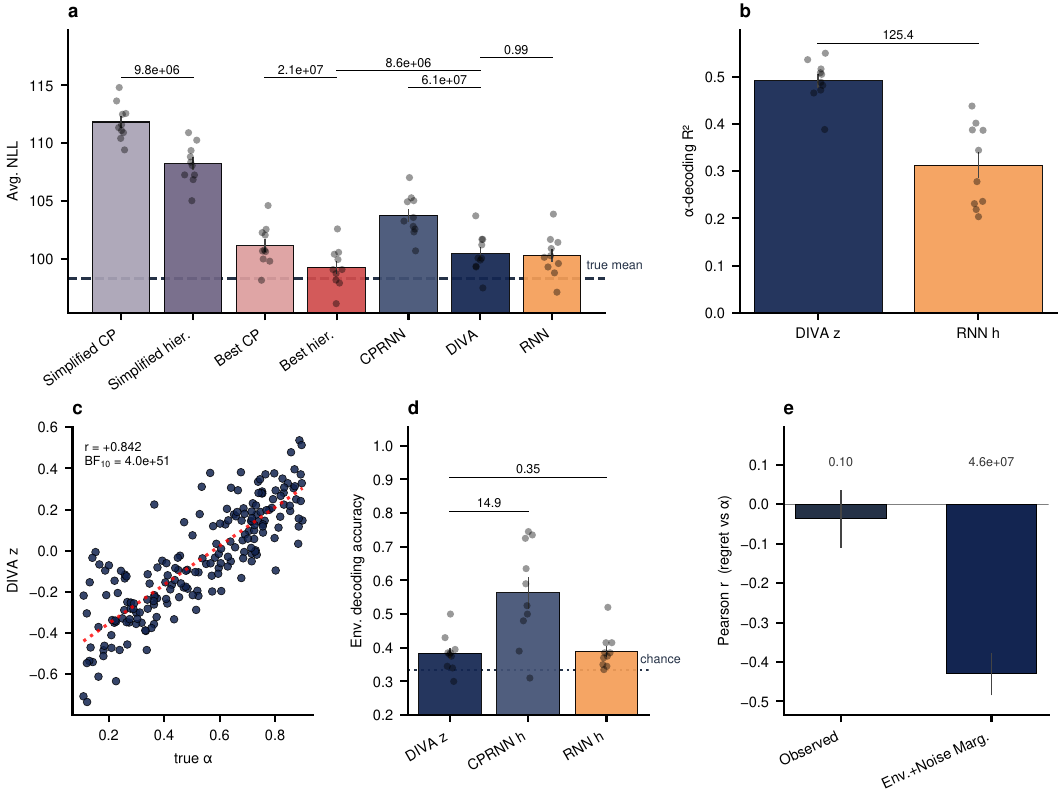}
    \vspace{-1.2cm}
    \singlespacing 
    \caption{\footnotesize \textbf{DIVA recovers learning-rate parameters from simulated bandit behaviour.}
    We built a synthetic dataset by simulating 200 forgetful Q-learning agents, each with a different learning rate, for 200 trials in a two-armed reversal-bandit task (\nameref{sec:methods}).
    We repeated all our analyses for 10 independently simulated datasets: in \textbf{a}, \textbf{b} and \textbf{d}, dots show individual datasets (each averaged over simulated participants), bars represent the mean, and error bars the s.e.m.\ across datasets; numbers indicate JZS Bayes factors ($\mathrm{BF}_{10}$) on
    paired $t$-statistics across datasets; all test statistics are reported in Supplementary Table~S3. 
    \textbf{a}. Held-out negative log-likelihood (NLL) summed over 200 trials, averaged per dataset over simulated participants. The cognitive model from which we generated the data is refitted hierarchically on its own data (Best hier.). The dashed line represents NLL of the generative model under its ground-truth parameters. See \nameref{sec:methods} for details on the cognitive models. \textbf{b}. Decoding $R^2$ of true $\alpha$ from per-participant one-dimensional $z$ (DIVA; $d_z = 1$) or time-averaged hidden state $h$ (RNN). RNN representations are dimension-matched to DIVA $z$ dimension (the choice of $d_z$ is examined in Supplementary Figure~S9).
    \textbf{c}. DIVA latent $z$ versus true $\alpha$ for one representative dataset (the one whose correlation is closest to the median of the ten; $n = 200$ simulated participants), using that dataset's canonical single model (see \nameref{sec:methods}). The dotted line shows least-squares fit. The reported correlation is Pearson $r$ with its $\mathrm{BF}_{10}$ ($p < 0.001$).
    \textbf{d}. Cross-validated decoding of the environmental condition from the DIVA latent $z$, the
    common-process RNN hidden state and the classic RNN hidden state. With three environmental conditions, chance is 1/3 (indicated by dotted line).
    The DIVA latent stays near chance, confirming that DIVA does not model variance shared between individuals. Instead, this information is contained in the model designed to model variance common to all subjects, CPRNN.
    \textbf{e}. We use the fitted participant-specific $\hat{z}_i$ values to simulate individuals' behaviour. 
    For each individual $i$, we simulated CPRNN conditioned on $\hat{z}_i$ in 100 environments sampled from the environmental generative distribution. For each simulation, we used different random seeds. The purpose of this was to counteract the entanglement problem and observe an individual's behaviour across many contexts. Error bars represent s.d.\ of the bootstrap distribution of $r$ ($B = 2{,}000$ participant resamples); numbers above bars represent $\mathrm{BF}_{10}$ for the correlation ($p = 0.60$ and $< 0.001$). 
    }
    \label{fig:synth}
\end{figure}

First, we asked whether explicit representation of individual differences in DIVA was needed to explain the data well (\autoref{fig:overview}e1): DIVA (with one-dimensional participant-specific representations, $z$; see Supplementary Figure S10 for analyses of the $z$ dimensionality $d_z$) predicted held-out simulated participants' choices substantially better than any model that did not, implicitly or explicitly, account for individual differences, i.e., the CPRNN ablation of DIVA as well as the CP cognitive models (\autoref{fig:synth}a; exact test statistics for all comparisons are listed in Supplementary Table~S3). This indicates that the adaptive inference of individual differences by IDRNN is necessary for DIVA to accurately predict behaviour.
Furthermore, DIVA's held-out likelihood ($100.4 \pm 0.5$ summed NLL per participant, mean $\pm$ s.e.m. across datasets) was statistically indistinguishable from the classic RNN ($100.3 \pm 0.6$), and both RNNs approached the hierarchical fit of the true generative model ($99.3 \pm 0.6$) as well as the true data-generating model bound ($98.3$). 
This empirically validates our two-step training procedure and sampling-based implementation of the theoretical decomposition in \autoref{eq:latent_policy}: DIVA retains the flexibility of RNNs in predicting behaviour.

Second, we asked whether DIVA's representations of individual differences carried meaningful information about the data-generating process (\autoref{fig:overview}e2). To evaluate this, we compared DIVA's participant-specific representations, $z_i$, with the time-averaged RNN's hidden state, $h$ (after matching their dimensionality; see \nameref{sec:methods}). Although DIVA and RNN predicted behaviour equally well, DIVA's representation $z$ tracked the true learning rate of held-out agents (leave-one-out decoding $R^{2} = 0.49 \pm 0.01$, mean $\pm$ s.e.m. across datasets) substantially better than the RNN's hidden state $h$ ($R^{2} = 0.31 \pm 0.03$; \autoref{fig:synth}b). Furthermore, $z$ was near-linearly related to $\alpha$ (across the ten datasets $|r| = 0.84 \pm 0.01$, mean $\pm$ s.e.m., range $0.77$--$0.87$; \autoref{fig:synth}c). 
This indicates that DIVA successfully discovers ground-truth individual differences without supervision.
To further test whether DIVA's dual architecture addresses the entanglement problem, in \autoref{fig:overview}a, we asked whether DIVA's $z$ carries any information about the environment conditions assigned to different participants (\nameref{sec:methods}).
Environment decoding from DIVA's $z$ was near chance (accuracy $0.38 \pm 0.02$ vs. chance $1/3$) and no better than the matched RNN's h ($0.39 \pm 0.02$), whereas the hidden state of CPRNN encoded the environment strongly ($0.56 \pm 0.05$; \autoref{fig:synth}d). 
This empirically validates that DIVA's dual architecture successfully disentangles who the agent is from what task it happened to face into separate networks.

Third, we asked whether DIVA's representations of individual differences have a meaningful causal influence on its behavioural policy (\autoref{fig:overview}e3). 
Specifically, if $z$ captures individual differences in learning rates, intervening on $z$ should cause a corresponding change to CPRNN's learning policy. 
If so, we can use DIVA to re-simulate each participant's behaviour and characterize the behavioural consequences of individual differences independently of the original task context.
To illustrate this, we consider a simple question: `How does learning rate influence regret?', with regret defined as the difference between the maximum possible average reward and the average reward obtained\cite{sutton1998reinforcement}. 
Naively correlating the learning rate with the observed regret suggests no relationship ($r = -0.04 \pm 0.07$; $\pm$ denotes bootstrapping s.d.; \autoref{fig:synth}e, `Observed').
However, this is merely another consequence of the entanglement problem (\autoref{fig:overview}a), as environmental conditions strongly influence regret and overshadow the effect of the learning rate.
To show that DIVA's dual architecture can address this issue, for each simulated participant, we repeatedly re-simulated DIVA across all environmental conditions and averaged the resulting regret. 
The across-condition averaged regret showed a large negative correlation with the underlying learning rates ($r = -0.43 \pm 0.05$; \autoref{fig:synth}e, `Env.+Noise Marg.'): lower learning rates slow down adaptation to reward reversals, thereby increasing regret.
This shows that DIVA's participant-specific generative process can reveal behavioural consequences of individual differences that are obscured by environmental variation in the original observations.

Taken together, our simulation results empirically confirm that DIVA successfully addresses the entanglement problem, while retaining the predictive accuracy of standard RNNs.

\subsection*{Individual differences in a clinical dataset} 

To test whether our simulation results generalised to real human data, we analyzed the dataset of Dezfouli et al.\cite{dezfouli2019models} in which 101
participants played 12 blocks of a two-armed bandit. Participants were recruited from mental health clinics and assigned into corresponding experimental groups (34 healthy, 34 with depression, 33 with bipolar disorder), enabling us to ask whether this diagnosis is reflected in behaviour and, if so, whether DIVA's participant-specific representations discover this structure in an unsupervised manner. 

\begin{figure}[t]
  \centering
  \includegraphics[width=\linewidth]{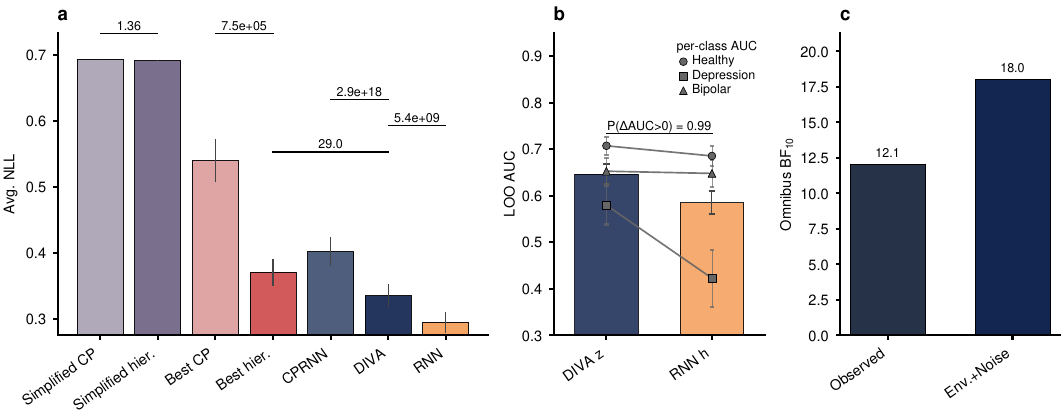}
  \caption{\footnotesize \textbf{DIVA representations capture diagnostic structure in bandit task.}
  \textbf{(a)}~Per-trial negative log-likelihood of held-out participants' choices. Error bars indicate s.e.m. across participants. Numbers are JZS Bayes factors ($\mathrm{BF}_{10}$) on paired $t$-statistics across participants (exact statistics in Supplementary Table~S3).
  \textbf{(b)}~We decode diagnosis from the eight-dimensional ($d_z = 8$) latent representations of DIVA ($z$) and the RNN's hidden state ($h$), projected to the same dimensionality (Supplementary Figure~S9 for other $d_z$). 
  Bars show the averaged one-vs-rest Area Under the Curve (AUC) for the three mental health groups. The logistic regression model was fit via leave-one-out (LOO) cross validation (see \nameref{sec:methods}). Error bars are the SD across resamples. Both models' AUC values lie above chance (95\% percentile intervals $[0.595, 0.678]$ and $[0.532, 0.620]$). Grey markers represent the per-class one-vs-rest AUC. DIVA's AUC is higher than the RNN's in 99\% of paired resamples (exceedance probability $P(\Delta\mathrm{AUC} > 0) = 0.99$, with a 95\% percentile interval of the difference of $[0.010, 0.113]$).
  \textbf{(c)}~We used ANOVA to test whether perseverance could be predicted from the mental health diagnosis. Here, we quantify the evidence for a difference of group means as a Bayes factor computed from the BIC difference between a model assuming one shared mean for all mental health groups and a model assuming separate means ($n = 101$; one-way ANOVA $p = 0.001$ and $0.0007$). See \nameref{sec:methods} for simulation details.}
  \label{fig:dezfouli}
\end{figure}

DIVA (with $d_z = 8$; see Supplementary analyses of the $d_z$) predicted held-out participants' choices substantially better than all cognitive models, independently of whether they accounted for individual differences or not, as well as its own common-process ablation CPRNN (\autoref{fig:dezfouli}a; Supplementary Table~S3). Only the unconstrained RNN predicted held-out choices better than DIVA ($0.295 \pm 0.016$; see Supplementary Figure S1), while both outperformed the best available cognitive model, i.e., 
a Q-learning model including a perseverance parameter, where perseverance is the tendency to stick to a previous action (\nameref{sec:methods}).
A simpler version of the cognitive model that did not account for perseverance failed to predict participants' choices and stayed almost at chance level (hierarchical model NLL $0.691 \pm 0.001$, mean~$\pm$~s.e.m.; chance $= \ln 2 \approx 0.693$), suggesting the importance of perseveration in this dataset.
Overall, each model family that accounted for the data above chance profited from modelling individual differences, while DIVA was the best model that explicitly represents these differences.
In the following analyses, we investigate whether the difference in behaviour is related to participants' mental health diagnoses.

Mental health diagnosis could be decoded from DIVA's representations, $z$, above chance (chance is slightly below $0.5$ due to the leave-one-out fitting procedure) and better than from the RNN's time-averaged hidden state, $h$ (after matching their dimensionality; macro AUC $= 0.647 \pm 0.022$ vs.\ $0.586 \pm 0.024$, mean~$\pm$~bootstrapped s.d.; Figure~\ref{fig:dezfouli}b). The advantage of DIVA was small ($\Delta$AUC = $0.061 \pm 0.026$) but robust (the 95\% interval of the AUC difference excludes zero; $[0.010, 0.113]$) and consistent in direction (DIVA's AUC exceeded the RNN's in 99\% of paired resamples). Representations of both, DIVA and RNN, carry a similar amount of information about healthy and bipolar diagnoses. DIVA's advantage comes from the amount of information that $z$ carries about the depression group. This group's representations generally overlap with both other diagnoses' representations, but DIVA manages to represent them more distinctly (see Figure S4). In turn, this allows a classifier trained on those representations to distinguish better between depression and the other two mental health groups.
The results are in line with findings from the original study\cite{dezfouli2019disentangled}.

In the analyses of predictive performance of cognitive models, we saw that perseverance is an important aspect of behavioural variance in this dataset. We also saw that DIVA's latent representations, learned purely from behavioural data, encode diagnosis information. We could thus ask whether we can predict a participant's perseverance based on their diagnosis, i.e., how much of the variance in perseverance is accounted for by diagnosis. A one-way ANOVA revealed strong evidence for such a relationship ($\eta^{2} = 0.131 \pm 0.062$; Figure~\ref{fig:dezfouli}c; $\pm$ denotes the s.d.\ of $\eta^{2}$ across $2{,}000$ bootstrap resamples stratified by diagnosis group). However, due to the entanglement problem (Figure~\ref{fig:overview}a), we don't know how much of this relationship is artificially increased or overshadowed by environmental characteristics. DIVA allows us to address this problem by simulating each participant's behaviour across different environment instances (see \nameref{sec:methods}) and averaging the resulting perseverance. This quantity then does not depend on a specific environment's characteristics, but reflects individual participants' behavioural tendencies. Running this simulation increased evidence that the three mental health groups are characterised by differences in perseverance from a Bayes Factor of 12.1 to 18.0 ($\eta^{2} = 0.138 \pm 0.064$; see Figure~\ref{fig:dezfouli}c), suggesting that DIVA enabled recovering information that was otherwise occluded by environmental noise.

These results show that DIVA predicts participants' behaviour nearly as well as an unconstrained RNN, while providing an explicit account of individual differences that reflect their underlying mental health diagnoses.

\subsection*{Subject-specific representations integrate evidence across tasks}

One assumption that enables disentangling between-subject variance and shared influences on behaviour into separate networks is that differences between individuals are static. So far, we have shown that DIVA captures such static variation successfully across trials, within a given task. However, to reach a substantive understanding of cognitive processes, we need to investigate how different people behave in different contexts \cite{cronbach1957two, newell1973you}. Ideally, we would want to capture this variance in one model\cite{newell1973you}. Currently used modelling approaches in cognitive science cannot achieve this, because they are either (i) handcrafted for a specific context, or (ii) do not represent individuals explicitly \cite{eckstein2021reinforcement, eckstein2022interpretation, katahira2025excessive} (see \autoref{fig:overview}c). DIVA, on the other hand, combines the architectural ingredients necessary for cross-task modelling of individual differences: it learns purely from data and accumulates evidence into participant-specific representations.

We tested this using the dataset from Witte et al.~\cite{witte_model-based_2025}, in which 236 participants completed three reward-learning tasks alongside personality and working-memory assessments. 175 of these participants completed two sessions and the rest only finished one (2 additional participants only did session 2; see \nameref{sec:methods} for details). Given that one of the main aims of the original study was to investigate individual differences, the authors had carefully minimized environmental variance between participants: all participants saw the same reward sequences, only differing by what their choices revealed\cite{witte_model-based_2025}. While this reduces the explicit need for disentangling \emph{environmental} from individual-specific variance, DIVA's dual architecture can still enable disentangling \emph{task-specific} from individual-specific variance.
In particular, we focus on asking the following three questions: First, whether DIVA integrates information across tasks. Second, whether DIVA's representations encode information about personality traits or working memory (which the model never saw). Third, whether participant-specific simulations enable prediction of behaviour in held-out tasks.

\begin{figure}
    \centering 
    \includegraphics[width=\textwidth]{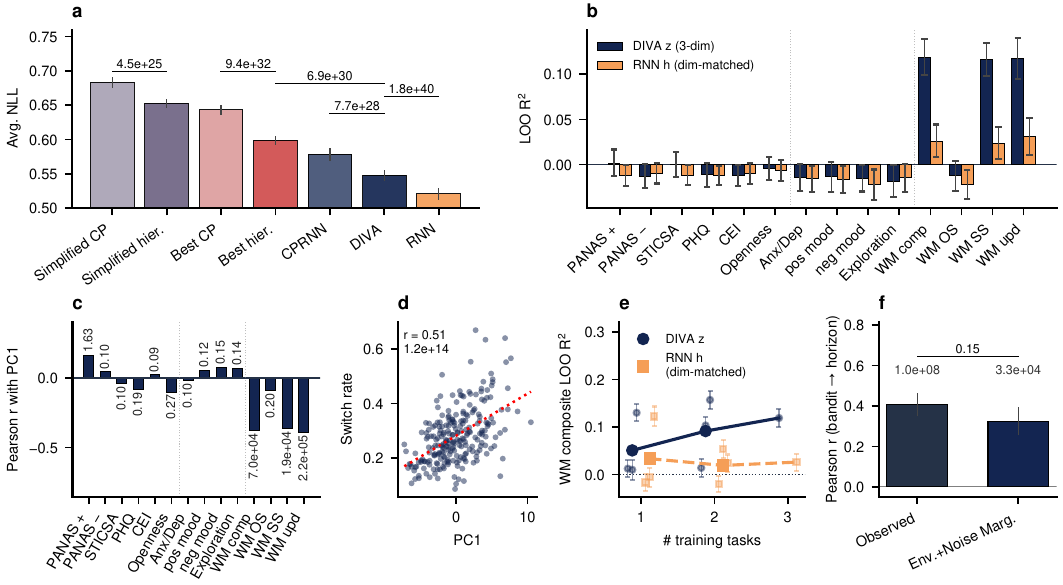}
    \vspace{-1.2cm}
    \singlespacing  \caption{ \footnotesize
    \textbf{By accumulating evidence across tasks, DIVA discovers novel dimensions of individual differences.} All 238 participants' data was used for training. However, when extracting RNN hidden states, we excluded the 2 participants for whom session 1 data was missing, as this would have otherwise biased the readout. \textbf{a}. Cognitive models and neural networks were fitted per task. See Figure S2 for neural networks fitted jointly across tasks and \nameref{sec:methods} for description of the cognitive models used for each task. Otherwise the same conventions as in Figure \ref{fig:dezfouli} ($n = 238$; $p < 0.001$ for all model contrasts; exact statistics in Supplementary Table~S3).
    \textbf{b}. LOO prediction of questionnaire and working-memory
    measures from DIVA subject representations ($d_z = 3$) and RNN trial-averaged hidden state,
    projected to matched dimensionality ($n = 236$; models trained on
    all three tasks, ten seeds' predictions averaged). Error bars,
    $\pm 1$~s.d.\ of a training-set bootstrap ($B = 500$). For the working memory readout, we also tested how often a correlation between predicted and actual working memory score would occur under random permutation of the measured working memory score. Permutation $p$ (10,000 reshuffles): DIVA $\le 0.0001$ and RNN $0.017$ ($n = 175$). Vertical dashes in \textbf{b} and \textbf{c} separate different questionnaires.
    \textbf{c}. Correlation of each measure with the first principal component
    (PC1) of DIVA subject representations, pooled across ten seeds. Numbers indicate
    two-sided $\mathrm{BF}_{10}$ (Pearson $p < 0.001$ for three working-memory measures; $n = 177$).
    \textbf{d}. PC1 correlation with participants' overall switch rate across all three
    tasks. Each dot represents one participant. The dotted line indicates least-squares fit.
    \textbf{e}. Working memory composite score readout ($R^2$, as in \textbf{b}) as a function of the
    number of tasks used for training. Small symbols indicate individual task
    constellations and large symbols the means. Error bars as in \textbf{b}.
    \textbf{f}. Generative transfer to a task never seen in training. For details on the simulation procedure, see \autoref{fig:synth}e. Bars show
    the Pearson correlation between different marginalisations over regret in the two-armed bandit task and participants' regret on
    the first free choice of horizon-task games ($n = 238$). Observed:
    participants' own regret in the two-armed bandit (predictive ceiling,
    $n = 236$). Env.+Noise Marg.: regret generated by DIVA, conditioned on
    each participant's latent, averaged over 100 trajectories in which both the decision noise and the reward sequences are resampled from the task's design distribution. Observed regret correlated with held-out horizon regret at $r = 0.41$ and simulated regret at $r = 0.32$. Error bars indicate $\pm 1$~s.d.\ of a subject bootstrap ($B = 2{,}000$; $0.06$ and $0.07$, respectively). 
    Numbers above bars indicate
    $\mathrm{BF}_{10}$ against $r = 0$ (both $p < 0.001$). The comparison is a $\mathrm{BF}_{10}$ for a difference between the two correlations (paired JZS $t$-test on per-participant $z$-score products, $n = 236$, $t(235) = 1.21$, $p = 0.227$; $\mathrm{BF}_{10} = 0.15$).
    All Bayes factors are Jeffreys--Zellner--Siow; panel \textbf{f}
    uses models trained with the horizon task fully held out, panels \textbf{b}--\textbf{e} models trained on all three tasks.}
    \label{fig:thalmann}
\end{figure}

DIVA predicted held-out participants' choices substantially better than all cognitive models --- independently of whether they accounted for individual differences or not --- as well as its own common-process ablation CPRNN (DIVA $0.548 \pm 0.008$ vs. CPRNN $0.578 \pm 0.010$ NLL, mean $\pm$ s.e.m., $n = 238$; see \autoref{fig:thalmann}a and Supplementary Table~S3). Only the unconstrained RNN predicted held-out choices better than DIVA ($0.521 \pm 0.009$; see Supplementary Figure S1); \nameref{sec:methods}). Overall, the same picture emerges as in the other datasets: each model family profited from modelling individual differences, with DIVA being the best-performing model that explicitly represents these differences.

We next investigated whether these explicit representations encoded information about the participants that was not seen by the models, and whether this information is retained or occluded as tasks are aggregated.
We found that DIVA representations encoded three out of four working memory scores much more strongly than the unconstrained RNN's hidden states (DIVA: composite: $R^2=.119\pm.020$; symmetry span: $.117\pm.018$; updating: $.117\pm.023$, RNN: composite: $R^2=.026\pm.018$; symmetry span: $.024\pm.017$; updating: $.031\pm.020$; \autoref{fig:thalmann}b).
See the original publications\cite{soto2017short, oswald2015development, von2016no, ree2008distinguishing, kroenke2001phq, watson1988development} for details of the tasks surveys.
This indicates that DIVA successfully discovers a relationship between behaviour and working-memory capacity information without supervision. Furthermore, the first principal component (PC1) of DIVA representations correlated negatively with working-memory scores and positively with switch rate (Figure~\ref{fig:thalmann}c,d, see \nameref{sec:methods} and Supplementary for details). Together, these results reveal a working-memory-exploration axis, linking lower working-memory capacity to greater exploration, and higher working-memory capacity to greater exploitation. These results are in line with Witte et al.'s findings, but extend them. The original authors identified this correlation as one of a small number of hypothesis-driven tests, which leaves open how strongly this relationship shapes behaviour. DIVA, by contrast, identifies it as the dominant axis of variation between individuals. Importantly, this axis never emerged as a principal component of the RNN (see also Supplementary Figure S7).

Our results raise the question of why DIVA can find such strong links, while the RNN does not. One key advantage of DIVA is that it enables the integration of information about a given participant's behaviour across contexts. This stands in contrast to classic cognitive models and RNNs. Classic cognitive models are often task-specific and thus don't allow parameter fitting across contexts. Unconstrained RNNs have no mechanism to integrate evidence explicitly for a given participant. DIVA, on the other hand, can extract information from behaviour in different contexts to inform the same subject-specific representation. This should, in tendency, lead to an integration of evidence as the model is exposed to more tasks. We tested this by varying the number of tasks used for training DIVA: if we train the models on one, two, or all three tasks in all possible constellations, then DIVA should be able to integrate information about a given participant across tasks. This can look like accumulation of evidence if several tasks contain different bits of subject-specific information. Alternatively, it can look like retaining information about a subject although additional tasks don't add any new bits. In line with the original study, we found that the models can only extract information about working-memory capacity from behaviour in the horizon task. However, while training on additional, uninformative, tasks, occludes the RNN's working-memory readout, DIVA manages to isolate subject-specific information from noise (\autoref{fig:thalmann}e; see also Figure S10).

So far we have seen that DIVA representations allow decoding of information about learning rate, mental health diagnosis, and personality traits. Since DIVA never has access to these traits, it infers them purely from behaviour. In order to be learnable purely from behaviour, it is plausible to assume that these factors have a downstream influence on behaviour. Of course, our decoding analyses are correlational, and we cannot infer causality. In our simulation study in \autoref{fig:synth}, we knew that learning rate \emph{caused} behavioural variance, but in our human data analyses we can never rule out other mediating factors that were not in the focus of our study. However, if, for example, personality traits have an influence on behaviour, this influence should be similar in comparable circumstances. Concretely, if a higher score in openness leads to more exploration in one bandit task, there is no reason to assume it wouldn't have a similar influence in another bandit task. We can be more confident in the inference that DIVA representations reflect such latent causes of behaviour if we see such consistency reflected in DIVA simulations. Specifically, if $\hat{z}_i$ encodes a general latent cause of behaviour, then an individual's behaviour simulated from $\hat{z}_i$ should, through this latent cause, be predictive of behaviour in other tasks. Witte et al.'s dataset is an ideal testbed for this question as it allows training DIVA on two tasks (restless and 2-armed bandit) and correlating the behaviour simulated from the resulting $\hat{z}_i$ with behaviour in the held-out task (horizon task). 
This leads us to the question 'Does DIVA's $\hat{z}_i$-conditioned policy predict participants' regret in held-out tasks as well as their own regret?'. We predicted held-out task behaviour from behaviour in the two-armed bandit. As expected in this dataset (the authors were very cautious to isolate differences between participants in data collection; see beginning of this section), the participants' own regret in the two-armed bandit predicted their held-out horizon task regret well ($r = .41 \pm .06$, $n = 236$; $\pm$ denotes the s.d.\ of a subject bootstrap; Figure~\ref{fig:thalmann}f). DIVA's expected regret, marginalised over environmental instantiations and choice noise, predicted it at $r = .32 \pm .07$ ($n = 238$; Figure~\ref{fig:thalmann}f; see, e.g., \autoref{fig:synth}e for a more detailed explanation of the simulation). We found evidence for no difference between the two correlations ($\mathrm{BF}_{10} = 0.15$; Supplementary Table~S3). The confidence interval of the paired bootstrap of the difference included zero ($\Delta r = .09 \pm .06$ with a 95\,\% interval of $[-.04, .22]$), so the simulation came close to the expected ceiling set by the participants' own behaviour. The same held within each horizon condition (long: $r = .41/.32$; short: $.37/.30$). This indicates that information in $\hat{z}_i$ not only correlates with personality traits, but influences simulated behaviour in a similar way -- just like a latent cause of behaviour should.

Together, these results demonstrate that DIVA retains the predictive flexibility of unconstrained RNNs and integrates information about specific participants across contexts in an unsupervised way. This robustly leads to an organization of its representations that aligns exploratory tendencies and personality traits as well as cognitive capacities. Finally, we can use these representations in simulations to predict behaviour in held-out tasks, indicating that they, at least partly, capture genuine latent causes of behaviour.

\section*{Discussion}
\label{sec:discussion}
In 1957, Lee Cronbach famously described scientific psychology as divided into two disciplines. Experimental psychology looks for general laws by manipulating situations; correlational psychology looks for the dimensions along which people naturally vary~\cite{cronbach1957two}. Cronbach argued that progress depends on uniting the two, so that we can say not only how situations affect behaviour or how people differ, but how different people behave in different situations. Computational modelling has inherited the same split. Cognitive models fix a common mechanism within a context and let parameters vary across people; neural networks model behaviour flexibly across environments, but absorb individual variation into their distributed internal states. The reliability paradox is a symptom of this divide~\cite{hedge2018reliability}. Tasks built to produce robust group-level effects minimize variance between people, which makes them miscalibrated instruments for ranking individuals or relating performance to external traits~\cite{enkavi2019large}.

The same split runs through our tasks and theories. In his 1973 essay ``You Can't Play 20 Questions with Nature and Win'', Allen Newell~\cite{newell1973you} argued that psychology needs either common tasks that span its branches or models that can operate across its specialized tasks. Otherwise, findings from different parts of psychology risk staying isolated instead of adding up to a coherent account of the mind. Neural networks, and foundation models in particular~\cite{binz2025foundation, bommasani2021opportunities, zhu2026using, kargupta2025cognitive, zhang2026using, ying2026coggym}, are a promising route to such models, but their representations do not naturally separate stable individual differences from context-dependent variation. Cronbach's and Newell's calls thus point to the same challenge: building models that integrate behaviour across tasks and contexts without losing the differences between individuals.

DIVA is an attempt at such a model. It combines the predictive power of neural networks with the explicit representation of individual differences that cognitive models provide. Rather than treating a single task contrast or fitted parameter as the phenotype, it infers a representation of each participant from their whole behavioural sequence and updates it as evidence from further tasks comes in. A characteristic that is only weakly or noisily expressed in one paradigm can still leave a consistent signature across several. Pooling over tasks separates noise that is specific to one measurement from regularities that hold across environments, and the shared policy keeps contextual fluctuations from being attributed to the person. We think this is why the working-memory information in DIVA's representations was not occluded as we added tasks that did not contain working-memory information. In effect, the unit of measurement moves from an isolated task effect to the pattern an individual traces across environments.

We evaluated DIVA in three settings. In simulations, it predicted held-out behaviour about as well as a standard RNN, recovered the true dimensionality of the individual variation, and carried almost no information about the environment in its participant representations. In the clinical dataset, it retained the predictive flexibility of RNNs while modelling individuals explicitly, and its representations aided the identification of the three diagnosis-based subgroups --- including information about depression that the RNN's representations lacked. Trained on three reward-learning tasks, it pooled dispersed evidence into one dimension that links exploration and exploitation to working-memory capacity, without any access to personality or working-memory scores. Representations learned from two of these tasks also predicted behaviour in the third.

DIVA changes what counts as a phenotype. In standard computational phenotyping, a phenotype is a parameter whose psychological meaning is fixed in advance. This makes it interpretable, but it limits discovery; variation the model did not anticipate ends up in ill-fitting parameters or is discarded as noise. DIVA instead learns which dimensions of behavioural variation are useful for telling people apart. What comes out is a compact, empirical hypothesis about which behavioural regularities travel with a person across contexts, rather than a verdict on a specific mechanism. These dimensions can then be related to cognitive constructs, questionnaires and diagnostic categories and, in future work, perhaps to neural circuits and formal mechanistic models.

Because DIVA is generative, it allows a form of counterfactual phenotyping. Observed behaviour confounds a person's tendencies with the opportunities their environment offered (see \autoref{fig:overview}a). A low switch rate, for instance, can reflect perseveration or simply an environment in which switching did not pay. If we hold a participant's learned representation fixed and marginalize over task conditions, we can estimate how that person would be expected to behave across a distribution of environments. In our simulations, regret tracked the true learning rate only after marginalizing over environments. Such estimates should be particularly useful when participants did not all experience the same task sequence.

A learned representation is an empirical phenomenon, and it still needs explaining. That a latent dimension predicts working-memory capacity or clinical status does not show that it instantiates any of these constructs, let alone that the link is causal. DIVA identifies structured patterns in behaviour that call for a theoretical account. We therefore see it as a complement to theory-driven modelling: a flexible model can first find reliable dimensions of variation, and mechanistic models can then be designed to explain them.

Recent work on opening up black-box neural network models of behaviour has followed two broad lines. One asks which computations a network implements: disentangled RNNs use architectural bottlenecks to recover the parameters of predefined cognitive models\cite{miller2023cognitive}, and hybrid models replace specific components of a cognitive model with neural networks\cite{eckstein2026hybrid,peterson2021using}. The other uses neural networks to capture individual differences, through participant embeddings\cite{song2021using,chen2025learning}, subject-specific networks\cite{ji2025discovering}, amortized inference of individual representations\cite{zhao2026latent}, or, most recently, implicitly in the hidden states of foundation models\cite{asano2026cross}. DIVA is closest to the moderational learning framework of Zhao et al.,\cite{zhao2026latent} which assumes independent stimulus--response observations. DIVA instead handles sequential decision-making, where past choices, outcomes, and changing task states shape what a person does next. This, amongst others, allows for modelling more complex dynamics: conditioned on participant-specific representations DIVA's recurrent policy can model how a given participant's behaviour changes over time as a response to environmental fluctuations. Inspired by the gap between mechanistically constrained cognitive models and flexible neural networks that obscure individual differences in their hidden representations, DIVA can be seen as a principled explicit emulation of an unconstrained neural network policy. We also validate the inferred representations against external diagnostic and psychological variables and through generative tests of individual-specific behaviour. Combining such representations with mechanistically constrained policies is a natural next step and would tell us both how people differ and which computations produce those differences.

Of course, several limitations qualify the conclusions we can draw from our results. First, DIVA assumes a sharp boundary between a stable participant and a changing environment. Real people rarely respect such boundaries. Behaviour fluctuates on intermediate timescales as mood, learning and symptoms change,\cite{schurr2024dynamic,xiong2025dynamicrl} and this variation is currently absorbed into the static participant representation or attributed to environmental noise. A natural extension is to replace the static embedding with a hierarchy of latent variables operating at different timescales, from stable traits to slowly evolving states to rapidly updating task beliefs.\cite{kobayashi2025emergent}

Second, the architecture provides an inductive bias towards disentanglement, not a guarantee of psychological ground truth. As with any latent-variable model, mathematically equivalent solutions can differ by rotations or other coordinate transformations, and the orientation and interpretation of the latent dimensions will depend on the sampled population and on the diversity and structure of the tasks. Hence, a participant representation should not be read as a context-free essence of the individual. Its validity has to be established through stability across initializations, generalization to held-out tasks, and sensitivity to targeted interventions, as we have done here.

Third, we only studied sequential decision-making tasks with a shared reinforcement-learning structure. Newell's vision requires insights that transfer across domains such as memory, perception, or social interaction, and whether DIVA can find individual differences that generalize across such domains remains an open question.

Cronbach did not ask psychology to choose between its experimental and correlational traditions, but rather to treat person and situation as distinct, interacting facets of one science of human behaviour.\cite{cronbach1957two} DIVA is one computational realization of that idea, where a shared policy captures how behaviour unfolds within an environment, and participant-specific representations capture how individuals differ within it. If people do contain multitudes, we should not have to squeeze them into a few pre-specified parameters or lose them in the hidden states of a network. Instead, we can learn about them via explicit latent structures.

{\small

\newpage
\section*{Methods}
\label{sec:methods}

\subsection*{Behavioural models and notation}
All tasks in this paper are bandit tasks. On each trial $t$, a participant chooses one of $K$ arms, $a_t \in \{0, \dots, K-1\}$, and observes a reward $r_t$. The history $x_t$ collects all actions and rewards up to trial $t$. A behavioural model specifies the probability of the next action given the history, $\pi(a_{t+1} \mid x_t)$ (\autoref{eq:latent_policy}). 

All models in this paper compute this probability with a softmax over one value per arm. In the cognitive models, these are action values $Q_t^{k}$, the model's estimate of how rewarding arm $k$ is given the history, and
\begin{equation}
  p(a_t = k) \;\propto\; \exp\!\left(\beta\, Q_t^{k}\right),
  \label{eq:policy}
\end{equation}
where the inverse temperature $\beta$ sets how strongly choices follow differences in value.
The cognitive models differ in how they compute the action values from the history (e.g., by a delta rule or a Kalman filter) and in additional terms they add inside the exponent (e.g., a bonus for repeating the previous action or for choosing uncertain arms). These differences are specified in the corresponding dataset sections below. The neural networks apply the same softmax to one output per arm, computed from their recurrent hidden state, so that the mapping from history to values is learned from data rather than specified by hand.

A model with parameters $\theta$ is evaluated by how probable it makes the actions a participant actually chose. The log-likelihood of the data of participant $i$ is
\begin{equation}
  \log p(\text{data}_i \mid \theta) \;=\; \sum_{t} \log p\bigl(a_{i,t} \mid x_{i,t-1}, \theta\bigr),
  \label{eq:loglik}
\end{equation}
where $a_{i,t}$ is the action participant $i$ chose on trial $t$ and the sum runs over all trials the model scores. Its negative is the cross-entropy on which the neural networks are trained (plus an additional distillation term for the DIVA model).

\subsection*{Network training}
All networks were trained to predict each participant's next choice from the history $x_t$ (previous choice and reward), using the cross-entropy between the predicted choice probabilities and the observed choice. 
Training was mostly identical across the three datasets. The few dataset-specific settings are given in the dataset sections below.
Networks were optimised with Adam (learning rate $10^{-3}$, weight decay $10^{-4}$).

\paragraph{DIVA.} DIVA was trained in two steps (see Figure S5). In the first step, we jointly fitted an RNN for all participants (CPRNN, parameterized by $\theta$) and one free embedding vector $z_i \in \mathbb{R}^{d_z}$ per training participant (\autoref{eq:CPfit}). CPRNN receives the task inputs together with $z_i$ and must predict participant $i$'s choices, so
that any stable individual differences in behaviour are incentivised to be represented in the low-dimensional embedding. 
The embedding dimensionality $d_z$ was fixed a priori for most datasets (the exception being the Dezfouli dataset).
The Supplementary Information section `Choice of the latent dimensionality' (Supplementary Figs.~S9 and S10) demonstrates the robustness of our results by repeating our analysis with several alternative values of $d_z$.

Formally, in the first training step, we solve the following optimization:
\begin{equation}
  \hat{\theta}, \{\hat{z}_i\}_{i=1}^{N}
  =
  \arg\min_{\theta,\{z_i\}_{i=1}^{N}}
  \Bigl[
    - \sum_{i=1}^{N} \log p(\text{data}_i \mid \theta, z_i)
  \Bigr].
  \label{eq:CPfit}
\end{equation}
Conceptually, optimizing $z_i$ resembles fitting a participant's learning rate in Q-learning, whereas optimizing $\theta$ allows the shared behavioural process itself to adapt, thereby retaining the flexibility of RNN-based behavioural modelling. 
Note that this loss function optimizes the network's parameters for solving the prediction target in \autoref{eq:latent_policy}, with the ID inference being made explicit in the embeddings.

However, embeddings are lacking for our purposes in two ways: firstly, they don't generalize to held-out participants. Secondly, the ID inference part in \autoref{eq:latent_policy} $p_\phi(z_i|x_{i,t})$ is adaptive, which means that per timestep it infers a posterior estimate of participant identity. Embeddings, however, are fit once and at test time do not provide an adaptive posterior estimate. That is why, in a second training step, we distilled the embeddings into a second network (IDRNN), addressing both concerns. Note that formally this also closes the gap between DIVA and classic RNNs, because -- as outlined in \autoref{eq:latent_policy} -- the latter also provide adaptive posterior estimates.

In the second step, CPRNN's weights $\hat{\theta}$ were frozen, and we trained the parameters $\phi$ of IDRNN such that (i) $p_\phi(z_i|x_{i,t})$ matches the distribution of learned embeddings $\hat{z}_i$ and (ii) the joint marginal model in \autoref{eq:latent_policy} increases the data likelihood (\autoref{eq:CPfit}, see Figure S5 for an illustration of the two-step pipeline). 
IDRNN returns, for each participant and at each step, a best estimate of their identity ($\mu_{i,t}$) and an uncertainty around it ($\sigma_{i,t}$):
\begin{equation}
p_\phi(z_i|x_{i,t}) = \mathcal{N}\!\left(z_i;\, \mu_{i,t},\,
\operatorname{diag}\sigma_{i,t}^{2}\right),
\end{equation}
where $\mu_{i,t}$ and $\sigma_{i,t}$ are the outputs of the IDRNN and depend on both $x_{i,t}$ and $\phi$.
Hence, IDRNN was trained on an objective function combining two terms,
\begin{equation}
\mathcal{L}(\phi) \;=\; \lambda\,\mathcal{G}(\phi) \;+\; (1-\lambda)\,
\mathcal{L}_{\mathrm{pred}}(\phi),
\end{equation}
where $\mathcal{G}$ distills the frozen, first-training-step embedding $\hat{z}_i$ into IDRNN's posterior, i.e.,
\begin{equation}
\mathcal{G}(\phi) = -\sum_{i=1}^N \sum_t \log \mathcal{N}\!\left(\hat{z}_i;\, \mu_{i,t},\,
\operatorname{diag}\sigma_{i,t}^{2}\right),
\end{equation}
and $\mathcal{L}_{\mathrm{pred}}$ is the loss function defined in \autoref{eq:CPfit}, now conditioned on \emph{IDRNN's} posterior mean at every time step, i.e.,
\begin{equation}
  \mathcal{L}_{\mathrm{pred}}(\phi) = - \sum_{i=1}^{N} \sum_{t} \log 
  \underbrace{p\bigl(a_{i,t} \mid x_{i,t-1}, \hat{\theta}, \overbrace{z_i = \mu_{i,t}}^{\text{IDRNN's output}} \bigr)}_{\text{CPRNN with frozen weights $\hat{\theta}$}}
\end{equation}
The weight $\lambda$ thus controls how strongly IDRNN is anchored to the latent space CPRNN was trained on. Because at test time IDRNN must infer $z_i$ from a participant's history as it unfolds, training sequences were truncated at a random length on every epoch, exposing IDRNN to partial histories of all sizes. 

Because we use IDRNN's posterior estimate of $\mu_i$ instead of sampling from $\mathcal{N}\!\left(\mu_i,\,
\operatorname{diag}\sigma_i^{2}\right)$, $\sigma$ is not shaped through the predictive loss term, but only through $\mathcal{G}$. Its function in this term is to measure how closely $\mu_i$ resembles $\hat{z}_i$. Hence, when $\sigma_i$ becomes too large, larger differences between $\mu_i$ and $\hat{z}_i$ are penalized less through $\mathcal{G}$, resulting in the average prediction resembling a given participant less. We therefore employ a heuristic that rescales $\sigma$ by the factor $\tau$. $\tau$ is chosen per outer fold by held-out likelihood on the test participants of the other two folds (a "cold posterior"\cite{wenzel2020cold}). The selected values are reported in the dataset sections.

\paragraph{CPRNN ablation of DIVA.} 
The CPRNN baseline in the analyses is not a separately trained
model but DIVA's CPRNN evaluated with $z = 0$, removing all
individual-specific information at constant architecture and weights.

\paragraph{Unconstrained RNN.} 
The unconstrained RNN shares CPRNN's architecture but carries no participant-specific latent and was trained in a single stage on the prediction loss alone, without explicit conditioning on $z_i$:
\begin{equation}
  \hat{\theta} \;=\; \arg\min_{\theta}
  \Bigl[ - \sum_{i=1}^N \log p(\text{data}_i \mid \theta) \Bigr].
  \label{eq:RNNfit}
\end{equation}

\subsubsection*{Held-out evaluation}
The unconstrained RNN is evaluated on the log-likelihood of held-out participants, as defined in \autoref{eq:loglik}. Hidden states are re-initialised at block boundaries.

The evaluation of DIVA relies on a sampling-based approximation of \autoref{eq:latent_policy}.
For every held-out participant and trial $t$, IDRNN is run on the trials observed so far (all completed blocks and the current block up to $t-1$). Then, $S = 200$ latents are drawn from the resulting posterior, and the probability of the observed choice under CPRNN is averaged over the
draws. CPRNN's hidden state is re-initialised from the drawn latent at each block start. Reported evaluation metrics 
are mean negative log-likelihoods per trial, averaged over several random training seeds per participant.

\subsubsection*{Model selection}

All model comparisons are based on nested cross-validation, keeping training, selection, and evaluation strictly separated at the level of participants. Each dataset was partitioned into three outer folds; the participants of one fold serve as the held-out test set while the remaining two-thirds form the training set, so that every participant is tested exactly
once by a model that has never seen their data.

Hyper-parameters were selected independently within each outer fold, using only that fold's training participants. 
Hyper-parameters consisted of the distillation weight $\lambda \in \{0.001, 0.01, 0.05, 0.2\}$, the number of recurrent units $\in \{5, 10, 15\}$, the value of $\tau \in \{0, 0.1, 0.2, 0.35, 0.5, 0.7, 1\}$ and the training durations of the two
steps. 
For the unconstrained RNN, which has neither $\lambda$ nor a second training step, only the number of recurrent units was searched. 
Each candidate was scored by an inner three-fold cross-validation over the training participants: three networks were trained, each on two-thirds of the training participants, and the training objective was tracked on the remaining third of the training participants, after every epoch. 
The three inner-validation curves were averaged, the epoch minimising the averaged curve determined the training duration, and the curve's value at that epoch served as the candidate's score. The configuration with the best inner-validation score won the fold, and a final network with that configuration was trained on the fold's full training set for the selected number of epochs. This procedure selects hyper-parameters by the models' own training objective evaluated on participants held out from gradient updates, and at no point accesses the outer fold's test participants.

To separate architectural effects from initialisation noise, the winning configuration of each fold was retrained under at least 15 random seeds, and all reported held-out quantities are averages across seeds; no seed selection was performed. The identical procedure — outer folds, inner-validation scoring,
per-fold winners, and seed-averaged retraining — was applied to every dataset and to both DIVA and classic RNNs.

\subsection*{Cognitive model fitting procedure}
Each dataset is accompanied by the best available cognitive model for its task --- the generative model for the simulated data and established models from the literature for the empirical datasets --- plus a simplified variant for comparison (labelled \textit{best} and \textit{simplified} in the figures). All models are fitted and evaluated by the same two procedures: a common-process (CP) fit, which estimates one parameter vector for all participants, and a hierarchical (hier.) fit, which estimates parameters per participant under a population prior. This prior is learned by an expectation--maximisation (EM) algorithm. Dynamic variables of cognitive models, such as Q-values, are reset at the same timepoints as neural network hidden states (e.g., block boundaries). We first describe the two fitting procedures, which are common to all datasets, then the held-out evaluation, and finally the dataset-specific model variants.

All parameters are estimated in an unconstrained space: bounded parameters are logit-transformed, positive parameters are log-transformed, and all other parameters are left untransformed. Whenever a model's likelihood is evaluated, and for reporting fitted values, parameters are mapped back to their native ranges by the inverse transforms (logistic and exponential).

\subsubsection*{Common process}
A single parameter vector $\theta \in \mathbb{R}^{d_\theta}$ is estimated for the entire training cohort by minimising the summed negative log-likelihood across all participants. Hence, the cognitive models were trained on exactly the same objective as the unconstrained neural networks (\autoref{eq:RNNfit}). For optimisation, we used L-BFGS-B on the unconstrained parameterisation. The optimiser was run from three randomly chosen initial points, and the best solution was retained.
 
The CP fit is the null model of this paper: it shares the computational model mechanism with the hierarchical fit but removes all individual-difference structure, so the hierarchical-versus-CP gap measures what is gained by allowing participants to differ.

\subsubsection*{Hierarchical fit}

Under the hierarchical fit, parameters are estimated separately for every participant and regularised towards a population prior that is itself learned from the data, i.e., using an empirical Bayesian approach~\cite{efron2016computer}. 
We use $\theta \in \mathbb{R}^{d_\theta}$  to denote the unconstrained parameter vector for participant $i$. 
Following the common practice in hierarchical model-fitting~\cite{huys2012bonsai, huys2015interplay, manna2026learning}, we used a diagonal Gaussian as the parameter prior, i.e., $\theta_i \sim \mathcal{N}(m, \operatorname{diag}(v))$, with $m \in \mathbb{R}^{d_\theta}$ and $v \in \mathbb{R}^{d_\theta}_{+}$ shared across participants. 
We jointly fitted the individual parameter vectors $\theta_i$ and the group-level parameter vectors $m$ and $v$ by using an EM algorithm; the algorithm alternates between the following two steps for $20$ iterations (extending to 100 changed held-out marginal NLL by $<10^{-4}$ nats/trial in every dataset and model).

\paragraph*{E-step (per-participant estimates).}
At iteration $\ell$, given the latest estimate of prior parameters $\hat{m}_{\ell-1}$ and $\hat{v}_{\ell-1}$, each participant's parameter vector $\hat{\theta}_{i,\ell}$ is set to the maximum a posteriori estimate,
\begin{equation}
  \hat{\theta}_{i,\ell} \;=\; \arg\min_{\theta_i}
  \Bigl[ 
    - 
    \underbrace{\log p(\text{data}_i \mid \theta_i)}_{\text{data likelihood as in \autoref{eq:CPfit}}}
    -
    \underbrace{\log \mathcal{N}\bigl(\theta_i; \hat{m}_{\ell-1}, \operatorname{diag}(\hat{v}_{\ell-1})\bigr)}_{\text{shared prior}}
    \Bigr],
  \label{eq:estep}
\end{equation}
found by L-BFGS-B initialised at the current prior mean. 
This MAP estimate is the mean of a Gaussian approximation to the participant's posterior
\begin{equation}
  p(\theta_i \mid \text{data}_i, \hat{m}_{\ell-1}, \hat{v}_{\ell-1}) \approx \mathcal{N}\bigl(\hat{\theta}_{i,\ell}, \operatorname{diag}(\Sigma_{i,\ell})\bigr),
\end{equation}
whose variance is derived by Laplace approximation~\cite{huys2012bonsai}: For the $j$-th component of $\theta_i$, we set $\Sigma^{j}_{i,\ell} = 1/H^{j}_{i,\ell}$, where $H^{j}_{i,\ell}$ is the $j$-th diagonal element of the Hessian of the objective in \autoref{eq:estep} at $\hat{\theta}_{i,\ell}$, computed by central finite differences (step size $10^{-4}$).

\paragraph*{M-step (prior update).}
The prior is updated in closed form, element-wise across parameters, i.e., for element $j$ of vectors $\hat{m}_\ell$ and $\hat{v}_\ell$, we have
\begin{equation}
  \hat{m}^{j}_\ell \leftarrow \frac{1}{N}\sum_{i=1}^{N} \hat{\theta}_{i,\ell}^{j} ,
  \qquad
  \hat{v}^{j}_\ell \leftarrow \frac{1}{N}\sum_{i=1}^{N}
       \Bigl[\bigl(\hat{\theta}_{i,\ell}^{j}\bigr)^{2} + \Sigma_{i,\ell}^{j}\Bigr]
       - \bigl(\hat{m}^{j}_{k}\bigr)^{2} ,
  \label{eq:mstep}
\end{equation}
with $\hat{v}^{j}_\ell$ clipped to $[10^{-4}, 10]$.

\subsubsection*{Evaluation on held-out participants}
For each model, given the fitted prior parameters $\hat{m}$ and $\hat{v}$ (i.e., the final outcome of the 20 iterations of the EM algorithm), we evaluated the marginal held-out likelihood by integrating each held-out participant's parameters out under the fitted prior, i.e., for each held-out participant $i$, we have
\begin{align}
  \log p(\text{data}_i; \hat{m}, \hat{v}) &=
  \log \int 
  p(\text{data}_i | \theta_i)
  \mathcal{N}\bigl(\theta_i; \hat{m}, \operatorname{diag}(\hat{v})\bigr) d \theta_i,
  \\
  &
  \;\approx\;
  \log \frac{1}{S}\sum_{s=1}^{S}
  p\bigl(\text{data}_i \mid \theta_{i,s}\bigr)
  \qquad \text{with }
  \theta_{i,s} \sim \mathcal{N}\bigl(\hat{m}, \operatorname{diag}(\hat{v})\bigr),
  \label{eq:marginal}
\end{align}
estimated by Monte Carlo with $S = 500$ prior samples.
No aspect of the held-out participant's data informs the parameters used to score them, so the procedure remains comparable to the evaluation of neural networks --- which likewise never see the held-out participants during training.

Model comparisons on per-participant likelihoods (or per-dataset likelihoods for the synthetic data) use paired $t$-tests, summarised by the Jeffreys--Zellner--Siow Bayes factor $\mathrm{BF}_{10}$. Throughout, the figures and their captions give the sample size, an uncertainty estimate for every reported quantity (s.e.m.\ or bootstrap s.d., as specified in each caption), and the Bayes factor and $p$-value of every test; the corresponding test statistics with their degrees of freedom and 95\% confidence intervals are collected in Supplementary Table~S3.

\subsection*{Simulated dataset} 
Each simulated participant performs $200$ trials of a two-armed bandit with binary rewards. 
On every trial, each arm, if selected, yields a reward with an arm-specific Bernoulli probability: one arm is advantageous and pays out with probability $p_{\text{high}}$, the other with $p_{\text{low}} < p_{\text{high}}$. The reward probabilities flip every $50$ trials, similar to~\cite{horvath2021human, cools2002defining, behrens2007learning, bartolo2020prefrontal}.

Reward rates vary between simulated participants. 
Each in-silico participant is assigned randomly to one of three environment types, drawn independently of their learning rate:
\begin{center}
\begin{tabular}{lll}
\hline
Environment & $p_{\text{high}}$ & $p_{\text{low}}$ \\
\hline
lean     & $\mathcal{U}(0.1,\,0.3)$   & $\max\!\left(0,\; p_{\text{high}} - \delta\right)$, \; $\delta \sim \mathcal{U}(0.05,\,0.15)$ \\
standard & $0.8$                      & $0.2$ \\
rich     & $\mathcal{U}(0.7,\,0.95)$  & $p_{\text{high}} - \delta$, \; $\delta \sim \mathcal{U}(0.2,\,0.4)$ \\
\hline
\end{tabular}
\end{center}
Hence, the task varies substantially in how discriminable the two arms are and how much reward can be received overall. The rich condition, for example, gets its name from the facts that i) the overall expected reward per choice is higher than in both other environment conditions and ii) the minimum difference in reward probabilities is much higher than the minimum difference in the lean environment condition. The reward schedule is drawn before the simulation begins: on each trial, the agent's choice merely selects which of the two already-drawn outcomes it observes. In the analysis shown in Fig. 2d in the main text, we decode these environment conditions.

\subsubsection*{Cognitive models}
We generated the synthetic dataset using a forgetful Q-learning model~\cite{katahira2025excessive}: On each trial $t$, the agent holds action values $Q_t^{k}$ for arms $k \in \{0,1\}$, initialised at zero, and chooses action $a_t$ by the softmax of Eq.~\ref{eq:policy} with inverse temperature $\beta \geq 0$. After observing the binary reward $r_t$, the chosen value is updated by a delta rule and the unchosen value decays towards zero,
\begin{align}
  Q_{t+1}^{a_t}   &= Q_t^{a_t} + \alpha\,\bigl(r_t - Q_t^{a_t}\bigr) ,
  \label{eq:delta}\\
  Q_{t+1}^{1-a_t} &= (1 - \alpha_F)\, Q_t^{1-a_t},
  \label{eq:forget}
\end{align}
where $\alpha \in [0,1]$ is the learning rate for the chosen action, and $\alpha_F \in [0,1]$ is the forgetting rate for the unchosen action.
Forgetting therefore acts only on the option that was not sampled; the chosen
value is updated from its previous estimate without decay. The best available (forgetful Q-learning) model and the simplified (Q-learning) model differ solely in $\alpha_F$: forgetful Q-learning sets $\alpha_F = \alpha$, matching the
ground-truth model from which the data is simulated, whereas Q sets $\alpha_F = 0$, so that unsampled values do not change.

Each simulated dataset comprises $200$ agents. Learning rates were drawn independently per agent, $\alpha \sim \mathcal{U}(0.1,,0.9)$, with $\alpha_F = \alpha$, whereas the inverse temperature was fixed at $\beta = 3$ for all agents, so that individual differences vary along the single dimension $\alpha$. Ten datasets were generated with independent draws of the learning rates. When fitting, we did not provide the knowledge that $\beta$ was stable across participants. Both models estimate $\alpha$ and $\beta$ per participant with the hierarchical fit described above. This makes it comparable to the neural network fitting procedure, which likewise is not given any information about parameter values. The fitted prior recovers it: for forgetful Q-learning, the prior recovers $\beta \approx 3.0 \pm 0.2$ across agents, whereas learning rates spread over most of their generative range.

\subsubsection*{Networks}
The DIVA embedding dimensionality was $d_z = 1$. Posterior tempering selected $\tau = 1$ in 23 of 30 folds (3 folds per dataset) and $0.7$ in the remainder, changing the likelihoods by at most $0.001$ nats per trial, so they are reported untempered.

\subsection*{Dezfouli dataset}
The task was a two-armed Bernoulli bandit with one arm always being better than the other. 
The better arm was rewarded with a probability of $0.25$, $0.125$, or $0.08$, and the other arm was always rewarded with a probability of $0.05$. 
The reward probabilities were fixed within a given block, but across blocks the better arm was varied (with probabilities redrawn according to the above logic). 
34 participants with uni-polar depression, 33 bipolar and 34 control participants were recruited from outpatient mental health clinics at the Brain and Mind Research Institute, Sydney\cite{dezfouli_models_2019}. Age, gender, IQ and education were matched between the groups (for more information on demographics, we refer the reader to \cite{dezfouli_models_2019}). Participants completed 12 self-paced blocks, each lasting 40 seconds, resulting in blocks of different lengths. Each reward combination appeared twice for each participant. The authors collected behavioral data from 34 participants with unipolar depression, 33 participants with bipolar depression, and 34 healthy control participants. Participants were incentivized to collect as many rewards as possible by earning food rewards (M$\And$M’s or BBQ-flavored crackers). For more details on the task, we refer the reader to Dezfouli et al.\cite{dezfouli2019models}.

\subsubsection*{Cognitive models}
Both cognitive models for this dataset are of the same Q-learning family as the models used for the synthetic data.
On each trial $t$, the agent holds action values $Q_t = (Q_t^{0}, Q_t^{1})$ and updates the chosen value by the delta rule of Eq.~\ref{eq:delta} with learning rate $\alpha \in [0,1]$, but without forgetting. 
Unlike the synthetic case, where values are initialised at the value that matches the generative starting value (0), no ground truth exists here, so we initialise the Q-values, at the start of every block, at the midpoint of the reward range (0.5). 
Choices follow a softmax over action values with perseveration, 
\begin{equation}
  p(a_t = k) \;\propto\; \exp\!\left(\beta Q_t^{k} \;+\; \kappa\,
  \mathbbm{1}\!\left[k = a_{t-1}\right]\right),
  \label{eq:dezfouli_qlp}
\end{equation}
where $\beta$ is the inverse temperature, the indicator function $\mathbbm{1}\!\left[k = a_{t-1}\right]$ is 1 only if $k=a_{t-1}$ and 0 otherwise,  and $\kappa$ is a perseveration weight that adds a fixed bonus to repeating the previous trial's action, irrespective of the reward it earned --- capturing participants' tendency to heuristically repeat (positive $\kappa$) or alternate (negative $\kappa$) independent of feedback\cite{dezfouli2019models}. 
The best available model fits $(\alpha, \beta, \kappa)$. The simplified model fixes $\kappa = 0$ and fits only $(\alpha, \beta)$, making it identical to the simplified Q-learning model of the synthetic dataset.

\subsubsection*{Networks}
The DIVA embedding dimensionality was $d_z = 8$. Posterior tempering selected $\tau = 0.2$ in all three folds.

\subsection*{Multi-task dataset}
In this study, participants were invited for two sessions and completed personality trait questionnaires, working memory capacity tests, as well as a battery of three reward learning tasks. 
While the presentation order of tasks was randomized across participants, the order was held fixed within each participant across the two sessions to avoid confounding effects of individual differences. 
Importantly, all stimuli in the working memory tasks and rewards in the bandit tasks were pre-sampled and held the same across participants, effectively minimizing the environmental variance in the behavioral data. 
236 participants completed session 1 and 177 completed session 2, two of whom completed only session 2, giving 238 unique participants. Participants ($N = 238$) were between 18 and 50 years old ($M = 34.0$, $SD = 7.9$); 120 reported their sex as female, 116 as male, and 2 as [other / not disclosed]. In contrast to Witte et al.~\cite{witte_model-based_2025}, who described the 175 participants that completed both sessions, these figures cover every participant analysed here.
Models are \emph{trained} on all available data (including both sessions), but analyses that require the RNN's hidden-state \emph{extraction} use only session-1 data. This is because the RNN analyses (but not DIVA latent analyses) were sensitive to session extraction (see Supplementary Materials for hidden state extraction ablations). 

\subsubsection*{Horizon task}
The horizon task was designed to investigate participants' exploration behaviour. In each block (originally called 'game'\cite{wilson2014humans}), participants have to choose between two options (one on average more rewarding than the other). However, before they can freely choose, the first four trials are forced choices. In these forced choices, participants either see both arms equally often or unequally often, manipulating the amount of information they have about the arms before their first free choice. There are two conditions: Participants either play long or short blocks, meaning that after the forced choices they either had one or six free choices. During each round, the participants knew whether they were playing the short or long horizon version. This allows investigating different hypotheses about exploratory behaviour. For example, whether participants exploit (choose the more rewarded arm) in the short horizon condition, or explore in a directed manner in the long horizon condition (choosing the arm they have less information about). Participants played one practice and 80 task blocks.

\paragraph*{Cognitive models.}
Only the first free choice of each block is modeled, following Wilson et al.\cite{wilson2014humans}: the forced trials define no free decision, and the model specifies no likelihood beyond the first free choice. From the four forced trials of game $g$ we compute, per arm $k$, the mean observed reward $Q_g^{k}$ and the forced-sampling count $I_g^{k}$ ($I_g^{0} + I_g^{1} = 4$). The first free choice $a_g$ follows a softmax over these quantities, with all parameters split by horizon condition $h \in \{\text{short}, \text{long}\}$:
\begin{equation}
  p(a_g = k) \;\propto\; \exp\!\left( \beta_h\, Q_g^{k} \;+\; \gamma_h\, \tfrac{I_g^{k}}{4}
  \;+\; b_h\, \mathbbm{1}\!\left[k = 0\right] \right),
  \label{eq:horizon}
\end{equation}
where $\beta_h$ is the inverse temperature (sensitivity to the experienced rewards), $\gamma_h$ the weight on the information bonus (directed exploration), and $b_h$ a bias towards arm $0$, for six parameters in total.
The simplified model is the Q-learner of Eqs.~\ref{eq:policy} and~\ref{eq:delta} ($\alpha_F = 0$; values initialised at $0.5$ and reset at every game): values are updated across the four forced trials, and the softmax is evaluated on the first free choice.

\subsubsection*{Two-armed bandit}
In this bandit, participants completed 30 blocks of 10 trials with differing reward conditions: either both arms had stable means, one arm drifted and the other was stable, or both arms drifted.\cite{gershman2018deconstructing} Witte, Thalmann$\And$Schulz ensured that reward means did not drift further apart than a mean difference of 15 over a block\cite{witte_model-based_2025}. Notably, because it was shown in piloting to increase between-subject variance, reward means in the data-generating distribution were manipulated towards an 8-point difference.

\paragraph*{Cognitive models.}
The best available model is a Kalman filter with a softmax choice rule carrying an uncertainty bonus\cite{gershman2018deconstructing}. Each arm's
reward mean is tracked by a stationary Kalman filter whose estimates $Q_t^{k}$ and variances $V_t^{k}$ start at $50$ and $100$ in every block, with observation-noise variance
$\sigma^2_\varepsilon = 16$: after observing reward $r_t$ on the chosen arm $a_t$,
\begin{equation}
  K_t = \frac{V_t^{a_t}}{V_t^{a_t} + \sigma^2_\varepsilon}, \qquad
  Q_{t+1}^{a_t} = Q_t^{a_t} + K_t\,(r_t - Q_t^{a_t}), \qquad
  V_{t+1}^{a_t} = (1 - K_t)\, V_t^{a_t},
  \label{eq:kalman_ab}
\end{equation}
while the unchosen arm's estimates are unchanged. The mean update is thus the delta rule of Eq.~\ref{eq:delta} with the Kalman gain $K_t$ as the learning rate. Choices follow
\begin{equation}
  p(a_t = k) \;\propto\; \exp\!\Big( \beta\, Q_t^{k} \;+\; \gamma \sqrt{V_t^{k}}
  \;+\; b\, \mathbbm{1}\!\left[k = 0\right] \Big),
  \label{eq:twoarmed}
\end{equation}
with inverse temperature $\beta$, uncertainty-bonus weight $\gamma$, and bias $b$ towards arm $0$. The simplified model is again the per-task Q-learner
(Eqs.~\ref{eq:policy} and~\ref{eq:delta}, $\alpha_F = 0$, values initialised at $0.5$ per block).

\subsubsection*{Restless bandit}
This bandit involved four choice options and only one round that lasted for 200 trials. Rewards were sampled around four randomly walking mean rewards $R_t^{k}$ with a standard deviation of 4. The mean rewards evolved as $R_{t+1}^{k} = \rho\, R_t^{k} + (1-\rho)\, \bar{R} + \nu_t^{k}$, with decay rate $\rho = 0.9836$, decay centre $\bar{R} = 50$, and innovations $\nu_t^{k} \sim \mathcal{N}(0, \sigma^2_\xi)$ with $\sigma^2_\xi = 7.84$. For more details, see Witte, Thalmann$\And$Schulz\cite{witte_model-based_2025}.
\paragraph*{Cognitive models.}
The best available model is a Kalman filter for a diffusing environment with an upper-confidence-bound choice rule\cite{speekenbrink2015uncertainty}.
Estimates $Q_t^{k}$ and variances $V_t^{k}$ start at $50$ and $100$. Each arm's mean is tracked with innovation variance $\sigma^2_\xi$
(matching the generative walk) and observation-noise
variance $\sigma^2_\varepsilon = 16$; the chosen arm is updated as in
Eq.~\ref{eq:kalman_ab} with predictive variance $V_t^{a_t} + \sigma^2_\xi$ in place of $V_t^{a_t}$,
the unchosen arms' variances grow by $\sigma^2_\xi$, and all estimates decay
towards a centre, $Q_{t+1}^{k} \leftarrow \rho\,Q_{t+1}^{k} +
(1-\rho)\,\bar{Q}$. Choices follow a softmax over
upper-confidence utilities,
\begin{equation}
  p(a_t = k) \;\propto\; \exp\!\Big( \beta\, Q_t^{k} \;+\;
  \gamma \sqrt{V_t^{k} + \sigma^2_\xi} \Big),
  \label{eq:restless}
\end{equation}
with inverse temperature $\beta$, uncertainty-bonus weight $\gamma$,
decay rate $\rho$ and decay centre $\bar{Q}$ as free
parameters. The simplified model is the per-task Q-learner as above,
applied to all $200$ trials.

\subsubsection*{Networks}
A learned task embedding was appended to the input of CPRNN, IDRNN and of the unconstrained RNN in every block to identify the task being performed. The DIVA embedding dimensionality was $d_z = 3$.
Posterior tempering selected $\tau = 0.5$--$1$, changing the likelihoods by less than $0.01$ nats per trial.
In the horizon task, only the first free choice of each game enters the likelihood, matching the evaluation set of the
cognitive models.

\subsection*{Generative simulation analysis}

The generative analyses test whether a subject representation supports a stronger claim than decodability: that DIVA, conditioned on the representation, reproduces that individual's behavioral signature when placed into new instantiations of the task. 

\subsubsection*{Simulating an individual's behaviour}
DIVA's policy is stochastic - it outputs probabilities from which we draw choices. We can make this sampling stochasticity explicit. Imagine that, before a given simulation run, for each simulated timestep, we draw a random number $u_t$ uniformly from $[0,1]$. Then we apply the rule that at any given timestep, the first arm whose cumulative choice probability exceeds $u_t$ is chosen. Collecting these numbers in $\omega = (u_1, \dots, u_T)$, a simulated choice trajectory is fully determined by the participant's latent $\hat{z}$, the environment $\mathcal{E}$ (the per-arm reward schedule) and $\omega$, which we write as $\mathbf{a} = f(\hat{z}, \mathcal{E}, \omega)$. 
At each trial, DIVA receives its own previous choice and the reward that choice earned in $\mathcal{E}$.
Both the policy noise and the environment are thereby explicit,
marginalisable random variables.

\subsubsection*{Behavioural Summary Statistics}
In order to analyse behaviour in this fashion, we need to compute some appropriate summary statistics of the choice trajectories. These summary statistics were determined for each dataset individually: mean regret for the synthetic and multi-task data, and perseveration for the Dezfouli et al.\ data, whose diagnostic groups differ in choice-repetition structure\cite{dezfouli2019models}. Regret is defined as the average per-trial gap between the best arm's reward and the reward of the chosen arm.
\begin{equation}
\mathcal{S}_{\mathrm{reg}}(\mathbf{a}, \mathcal{E}) \;=\; \frac{1}{T} \sum_{t=1}^{T}
\Big( \max_k r_t^{(k)} - r_t^{(a_t)} \Big),
\label{eq:regret}
\end{equation}
where $\mathcal{E}$ denotes the fact that we need access to the payoff structure of the environment (not only observed choices) to compute this metric. Perseveration is the within-block probability of repeating the previous choice,
\begin{equation}
\mathcal{S}_{\mathrm{pers}}(\mathbf{a}) \;=\; \frac{1}{T - M} \sum_{b=1}^{M} \sum_{t=2}^{T_b}
\mathbbm{1}\!\left[a_{b,t} = a_{b,t-1}\right],
\label{eq:perseverance}
\end{equation}
where $M$ is the number of blocks, $T_b$ the number of trials in block $b$, $a_{b,t}$ the choice on trial $t$ of block $b$, and $T = \sum_b T_b$, so that $T - M$ counts the trials preceded by a trial of the same block. The overall logic of this analysis applies to any summary statistic and in the following, we use $\mathcal{S}(\mathbf{a}, \mathcal{E})$ as a placeholder.

\subsubsection*{Observed and marginalised statistics} 
For every subject $i$ we computed two quantities, labelled \emph{Observed} and \emph{Env.+Noise Marg.} \emph{Observed} reflects $\mathcal{S}(\mathbf{a}_i,
\mathcal{E}_i)$, computed from the subject's actual choices in the
environment $\mathcal{E}_i$ they experienced. No model is involved. 

\emph{Env.+Noise Marg.}:
\begin{equation}
\mathbb{E}_{\mathcal{E} \sim p(\mathcal{E})}\,
\mathbb{E}_{\omega \sim p(\omega)}
\Big[ \mathcal{S}\big(f(\hat{z}_i, \mathcal{E}, \omega),
\mathcal{E}\big) \Big],
\end{equation}
is the expectation of this summary statistic over 100 draws from the task's generative distribution $p(\mathcal{E})$, each being simulated with independent policy noise.

This way the summary statistic depends on the representation $\hat{z}_i$ alone: both decision-noise variance and environment-specific variance have been integrated out, leaving the expected signature of the individual's policy. Note that for the unconstrained RNN, there is no analogous representation, as it has no mechanism to learn explicit subject-specific representations to condition a policy on.
\subsubsection*{Environment distributions} 
The environment distribution $p(\mathcal{E})$ was in each dataset the generative process of the experimental design itself: the reward-sequence generator used to create the synthetic environments and the reward-schedule generators of the two-armed bandit in case of the multi-task dataset. The Dezfouli et al.\ task requires a different notion of ``the subject's own environment''. In this task an environment is not a fixed reward sequence but a schedule: in each of the 12 blocks, one arm is designated the good arm and pays reward with one of three probabilities ($0.25$, $0.125$, or $0.08$), while the other arm pays with probability $0.05$. Which arm is good, and how rewarding it is, changes from block to block. Because rewards are drawn stochastically in response to the chosen arm, a simulated agent that makes different choices than the subject needs reward outcomes that were never observed --- literal replay of the subject's rewards is therefore undefined. To compute the simulations in the participant's exact environment, we therefore reconstructed the schedule from the available information and simulated the model on those reconstructed schedules. The schedule was recovered from the released data as follows: for each block, the authors reported the identity of the good arm. The good arm's reward probability was estimated as the observed reward rate on good-arm choices, rounded to the nearest of the three design values
. A simulation in the subject's exact environment thus faces the same sequence of block conditions the subject faced --- same good arm, same reward probability, same block length --- but with new Bernoulli reward draws for both arms on every trial. The environment-marginalised simulations instead sample entire block schedules afresh from the design's generative rules, retaining only each subject's block lengths, so that no property of the subject's particular session survives in the statistic.

\subsubsection*{Relating simulations to individual differences} 
The statistics were then related to each dataset's target. For the
continuous targets --- the ground-truth learning rate in the synthetic data and the subject's regret in the held-out horizon task for the multi-task dataset --- we report Pearson correlations between each summary statistic and the target, with $\pm 1$~s.d.\ subject-bootstrap error bars ($B = 2{,}000$) and Jeffreys--Zellner--Siow Bayes factors against $r = 0$ (see \autoref{fig:synth}e, \autoref{fig:dezfouli}c and \autoref{fig:thalmann}f). For the multi-task data, the difference between the correlations of the observed and of the marginalised statistic with the held-out horizon regret is tested via a paired $t$-test on the per-participant products of standardised scores (whose means are the two correlations), reported as a Jeffreys--Zellner--Siow Bayes factor. We additionally report a paired subject bootstrap ($B = 2{,}000$; both correlations recomputed on the same resample) with its s.d., 95\% percentile interval. For the categorical diagnostic target (Dezfouli et al.: healthy, depression, bipolar), each of the simulation schedules is summarised by the proportion of between-subject perseveration variance explained by diagnosis. For this, we use a one-way ANOVA $\eta^2$. Uncertainty is quantified by a stratified subject bootstrap ($B = 2{,}000$; resampling with replacement within each diagnostic group, preserving the observed group sizes). Each bar is annotated with an omnibus Bayes factor, indicating the evidence that the three diagnostic groups differ in that statistic based on a Bayesian one-way ANOVA (BIC approximation, computed on the full sample). Importantly, as opposed to a supervised readout, the simulation is not explicitly geared towards the target behaviour in any way. This means any resemblance to held-out task behaviour can only emerge from $\hat{z}$ driving the simulation in that direction.

\subsection*{Decoding of individual differences}

\paragraph*{General procedure.}
We asked how much of a subject-level variable can be predicted from a learned representation, using leave-one-subject-out (LOO) cross-validation throughout. To avoid information leakage, every preprocessing step was done only on the training cohort of the respective LOO step. For each held-out subject, the dimensionality reduction, the feature and target standardisation, and the regression's weight regularisation were all estimated on the remaining $n-1$ subjects and only then applied to the held-out subject. Representations wider than the DIVA latent dimensionality $d_z$ were projected onto their leading $d_z$ principal components, with the projection fitted on training subjects only, so that both architectures enter the regression with the same number of features and differences cannot reflect representational width. 

Each architecture was trained under multiple random seeds, and we treat the seeds as an ensemble rather than selecting among them: the LOO predictions of all seeds are averaged and scored once. We average at the level of predictions (rather than of representations), because representations from different seeds are not directly comparable while their predictions are. Continuous targets were decoded by ridge regression by leave-one-out cross-validation within each training fold with the penalty chosen from $\{10^{-3},\dots,10^{3}\}$ and scored by $R^2 = 1 - \sum_i (y_i - \hat y_i)^2/\sum_i (y_i - \bar y)^2$. Note that $R^2$ is negative whenever a representation predicts worse than the target mean (see, e.g., \autoref{fig:thalmann}b). Categorical targets were decoded by multinomial logistic regression with balanced class weights, and scored by the mean one-vs-rest area under the ROC curve (macro-AUC), computed from the held-out class probabilities (see \autoref{fig:dezfouli}b). Uncertainty is quantified by a nested training-set bootstrap in every human dataset --- per fold subjects' representations are resampled to form the training data, the entire per-fold read-out is refitted on each resample, and the held-out subjects remain the real ones, asking how much the prediction would move had the model been fitted to a different sample of people. We report $\pm 1$~s.d.\ across replicates, with resampling indices shared across seeds, targets, and architectures so that all comparisons are paired.

\paragraph*{Simulated data.}
The target is each agent's ground-truth learning rate $\alpha$. Unlike in the human data, we decode held-out agents, i.e. agents not used to train the networks, from DIVA's posterior mean $\mu$ ($d_z = 1$) and the RNN's trial-averaged hidden state. The step-1 embeddings of the training agents are analysed in Supplementary Section~3. Predictions were averaged over 30 seeds per fold. Uncertainty is the s.e.m.\ across the ten datasets, and evidence is reported via a paired JZS Bayes factor across datasets ($n = 10$; see \autoref{fig:synth}b).

\paragraph*{Dezfouli et al.\ data.}
The target is the three-level diagnostic group (34 healthy, 34 depression, 33 bipolar; $n = 101$). Representations are the step-1 embeddings $\hat z$ of the full-cohort models ($d_z = 8$) and the RNN's trial-averaged hidden state, each from 100 seeds. Uncertainty was estimates as specified above over $B = 1{,}000$  bootstraps. We report the mean $\pm 1$~s.d.\ and the 95\% percentile interval of the macro-AUC and compare the interval with the chance level of $0.5$. For the paired difference we report the 95\% percentile interval and the exceedance probability $P(\Delta\mathrm{AUC} > 0)$ (see \autoref{fig:dezfouli}b).

\paragraph*{Multi-task data.}
The targets are 14 questionnaire and working-memory measures of the session-1 participants ($n = 236$; working-memory measures $n = 175$). Representations are the step-1 embeddings $\hat z$ of the full-cohort models trained on all three tasks ($d_z = 3$) and the RNN's trial-averaged hidden state, each from 10 seeds. Uncertainty was modelled as specified above over $B = 500$ bootstraps (see \autoref{fig:thalmann}b). 

\subsubsection*{The exploration/exploitation principal component axis}

Beyond per-target decoding, we asked whether DIVA \emph{organises} individual differences along a dominant axis in its representation space. Each seed's representation was standardised dimension-wise across subjects and the ten seeds were concatenated into a single subjects $\times$ (seeds $\times$ dimensions) matrix, on which we ran a principal-component analysis. This way principal components capture covariation across independently trained models, rather than seed-dependent artefacts. The to-be analysed axis is defined a priori as the first principal component. The sign of a principal component is arbitrary, and we fix it by a single convention: the axis is oriented to correlate positively with subjects' switch rate in the horizon task, the task most directly probing exploration. Correlations between the axis and traits are reported with two-sided Jeffreys--Zellner--Siow Bayes factors (see \autoref{fig:thalmann}c).

Applying this analysis to the unconstrained RNN requires choices that have no counterpart on the DIVA side. The \IDRNN{}-supplied representation is a single $d_z$-dimensional vector per subject, consolidated during training and independent of how the network is later read out. The RNN has no subject-specific parameter, so a comparable representation must be constructed post hoc from its hidden dynamics, which involves heuristic choices by the modeler. One important choice is how to summarize the hidden state trajectory. Here, we chose the summary statistic most favorable to the RNN: the time-averaged hidden state. 
Further choices include which trials to average over, which subjects to include, and how to reduce the resulting $d_h$-dimensional summary to $d_z$ dimensions. Averaging over all available trials makes the summary depend on how much data a subject contributed. The problem with this is that only a subset returned for the second session and the information whether a participant returned is itself trait-associated. We therefore averaged only over first-session blocks for every subject so that all summaries cover an identical block set (the alternatives, and the confound they introduce, are characterised in Supplementary Figs.~S6--S8). The DIVA representation is subject to none of these choices, and its results were invariant across the training cohort and extraction regimes that moved the RNN's.

\section*{Acknowledgement}
We thank Can Demircan, Marcel Binz, and many other members of the Institute for Human-Centered AI for insightful discussions and/or helpful comments on the manuscript.
This work was supported by Helmholtz Munich (ES), the European Research Council (ES), the Deutsche Forschungsgemeinschaft (DFG) Emmy Noether Programme (AM; project number: 572735958), and the Lower Saxony Ministry of Science and Culture (MWK) with funds from the Volkswagen Foundation's zukunft.niedersachsen program (AM; project name: CAIMed; grant number: ZN4257).

\section*{Code and data availability}
\label{sec:dataave}
All code and data needed to reproduce the results reported in this manuscript are publicly available at \url{https://github.com/marvinmathony/DIVA}.

Claude Opus models were used for assistance in coding and text editing. All LLM-generated code and text was verified by the researchers.

\section*{Competing Interests Statement}
The authors declare no competing interests.

\bibliography{references.bib}

\begin{thebibliography}{10}
\expandafter\ifx\csname url\endcsname\relax
  \def\url#1{\texttt{#1}}\fi
\expandafter\ifx\csname urlprefix\endcsname\relax\def\urlprefix{URL }\fi
\providecommand{\bibinfo}[2]{#2}
\providecommand{\eprint}[2][]{\url{#2}}

\bibitem{wilson2019ten}
\bibinfo{author}{Wilson, R.~C.} \& \bibinfo{author}{Collins, A.~G.}
\newblock \bibinfo{title}{Ten simple rules for the computational modeling of
  behavioral data}.
\newblock \emph{\bibinfo{journal}{elife}} \textbf{\bibinfo{volume}{8}},
  \bibinfo{pages}{e49547} (\bibinfo{year}{2019}).

\bibitem{patzelt2018computational}
\bibinfo{author}{Patzelt, E.~H.}, \bibinfo{author}{Hartley, C.~A.} \&
  \bibinfo{author}{Gershman, S.~J.}
\newblock \bibinfo{title}{Computational phenotyping: Using models to understand
  individualdifferences in personality, development, and mental illness}.
\newblock \emph{\bibinfo{journal}{Personality Neuroscience}}
  \textbf{\bibinfo{volume}{1}}, \bibinfo{pages}{e18} (\bibinfo{year}{2018}).

\bibitem{huys2021advances}
\bibinfo{author}{Huys, Q.~J.}, \bibinfo{author}{Browning, M.},
  \bibinfo{author}{Paulus, M.~P.} \& \bibinfo{author}{Frank, M.~J.}
\newblock \bibinfo{title}{Advances in the computational understanding of mental
  illness}.
\newblock \emph{\bibinfo{journal}{Neuropsychopharmacology}}
  \textbf{\bibinfo{volume}{46}}, \bibinfo{pages}{3--19} (\bibinfo{year}{2021}).

\bibitem{christakou2013neural}
\bibinfo{author}{Christakou, A.} \emph{et~al.}
\newblock \bibinfo{title}{Neural and psychological maturation of
  decision-making in adolescence and young adulthood}.
\newblock \emph{\bibinfo{journal}{Journal of cognitive neuroscience}}
  \textbf{\bibinfo{volume}{25}}, \bibinfo{pages}{1807--1823}
  (\bibinfo{year}{2013}).

\bibitem{huys2013mapping}
\bibinfo{author}{Huys, Q.~J.}, \bibinfo{author}{Pizzagalli, D.~A.},
  \bibinfo{author}{Bogdan, R.} \& \bibinfo{author}{Dayan, P.}
\newblock \bibinfo{title}{Mapping anhedonia onto reinforcement learning: a
  behavioural meta-analysis}.
\newblock \emph{\bibinfo{journal}{Biology of mood \& anxiety disorders}}
  \textbf{\bibinfo{volume}{3}}, \bibinfo{pages}{12} (\bibinfo{year}{2013}).

\bibitem{schurr2024dynamic}
\bibinfo{author}{Schurr, R.}, \bibinfo{author}{Reznik, D.},
  \bibinfo{author}{Hillman, H.}, \bibinfo{author}{Bhui, R.} \&
  \bibinfo{author}{Gershman, S.~J.}
\newblock \bibinfo{title}{Dynamic computational phenotyping of human
  cognition}.
\newblock \emph{\bibinfo{journal}{Nature Human Behaviour}}
  \textbf{\bibinfo{volume}{8}}, \bibinfo{pages}{917--931}
  (\bibinfo{year}{2024}).

\bibitem{eckstein2021reinforcement}
\bibinfo{author}{Eckstein, M.~K.}, \bibinfo{author}{Wilbrecht, L.} \&
  \bibinfo{author}{Collins, A.~G.}
\newblock \bibinfo{title}{What do reinforcement learning models measure?
  interpreting model parameters in cognition and neuroscience}.
\newblock \emph{\bibinfo{journal}{Current opinion in behavioral sciences}}
  \textbf{\bibinfo{volume}{41}}, \bibinfo{pages}{128--137}
  (\bibinfo{year}{2021}).

\bibitem{eckstein2022interpretation}
\bibinfo{author}{Eckstein, M.~K.} \emph{et~al.}
\newblock \bibinfo{title}{The interpretation of computational model parameters
  depends on the context}.
\newblock \emph{\bibinfo{journal}{Elife}} \textbf{\bibinfo{volume}{11}},
  \bibinfo{pages}{e75474} (\bibinfo{year}{2022}).

\bibitem{gershman2016empirical}
\bibinfo{author}{Gershman, S.~J.}
\newblock \bibinfo{title}{Empirical priors for reinforcement learning models}.
\newblock \emph{\bibinfo{journal}{Journal of Mathematical Psychology}}
  \textbf{\bibinfo{volume}{71}}, \bibinfo{pages}{1--6} (\bibinfo{year}{2016}).

\bibitem{witte_model-based_2025}
\bibinfo{author}{Witte, K.}, \bibinfo{author}{Thalmann, M.} \&
  \bibinfo{author}{Schulz, E.}
\newblock \bibinfo{title}{Model-based exploration is measurable across tasks
  but not linked to personality and psychiatric assessments}.
\newblock \emph{\bibinfo{journal}{Scientific Reports}}
  \textbf{\bibinfo{volume}{15}}, \bibinfo{pages}{27479} (\bibinfo{year}{2025}).
\newblock \urlprefix\url{https://www.nature.com/articles/s41598-025-09152-2}.

\bibitem{eckstein2026hybrid}
\bibinfo{author}{Eckstein, M.~K.}, \bibinfo{author}{Summerfield, C.},
  \bibinfo{author}{Daw, N.~D.} \& \bibinfo{author}{Miller, K.~J.}
\newblock \bibinfo{title}{Hybrid neural--cognitive models reveal how memory
  shapes human reward learning}.
\newblock \emph{\bibinfo{journal}{Nature Human Behaviour}}
  \bibinfo{pages}{1--16} (\bibinfo{year}{2026}).

\bibitem{binz2025foundation}
\bibinfo{author}{Binz, M.} \emph{et~al.}
\newblock \bibinfo{title}{A foundation model to predict and capture human
  cognition}.
\newblock \emph{\bibinfo{journal}{Nature}} \textbf{\bibinfo{volume}{644}},
  \bibinfo{pages}{1002--1009} (\bibinfo{year}{2025}).

\bibitem{miller2023cognitive}
\bibinfo{author}{Miller, K.}, \bibinfo{author}{Eckstein, M.},
  \bibinfo{author}{Botvinick, M.} \& \bibinfo{author}{Kurth-Nelson, Z.}
\newblock \bibinfo{title}{Cognitive model discovery via disentangled rnns}.
\newblock \emph{\bibinfo{journal}{Advances in Neural Information Processing
  Systems}} \textbf{\bibinfo{volume}{36}}, \bibinfo{pages}{61377--61394}
  (\bibinfo{year}{2023}).

\bibitem{peterson2021using}
\bibinfo{author}{Peterson, J.~C.}, \bibinfo{author}{Bourgin, D.~D.},
  \bibinfo{author}{Agrawal, M.}, \bibinfo{author}{Reichman, D.} \&
  \bibinfo{author}{Griffiths, T.~L.}
\newblock \bibinfo{title}{Using large-scale experiments and machine learning to
  discover theories of human decision-making}.
\newblock \emph{\bibinfo{journal}{Science}} \textbf{\bibinfo{volume}{372}},
  \bibinfo{pages}{1209--1214} (\bibinfo{year}{2021}).

\bibitem{ji2025discovering}
\bibinfo{author}{Ji-An, L.}, \bibinfo{author}{Benna, M.~K.} \&
  \bibinfo{author}{Mattar, M.~G.}
\newblock \bibinfo{title}{Discovering cognitive strategies with tiny recurrent
  neural networks}.
\newblock \emph{\bibinfo{journal}{Nature}} \textbf{\bibinfo{volume}{644}},
  \bibinfo{pages}{993--1001} (\bibinfo{year}{2025}).

\bibitem{song2021using}
\bibinfo{author}{Song, M.}, \bibinfo{author}{Niv, Y.} \& \bibinfo{author}{Cai,
  M.}
\newblock \bibinfo{title}{Using recurrent neural networks to understand human
  reward learning}.
\newblock In \emph{\bibinfo{booktitle}{Proceedings of the annual meeting of the
  cognitive science society}}, vol.~\bibinfo{volume}{43}
  (\bibinfo{year}{2021}).

\bibitem{agrawal2020scaling}
\bibinfo{author}{Agrawal, M.}, \bibinfo{author}{Peterson, J.~C.} \&
  \bibinfo{author}{Griffiths, T.~L.}
\newblock \bibinfo{title}{Scaling up psychology via scientific regret
  minimization}.
\newblock \emph{\bibinfo{journal}{Proceedings of the National Academy of
  Sciences}} \textbf{\bibinfo{volume}{117}}, \bibinfo{pages}{8825--8835}
  (\bibinfo{year}{2020}).

\bibitem{reichman2024machine}
\bibinfo{author}{Reichman, D.}, \bibinfo{author}{Peterson, J.~C.} \&
  \bibinfo{author}{Griffiths, T.~L.}
\newblock \bibinfo{title}{Machine learning for modeling human decisions.}
\newblock \emph{\bibinfo{journal}{Decision}} \textbf{\bibinfo{volume}{11}},
  \bibinfo{pages}{619} (\bibinfo{year}{2024}).

\bibitem{katahira2025excessive}
\bibinfo{author}{Katahira, K.}
\newblock \bibinfo{title}{Excessive flexibility? recurrent neural networks can
  accommodate individual differences in reinforcement learning through
  in-context adaptation}.
\newblock \emph{\bibinfo{journal}{Computational Brain \& Behavior}}
  \bibinfo{pages}{1--28} (\bibinfo{year}{2025}).

\bibitem{vaswani2017attention}
\bibinfo{author}{Vaswani, A.} \emph{et~al.}
\newblock \bibinfo{title}{Attention is all you need}.
\newblock \emph{\bibinfo{journal}{Advances in Neural Information Processing
  Systems}} \textbf{\bibinfo{volume}{30}} (\bibinfo{year}{2017}).

\bibitem{dezfouli2019models}
\bibinfo{author}{Dezfouli, A.}, \bibinfo{author}{Griffiths, K.},
  \bibinfo{author}{Ramos, F.}, \bibinfo{author}{Dayan, P.} \&
  \bibinfo{author}{Balleine, B.~W.}
\newblock \bibinfo{title}{Models that learn how humans learn: The case of
  decision-making and its disorders}.
\newblock \emph{\bibinfo{journal}{PLoS computational biology}}
  \textbf{\bibinfo{volume}{15}}, \bibinfo{pages}{e1006903}
  (\bibinfo{year}{2019}).

\bibitem{horvath2021human}
\bibinfo{author}{Horvath, L.} \emph{et~al.}
\newblock \bibinfo{title}{Human belief state-based exploration and exploitation
  in an information-selective symmetric reversal bandit task}.
\newblock \emph{\bibinfo{journal}{Computational Brain \& Behavior}}
  \textbf{\bibinfo{volume}{4}}, \bibinfo{pages}{442--462}
  (\bibinfo{year}{2021}).

\bibitem{cools2002defining}
\bibinfo{author}{Cools, R.}, \bibinfo{author}{Clark, L.},
  \bibinfo{author}{Owen, A.~M.} \& \bibinfo{author}{Robbins, T.~W.}
\newblock \bibinfo{title}{Defining the neural mechanisms of probabilistic
  reversal learning using event-related functional magnetic resonance imaging}.
\newblock \emph{\bibinfo{journal}{The journal of neuroscience}}
  \textbf{\bibinfo{volume}{22}}, \bibinfo{pages}{4563--4567}
  (\bibinfo{year}{2002}).

\bibitem{behrens2007learning}
\bibinfo{author}{Behrens, T.~E.}, \bibinfo{author}{Woolrich, M.~W.},
  \bibinfo{author}{Walton, M.~E.} \& \bibinfo{author}{Rushworth, M.~F.}
\newblock \bibinfo{title}{Learning the value of information in an uncertain
  world}.
\newblock \emph{\bibinfo{journal}{Nature neuroscience}}
  \textbf{\bibinfo{volume}{10}}, \bibinfo{pages}{1214--1221}
  (\bibinfo{year}{2007}).

\bibitem{bartolo2020prefrontal}
\bibinfo{author}{Bartolo, R.} \& \bibinfo{author}{Averbeck, B.~B.}
\newblock \bibinfo{title}{Prefrontal cortex predicts state switches during
  reversal learning}.
\newblock \emph{\bibinfo{journal}{Neuron}} \textbf{\bibinfo{volume}{106}},
  \bibinfo{pages}{1044--1054} (\bibinfo{year}{2020}).

\bibitem{palminteri2016computational}
\bibinfo{author}{Palminteri, S.}, \bibinfo{author}{Kilford, E.~J.},
  \bibinfo{author}{Coricelli, G.} \& \bibinfo{author}{Blakemore, S.-J.}
\newblock \bibinfo{title}{The computational development of reinforcement
  learning during adolescence}.
\newblock \emph{\bibinfo{journal}{PLoS computational biology}}
  \textbf{\bibinfo{volume}{12}}, \bibinfo{pages}{e1004953}
  (\bibinfo{year}{2016}).

\bibitem{nussenbaum2019reinforcement}
\bibinfo{author}{Nussenbaum, K.} \& \bibinfo{author}{Hartley, C.~A.}
\newblock \bibinfo{title}{Reinforcement learning across development: What
  insights can we draw from a decade of research?}
\newblock \emph{\bibinfo{journal}{Developmental cognitive neuroscience}}
  \textbf{\bibinfo{volume}{40}}, \bibinfo{pages}{100733}
  (\bibinfo{year}{2019}).

\bibitem{modirshanechi2025novelty}
\bibinfo{author}{Modirshanechi, A.}, \bibinfo{author}{Lin, W.-H.},
  \bibinfo{author}{Xu, H.~A.}, \bibinfo{author}{Herzog, M.~H.} \&
  \bibinfo{author}{Gerstner, W.}
\newblock \bibinfo{title}{Novelty as a drive of human exploration in complex
  stochastic environments}.
\newblock \emph{\bibinfo{journal}{Proceedings of the National Academy of
  Sciences}} \textbf{\bibinfo{volume}{122}}, \bibinfo{pages}{e2502193122}
  (\bibinfo{year}{2025}).

\bibitem{rmus2026generating}
\bibinfo{author}{Rmus, M.}, \bibinfo{author}{Jagadish, A.~K.},
  \bibinfo{author}{Mathony, M.}, \bibinfo{author}{Ludwig, T.} \&
  \bibinfo{author}{Schulz, E.}
\newblock \bibinfo{title}{Generating computational cognitive models using large
  language models}.
\newblock \emph{\bibinfo{journal}{Advances in Neural Information Processing
  Systems}} \textbf{\bibinfo{volume}{38}}, \bibinfo{pages}{87796--87833}
  (\bibinfo{year}{2026}).

\bibitem{eltetHo2026atlas}
\bibinfo{author}{{\'E}ltet{\H{o}}, N.}, \bibinfo{author}{Daw, N.~D.},
  \bibinfo{author}{Stachenfeld, K.~L.} \& \bibinfo{author}{Miller, K.~J.}
\newblock \bibinfo{title}{Atlas: Active theory learning for automated science}.
\newblock \emph{\bibinfo{journal}{arXiv preprint arXiv:2606.12386}}
  (\bibinfo{year}{2026}).

\bibitem{kasenberg2026ai}
\bibinfo{author}{Kasenberg, D.} \emph{et~al.}
\newblock \bibinfo{title}{Ai-discovered cognitive models reveal novel insights
  into human and animal learning}.
\newblock \emph{\bibinfo{journal}{bioRxiv}} \bibinfo{pages}{2026--05}
  (\bibinfo{year}{2026}).

\bibitem{jagadish2026closing}
\bibinfo{author}{Jagadish, A.~K.} \emph{et~al.}
\newblock \bibinfo{title}{Closing the loop to discover psychological theories
  with an automated cognitive scientist}.
\newblock \emph{\bibinfo{journal}{arXiv preprint arXiv:2606.26448}}
  (\bibinfo{year}{2026}).

\bibitem{sutton1998reinforcement}
\bibinfo{author}{Sutton, R.~S.}, \bibinfo{author}{Barto, A.~G.} \&
  \bibinfo{author}{Barto, A.}
\newblock \emph{\bibinfo{title}{Reinforcement learning: An introduction}},
  vol.~\bibinfo{volume}{1} (\bibinfo{publisher}{MIT press Cambridge},
  \bibinfo{year}{1998}).

\bibitem{dezfouli2019disentangled}
\bibinfo{author}{Dezfouli, A.} \emph{et~al.}
\newblock \bibinfo{title}{Disentangled behavioural representations}.
\newblock \emph{\bibinfo{journal}{Advances in neural information processing
  systems}} \textbf{\bibinfo{volume}{32}} (\bibinfo{year}{2019}).

\bibitem{cronbach1957two}
\bibinfo{author}{Cronbach, L.~J.}
\newblock \bibinfo{title}{The two disciplines of scientific psychology.}
\newblock \emph{\bibinfo{journal}{American psychologist}}
  \textbf{\bibinfo{volume}{12}}, \bibinfo{pages}{671} (\bibinfo{year}{1957}).

\bibitem{newell1973you}
\bibinfo{author}{Newell, A.}
\newblock \bibinfo{title}{You can't play 20 questions with nature and win:
  Projective comments on the papers of this symposium}  (\bibinfo{year}{1973}).

\bibitem{soto2017short}
\bibinfo{author}{Soto, C.~J.} \& \bibinfo{author}{John, O.~P.}
\newblock \bibinfo{title}{Short and extra-short forms of the big five
  inventory--2: The bfi-2-s and bfi-2-xs}.
\newblock \emph{\bibinfo{journal}{Journal of Research in Personality}}
  \textbf{\bibinfo{volume}{68}}, \bibinfo{pages}{69--81}
  (\bibinfo{year}{2017}).

\bibitem{oswald2015development}
\bibinfo{author}{Oswald, F.~L.}, \bibinfo{author}{McAbee, S.~T.},
  \bibinfo{author}{Redick, T.~S.} \& \bibinfo{author}{Hambrick, D.~Z.}
\newblock \bibinfo{title}{The development of a short domain-general measure of
  working memory capacity}.
\newblock \emph{\bibinfo{journal}{Behavior research methods}}
  \textbf{\bibinfo{volume}{47}}, \bibinfo{pages}{1343--1355}
  (\bibinfo{year}{2015}).

\bibitem{von2016no}
\bibinfo{author}{Von~Bastian, C.~C.}, \bibinfo{author}{Souza, A.~S.} \&
  \bibinfo{author}{Gade, M.}
\newblock \bibinfo{title}{No evidence for bilingual cognitive advantages: A
  test of four hypotheses.}
\newblock \emph{\bibinfo{journal}{Journal of Experimental Psychology: General}}
  \textbf{\bibinfo{volume}{145}}, \bibinfo{pages}{246} (\bibinfo{year}{2016}).

\bibitem{ree2008distinguishing}
\bibinfo{author}{Ree, M.~J.}, \bibinfo{author}{French, D.},
  \bibinfo{author}{MacLeod, C.} \& \bibinfo{author}{Locke, V.}
\newblock \bibinfo{title}{Distinguishing cognitive and somatic dimensions of
  state and trait anxiety: Development and validation of the state-trait
  inventory for cognitive and somatic anxiety (sticsa)}.
\newblock \emph{\bibinfo{journal}{Behavioural and Cognitive Psychotherapy}}
  \textbf{\bibinfo{volume}{36}}, \bibinfo{pages}{313--332}
  (\bibinfo{year}{2008}).

\bibitem{kroenke2001phq}
\bibinfo{author}{Kroenke, K.}, \bibinfo{author}{Spitzer, R.~L.} \&
  \bibinfo{author}{Williams, J.~B.}
\newblock \bibinfo{title}{The phq-9: validity of a brief depression severity
  measure}.
\newblock \emph{\bibinfo{journal}{Journal of general internal medicine}}
  \textbf{\bibinfo{volume}{16}}, \bibinfo{pages}{606--613}
  (\bibinfo{year}{2001}).

\bibitem{watson1988development}
\bibinfo{author}{Watson, D.}, \bibinfo{author}{Clark, L.~A.} \&
  \bibinfo{author}{Tellegen, A.}
\newblock \bibinfo{title}{Development and validation of brief measures of
  positive and negative affect: the panas scales.}
\newblock \emph{\bibinfo{journal}{Journal of personality and social
  psychology}} \textbf{\bibinfo{volume}{54}}, \bibinfo{pages}{1063}
  (\bibinfo{year}{1988}).

\bibitem{hedge2018reliability}
\bibinfo{author}{Hedge, C.}, \bibinfo{author}{Powell, G.} \&
  \bibinfo{author}{Sumner, P.}
\newblock \bibinfo{title}{The reliability paradox: Why robust cognitive tasks
  do not produce reliable individual differences}.
\newblock \emph{\bibinfo{journal}{Behavior research methods}}
  \textbf{\bibinfo{volume}{50}}, \bibinfo{pages}{1166--1186}
  (\bibinfo{year}{2018}).

\bibitem{enkavi2019large}
\bibinfo{author}{Enkavi, A.~Z.} \emph{et~al.}
\newblock \bibinfo{title}{Large-scale analysis of test--retest reliabilities of
  self-regulation measures}.
\newblock \emph{\bibinfo{journal}{Proceedings of the National Academy of
  Sciences}} \textbf{\bibinfo{volume}{116}}, \bibinfo{pages}{5472--5477}
  (\bibinfo{year}{2019}).

\bibitem{bommasani2021opportunities}
\bibinfo{author}{Bommasani, R.} \emph{et~al.}
\newblock \bibinfo{title}{On the opportunities and risks of foundation models}.
\newblock \emph{\bibinfo{journal}{arXiv preprint arXiv:2108.07258}}
  (\bibinfo{year}{2021}).

\bibitem{zhu2026using}
\bibinfo{author}{Zhu, J.-Q.}, \bibinfo{author}{Xie, H.},
  \bibinfo{author}{Arumugam, D.}, \bibinfo{author}{Wilson, R.} \&
  \bibinfo{author}{Griffiths, T.~L.}
\newblock \bibinfo{title}{Using reinforcement learning to train large language
  models to explain human decisions}.
\newblock In \emph{\bibinfo{booktitle}{International Conference on Learning
  Representations}}, vol. \bibinfo{volume}{2026}, \bibinfo{pages}{29670--29692}
  (\bibinfo{year}{2026}).

\bibitem{kargupta2025cognitive}
\bibinfo{author}{Kargupta, P.} \emph{et~al.}
\newblock \bibinfo{title}{Cognitive foundations for reasoning and their
  manifestation in llms}.
\newblock \emph{\bibinfo{journal}{arXiv preprint arXiv:2511.16660}}
  (\bibinfo{year}{2025}).

\bibitem{zhang2026using}
\bibinfo{author}{Zhang, L.}, \bibinfo{author}{Jagadish, A.~K.},
  \bibinfo{author}{Lake, B.~M.} \& \bibinfo{author}{Griffiths, T.~L.}
\newblock \bibinfo{title}{Using probabilistic programs to train inductive
  reasoning in large language models}.
\newblock \emph{\bibinfo{journal}{arXiv preprint arXiv:2606.09856}}
  (\bibinfo{year}{2026}).

\bibitem{ying2026coggym}
\bibinfo{author}{Ying, L.} \emph{et~al.}
\newblock \bibinfo{title}{Coggym: Towards large-scale comparative evaluation of
  human and machine cognition}.
\newblock \emph{\bibinfo{journal}{arXiv preprint arXiv:2609.21259}}
  (\bibinfo{year}{2026}).

\bibitem{chen2025learning}
\bibinfo{author}{Chen, Y.-Y.} \emph{et~al.}
\newblock \bibinfo{title}{Learning to represent individual differences for
  choice decision making}.
\newblock \emph{\bibinfo{journal}{arXiv preprint arXiv:2503.21704}}
  (\bibinfo{year}{2025}).

\bibitem{zhao2026latent}
\bibinfo{author}{Zhao, B.}
\newblock \emph{\bibinfo{title}{Latent Variable Learning Facilitates
  Data-Driven Theory Development in Human Decision-Making: The Moderational
  Learning Framework}}.
\newblock Master's thesis, \bibinfo{school}{The Ohio State University}
  (\bibinfo{year}{2026}).

\bibitem{asano2026cross}
\bibinfo{author}{Asano, H.}, \bibinfo{author}{Suganuma, H.},
  \bibinfo{author}{Mori, R.} \& \bibinfo{author}{Baba, Y.}
\newblock \bibinfo{title}{Cross-centaur: Modeling individual decision-making
  across psychological tasks with language models}.
\newblock In \emph{\bibinfo{booktitle}{Proceedings of the 2026 Conference on
  Empirical Methods in Natural Language Processing}},
  \bibinfo{pages}{50868--50890} (\bibinfo{year}{2026}).

\bibitem{xiong2025dynamicrl}
\bibinfo{author}{Xiong, H.-D.}, \bibinfo{author}{LI, J.},
  \bibinfo{author}{Mattar, M.~G.} \& \bibinfo{author}{Wilson, R.}
\newblock \bibinfo{title}{Dynamicrl: Data-driven estimation of trial-by-trial
  reinforcement learning parameters}.
\newblock In \emph{\bibinfo{booktitle}{Proceedings of the Annual Meeting of the
  Cognitive Science Society}}, vol.~\bibinfo{volume}{47}
  (\bibinfo{year}{2025}).

\bibitem{kobayashi2025emergent}
\bibinfo{author}{Kobayashi, S.} \emph{et~al.}
\newblock \bibinfo{title}{Emergent temporal abstractions in autoregressive
  models enable hierarchical reinforcement learning}.
\newblock \emph{\bibinfo{journal}{arXiv preprint arXiv:2512.20605}}
  (\bibinfo{year}{2025}).

\bibitem{wenzel2020cold}
\bibinfo{author}{Wenzel, F.} \emph{et~al.}
\newblock \bibinfo{title}{How good is the {B}ayes posterior in deep neural
  networks really?}
\newblock In \emph{\bibinfo{booktitle}{Proceedings of the 37th International
  Conference on Machine Learning}}, vol. \bibinfo{volume}{119} of
  \emph{\bibinfo{series}{Proceedings of Machine Learning Research}},
  \bibinfo{pages}{10248--10259} (\bibinfo{publisher}{PMLR},
  \bibinfo{year}{2020}).

\bibitem{efron2016computer}
\bibinfo{author}{Efron, B.} \& \bibinfo{author}{Hastie, T.}
\newblock \emph{\bibinfo{title}{Computer age statistical inference}}
  (\bibinfo{publisher}{Cambridge University Press}, \bibinfo{year}{2016}).

\bibitem{huys2012bonsai}
\bibinfo{author}{Huys, Q.~J.} \emph{et~al.}
\newblock \bibinfo{title}{Bonsai trees in your head: how the pavlovian system
  sculpts goal-directed choices by pruning decision trees}.
\newblock \emph{\bibinfo{journal}{PLoS computational biology}}
  \textbf{\bibinfo{volume}{8}}, \bibinfo{pages}{e1002410}
  (\bibinfo{year}{2012}).

\bibitem{huys2015interplay}
\bibinfo{author}{Huys, Q.~J.} \emph{et~al.}
\newblock \bibinfo{title}{Interplay of approximate planning strategies}.
\newblock \emph{\bibinfo{journal}{Proceedings of the National Academy of
  Sciences}} \textbf{\bibinfo{volume}{112}}, \bibinfo{pages}{3098--3103}
  (\bibinfo{year}{2015}).

\bibitem{manna2026learning}
\bibinfo{author}{Manna, R.} \emph{et~al.}
\newblock \bibinfo{title}{Learning is a fundamental source of individuality}.
\newblock \emph{\bibinfo{journal}{eLife}} \textbf{\bibinfo{volume}{15}},
  \bibinfo{pages}{RP111235} (\bibinfo{year}{2026}).

\bibitem{dezfouli_models_2019}
\bibinfo{author}{Dezfouli, A.}, \bibinfo{author}{Griffiths, K.},
  \bibinfo{author}{Ramos, F.}, \bibinfo{author}{Dayan, P.} \&
  \bibinfo{author}{Balleine, B.~W.}
\newblock \bibinfo{title}{Models that learn how humans learn: {The} case of
  decision-making and its disorders}.
\newblock \emph{\bibinfo{journal}{PLOS Computational Biology}}
  \textbf{\bibinfo{volume}{15}}, \bibinfo{pages}{e1006903}
  (\bibinfo{year}{2019}).
\newblock \urlprefix\url{https://dx.plos.org/10.1371/journal.pcbi.1006903}.

\bibitem{wilson2014humans}
\bibinfo{author}{Wilson, R.~C.}, \bibinfo{author}{Geana, A.},
  \bibinfo{author}{White, J.~M.}, \bibinfo{author}{Ludvig, E.~A.} \&
  \bibinfo{author}{Cohen, J.~D.}
\newblock \bibinfo{title}{Humans use directed and random exploration to solve
  the explore--exploit dilemma.}
\newblock \emph{\bibinfo{journal}{Journal of experimental psychology: General}}
  \textbf{\bibinfo{volume}{143}}, \bibinfo{pages}{2074} (\bibinfo{year}{2014}).

\bibitem{gershman2018deconstructing}
\bibinfo{author}{Gershman, S.~J.}
\newblock \bibinfo{title}{Deconstructing the human algorithms for exploration}.
\newblock \emph{\bibinfo{journal}{Cognition}} \textbf{\bibinfo{volume}{173}},
  \bibinfo{pages}{34--42} (\bibinfo{year}{2018}).

\bibitem{speekenbrink2015uncertainty}
\bibinfo{author}{Speekenbrink, M.} \& \bibinfo{author}{Konstantinidis, E.}
\newblock \bibinfo{title}{Uncertainty and exploration in a restless bandit
  problem}.
\newblock \emph{\bibinfo{journal}{Topics in cognitive science}}
  \textbf{\bibinfo{volume}{7}}, \bibinfo{pages}{351--367}
  (\bibinfo{year}{2015}).

\end{thebibliography}


\begin{thebibliography}{1}
\expandafter\ifx\csname url\endcsname\relax
  \def\url#1{\texttt{#1}}\fi
\expandafter\ifx\csname urlprefix\endcsname\relax\def\urlprefix{URL }\fi
\providecommand{\bibinfo}[2]{#2}
\providecommand{\eprint}[2][]{\url{#2}}

\bibitem{dezfouli2019disentangled}
\bibinfo{author}{Dezfouli, A.} \emph{et~al.}
\newblock \bibinfo{title}{Disentangled behavioural representations}.
\newblock \emph{\bibinfo{journal}{Advances in neural information processing
  systems}} \textbf{\bibinfo{volume}{32}} (\bibinfo{year}{2019}).

\bibitem{akiba2019optuna}
\bibinfo{author}{Akiba, T.}, \bibinfo{author}{Sano, S.},
  \bibinfo{author}{Yanase, T.}, \bibinfo{author}{Ohta, T.} \&
  \bibinfo{author}{Koyama, M.}
\newblock \bibinfo{title}{Optuna: A next-generation hyperparameter optimization
  framework}.
\newblock In \emph{\bibinfo{booktitle}{Proceedings of the 25th ACM SIGKDD
  International Conference on Knowledge Discovery \& Data Mining}},
  \bibinfo{pages}{2623--2631} (\bibinfo{year}{2019}).

\bibitem{bergstra2011algorithms}
\bibinfo{author}{Bergstra, J.}, \bibinfo{author}{Bardenet, R.},
  \bibinfo{author}{Bengio, Y.} \& \bibinfo{author}{K{\'e}gl, B.}
\newblock \bibinfo{title}{Algorithms for hyper-parameter optimization}.
\newblock \emph{\bibinfo{journal}{Advances in neural information processing
  systems}} \textbf{\bibinfo{volume}{24}} (\bibinfo{year}{2011}).

\bibitem{witte_model-based_2025}
\bibinfo{author}{Witte, K.}, \bibinfo{author}{Thalmann, M.} \&
  \bibinfo{author}{Schulz, E.}
\newblock \bibinfo{title}{Model-based exploration is measurable across tasks
  but not linked to personality and psychiatric assessments}.
\newblock \emph{\bibinfo{journal}{Scientific Reports}}
  \textbf{\bibinfo{volume}{15}}, \bibinfo{pages}{27479} (\bibinfo{year}{2025}).
\newblock \urlprefix\url{https://www.nature.com/articles/s41598-025-09152-2}.

\end{thebibliography}
}

\end{document}


\maketitle

\tableofcontents

\clearpage

\section{Predictive value of the individual-difference latent}
\label{sec:predictive_value}
In the results of the main text, we observed that predictive performance of DIVA was in tendency worse than that of the unconstrained RNN. This is puzzling at first sight, because the embeddings add representational capacity to the model and should, if anything, improve predictive performance. However, the main-text likelihoods do not test this directly, because they evaluate DIVA on a set of held-out test participants as opposed to held-out trials of participants in the training set. The issue with this is that we do not have embeddings for test participants. That is one of the reasons for the distillation of the embedding distribution into IDRNN in the second step of the training pipeline (the other reason being adherence to the formalism of Eq. 1 in the main text). That is, in the second step of the training pipeline, we distill the embedding distribution into IDRNN and it then has to causally infer the subject specific participant representation, based on the trial sequences of unseen participants. Thus, the setup in our main text does not directly test the predictive performance gained by the embeddings. This is why we here test the predictive performance on held-out trials of exactly those participants that the embeddings were trained on.

\begin{figure}[h!]
    \centering \includegraphics[width=.9\textwidth]{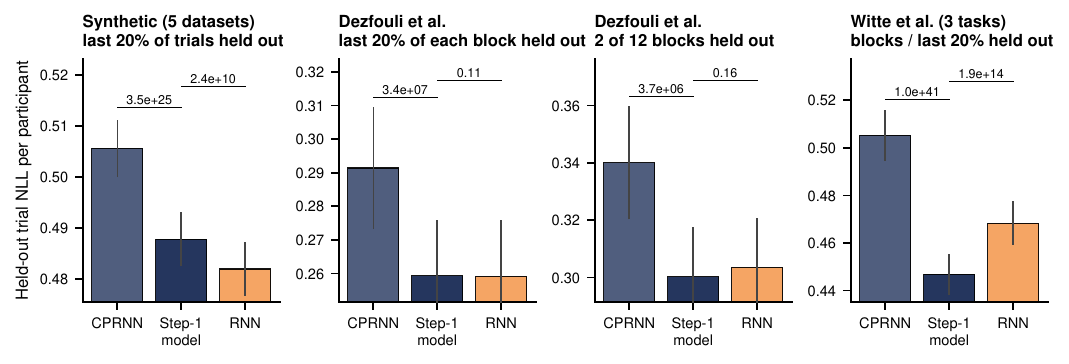}
    \vspace{0.1cm}
    \singlespacing  \caption{ \footnotesize
    \textbf{Predictive performance afforded by embeddings.} For every
    participant, 20\,\% of trials are held out. The step-1 model (CPRNN and embeddings) and the
    unconstrained RNN are fitted to the remaining 80\,\%. Held-out trials are either the last 20\,\% of every
sequence (synthetic: the last 40 of the single 200-trial sequence; Dezfouli: the last 20\,\% of each of the 12
blocks; restless task: the last 40 trials of each 200-trial session) or a random 20\,\% of a participant's blocks
(Dezfouli: 2 of 12 blocks; 2-armed task: 6 of 30 ten-trial blocks; horizon task: 16 of 80 games). For the 175
multi-task participants who completed both sessions, the 2-armed and horizon counts double (12 of 60 blocks,
32 of 160 games), drawn across both sessions. CPRNN: the fitted CPRNN with
    the embedding set to zero; Step-1 model: the same CPRNN conditioned on the participant's own embedding; the second step of DIVA (distillation into IDRNN) is not run.
    Hyperparameters are the full-cohort values of Table~\ref{tab:hyperparameters}; two (synthetic) or three
    (Dezfouli, multi-task) seeds, averaged per participant. Bars indicate mean held-out negative log-likelihood per
    trial. Error bars are SEM across participants ($n = 1000$, 101, 101, 238). Tests are paired JZS BF$_{10}$
    (CPRNN vs step-1 model, RNN vs step-1 model); $p < 0.001$ for all contrasts except RNN vs step-1 model in the Dezfouli data ($p = 0.982$, last 20\,\% of each block; $p = 0.388$, held-out blocks; Table~\ref{tab:teststats_si}).
    }
    \label{fig:within_p_fit}
\end{figure}

To measure how much predictive information the step-1 embeddings themselves carry, we hold out 20\,\% of
every participant's own trials, fit the first step of the training pipeline and the unconstrained RNN on the remaining 80\,\%, and
score the held-out trials with every participant conditioned on their own fitted embedding
(Fig.~\ref{fig:within_p_fit}). We call the result the step-1 model: CPRNN conditioned on the participant's own
fitted embedding $\hat{z}_i$. It is not the full DIVA pipeline, because the second step is never run. Conditioning on the embedding improves prediction over CPRNN with the embedding set to zero
in every dataset (by 0.018--0.059 nats per trial; all tests of this section are listed in Table~\ref{tab:teststats_si}), so the embeddings hold
participant-specific information that is predictive of trials they were not fitted to. Against the
unconstrained RNN, the picture is mixed. In case of the synthetic data, the
RNN is slightly ahead (0.482 vs 0.488). In the Dezfouli data, the two are indistinguishable (held-out blocks: 0.303 vs 0.300; last 20\% of each block: 0.259 vs 0.259). In the multi-task data, where two of the three tasks consist of short blocks, the step-1 model is ahead overall (0.447 vs 0.468). We read this as in-context learning by the RNN: given
enough of a participant's choices at test time, it infers the underlying latent (participant identity) from the sequence
itself and profits from this at test time. On trials without such context, the step-1 model can still condition on
the embedding, but the RNN cannot, putting the former at an advantage. In the following, we conduct tests to investigate this interpretation. 

To follow the logic of the following tests, it is instructive to understand how we expose the models to the data and measure their performance: At test time, we input all of a given participant's data, but only measure the predictive performance on the part of the data the model was not trained on. Hidden states are always reset at
block boundaries. This means that if the split happens within a block, the prediction of the first held-out trials is informed by previous trials of this sequence, because the hidden state carries that information (a warm start). If the split happens across blocks this is not the case (cold start), because the hidden state is reset at the start of each block. Hence, we end up with three hypotheses: a) when the split happens within a block and enough trials precede the held-out trials, the RNN should perform at least as well as the step-1 model; b) when the split happens across blocks, or within a block after too few trials, the step-1 model should outperform the RNN, provided the held-out sequence is itself too short for the RNN to infer subject identity; c) within a held-out block, the RNN should improve relative to the step-1 model as a function of how many trials of that block it has processed.

First, the multi-task data contain the above contrast within the same participant. In the restless task the last 40 trials of each 200-trial session are held out, so the RNN processes 160 trials of the participant before its first test-time prediction, addressing hypothesis a). The RNN's predictive performance was better than that of the step-1 model (0.684 vs 0.703), in line with hypothesis a). In the 2-armed and horizon tasks, short whole blocks are held out, so the RNN enters each held-out block with a cold-start (2-armed) or four \emph{forced} choices (horizon), addressing hypothesis b). In line, with our hypothesis, we find that it predicts substantially worse than the step-1 model (2-armed: 0.453 vs 0.416; horizon: 0.329 vs 0.295). 

Second, the Dezfouli data with long whole blocks held out allows investigating the RNN's improvement over trials, addressing hypothesis c). Importantly, none of the trials in a held-out block were training targets, so any improvement within the block is in-context learning. In line with our hypothesis, on the first ten trials of a held-out block the step-1 model is ahead by 0.042 nats; from trial 11 to 50 the two models are indistinguishable (0.306 vs 0.306), and after trial 50 the RNN is marginally ahead ($-0.004$ nats). The change from the first ten trials to those after 50 is $-0.047$ nats. The sign of the difference between the models flipping indicates that this is not just a consequence of later trials being easier to predict. 

One question remaining is how many trials the RNN needs to infer participant identity. The Dezfouli block split places the answer at about ten trials: the RNN performs worse on the first ten trials of a held-out block and matches the step-1 model from trial 11 on. The horizon task probes the lower end of this range, since its games offer four forced choices before the first free choice and at most five more before the last. Here the RNN performs worse than the step-1 model throughout: by 0.047 nats on the first free choice of the games with six free choices and still by 0.031 nats on the later choices of the same games, in line with hypothesis b).

Taken together, the RNN learns to infer subject identity, as its catching up within held-out Dezfouli blocks and its predictive performance lead in the restless task show, but it needs about ten trials of the current sequence to make this inference. When it has access to this many trials, it matches or outperforms the step-1 model. Where blocks are shorter than that, the step-1 model's advantage is that it does not have to infer subject identity in-context. It seems that where in-context learning has enough trials, this is a better mechanism of adapting to between-subject variance than embeddings. Why this is the case is unclear.

Note that the horizon task in Fig.~\ref{fig:within_p_fit} is scored on all free choices of the held-out games, whereas the main text scores only the first. Under the main-text convention the combined multi-task panel reads 0.510 (step-1 model) vs 0.528 (RNN), and no conclusion changes.

\clearpage

\section{Per-task versus joint training on the multi-task data}
\label{sec:pertask_joint}
\begin{figure}[h!]
    \centering \includegraphics[width=.75\textwidth]{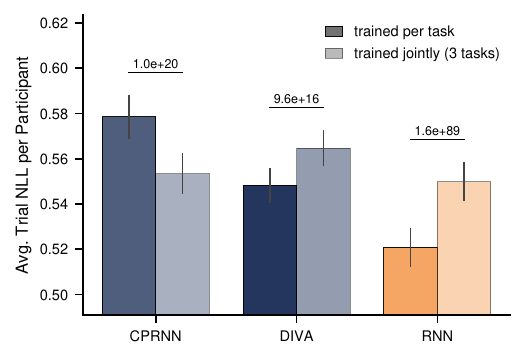}
    \vspace{0.1cm}
    \singlespacing  \caption{ \footnotesize
    \textbf{Per-task versus joint training on the multi-task data.} Held-out likelihood of models trained separately on each task and of one model trained jointly on all three tasks. Evaluation as in the main text (see Methods). Hyperparameters selected per fold by the inner cross-validation with 15 seeds per configuration. Bars indicate the mean held-out negative log-likelihood per trial. We weight the averages of the per-task fitted models by trial count to make them comparable to the cross-task fitted averages. Error bars indicate SEM across participants. Tests are paired JZS BF$_{10}$, joint vs.\ per task ($p < 0.001$ for all three; Table~\ref{tab:teststats_si}). }
    \label{fig:thalmann_pertask_vs_joint}
\end{figure}

The main text shows that training on more tasks improves the trait readouts of the latent, but leaves open how joint training affects predictive fit. We therefore compare, for the same participants and evaluated trials, models trained separately on each task with one model trained jointly on all three (Fig.~\ref{fig:thalmann_pertask_vs_joint}). It is striking that the CPRNN is the only model that profits from joint training (0.578 to 0.553; tests in Table~\ref{tab:teststats_si}). DIVA gets worse (0.548 to 0.565) and so does the RNN (0.521 to 0.550). Hence, models that can exploit participant identity, implicitly through in-context inference (RNN) or explicitly through the latent (DIVA), gain nothing from the additional tasks, and their predictive performance is even hurt by them. The model that is denied participant-specific information at test time (the CPRNN is trained with the latent but evaluated without it) profits from the additional data. 

\clearpage

\section{Step-1 embeddings versus step-2 posteriors}
\label{sec:amortisation}
\begin{figure}[h!]
    \centering \includegraphics[width=\textwidth]{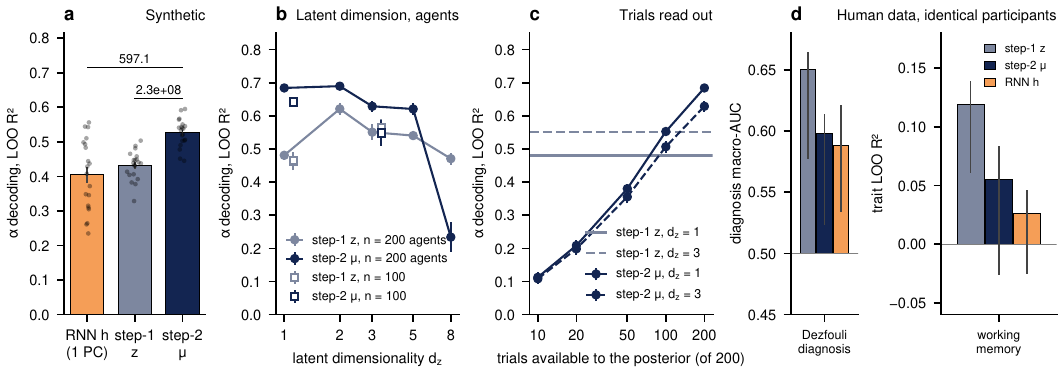}
    \vspace{0.1cm}
    \singlespacing \caption{\footnotesize
    \textbf{When the second step improves on the embedding it is distilled from.} All read-outs are leave-one-out ridge regressions
    on the participants the models were trained on, so that the step-1 embedding $\hat z$ and the step-2 posterior mean $\mu$ exist for
    the same people. The RNN's time-averaged hidden state is projected to the same number of dimensions inside every fold.
    \textbf{a}, Decoding of the learning rate
    $\alpha$ from the RNN's $h$ first principal component, $\hat z$ and $\mu$ (averaged over 30 seeds and 3 folds per dataset; $n = 20$ datasets, the ten of the main text and ten further
    simulated datasets). Dots show datasets, error bars indicate SEM and numbers give paired JZS BF$_{10}$ ($p < 0.001$ for both).
    \textbf{b}, Comparing representational quality of $\hat{z}$ and $\mu$ while varying number of simulated participants (agents) and latent dimensionality. Circles show models retrained with $d_z \in \{1, 2, 3, 5, 8\}$ on all 200 simulated participants,
    squares show models retrained with $d_z \in \{1, 3\}$ on a random half of the agents. Points indicate the mean $\pm$ SEM over ten datasets, five seeds each.
    \textbf{c}, The 200-simulated-participants models of b with $d_z = 1$ and $d_z = 3$, read out from the first 10 to 200 trials of every agent. The
    embedding is fitted to all 200 trials and is therefore constant.
    \textbf{d}, Human data, from $\hat z$, $\mu$ and the RNN hidden state. The left axis shows the diagnosis macro-AUC (Dezfouli et al., $d_z = 8$, procedure of Fig.~3b with 30 seeds, $n = 101$). Its bars start at chance, which is roughly $0.5$ (Methods of the main text). The right axis shows trait $R^2$ (multi-task data, procedure of Fig.~4b, 10 seeds; working memory $n = 175$). Bars show the estimates on the full training set, and error bars indicate 95 \% percentile intervals of training-set bootstraps run as in the main text (B = 1,000 and 500).}
    \label{fig:amortisation}
\end{figure}

DIVA carries two possible representations of a participant. The step-1 embedding $\hat z_i$ is a free parameter fitted to that participant's
own choices. The step-2 posterior mean $\mu_i$ is IDRNN's estimate of $\hat z_i$ from the participant's behaviour, distilled from the step-1 embedding distribution. The main text decodes $\alpha$ from $\mu$ on the simulated data (Fig.~2b) but reads traits and
diagnoses from $\hat z$ on the human data (Figs.~3b and 4b--d). This section asks when the second step improves on the embedding it
was distilled from, and why the answer differs between the datasets.

\paragraph{On the simulated data the posterior is the better representation.}
On identical training agents the step-1 embedding decodes $\alpha$ no better than the RNN's first principal component ($R^2 = 0.43$
vs.\ $0.41$), whereas the step-2 posterior decodes it better than both ($0.53$; ahead of the embedding in 20 and of the RNN in 18 of 20 datasets; \autoref{fig:amortisation}a; all tests of this section are listed in Table~\ref{tab:teststats_si}). 

\paragraph{Two conditions limiting the second step.} Two quantities govern how well IDRNN can learn the mapping from behaviour to embedding: the dimensionality of the embedding it has to reproduce, and the amount of behaviour it learns the mapping from. We varied both on the simulated data, keeping every other hyperparameter at its published value (\autoref{fig:amortisation}b,
c). \emph{Latent dimensionality:} With 200 agents the posterior stays ahead of the embedding from $d_z = 1$ to $d_z = 5$ (by $0.20$,
$0.07$, $0.08$ and $0.08$) but falls behind by $0.24$ at $d_z = 8$. The amount of variance in the embedding that the posterior accounts for, measured as the leave-one-out $R^2$ of $\hat z$ predicted from $\mu$,
drops from $0.60$ to $0.03$ over the same range, and falls at every step in all ten datasets (not shown). \emph{Agents.} Halving the number of agents shrinks the advantage at $d_z = 1$
($+0.18$) and removes it at $d_z = 3$ ($-0.02$), while the embedding's own $\alpha$
information is unchanged. \emph{Trials.} Reading the $d_z = 1$ models out from the first 10, 20, 50 or 100 of the 200 trials gives
$R^2 = 0.11$, $0.21$, $0.38$ and $0.55$: the posterior needs about 75 trials to catch up with the embedding, and about 130 at
$d_z = 3$. With ten trials, the length of a 2-armed block or a horizon game in the multi-task data, it retains a quarter ($d_z = 1$) to a fifth ($d_z = 3$) of the
$\alpha$ information the embedding holds.

\paragraph{The human datasets lie on the unfavourable side of both conditions.}
The human datasets use $d_z = 8$ (Dezfouli et al.) and $d_z = 3$ (multi-task data) and have 101 and 175 participants, where the simulation gives the posterior at best a small
advantage ($d_z = 3$) or a clear disadvantage ($d_z = 8$), and their behaviour is less deterministic than that of a fixed-$\alpha$ agent. Given these conditions, it makes sense that the IDRNN posterior loses to the emedding. Read out on the same participants as the
embedding (\autoref{fig:amortisation}d), the posterior accounts for a tenth to a sixth of the variance in the embedding (leave-one-out $R^2$ of $\hat z$ predicted from $\mu$: $0.10$ for
Dezfouli et al., $0.16$ for the multi-task data, against $0.60$ in the one-dimensional simulation; not shown) and is the weaker read-out in
both datasets: diagnosis AUC $0.650$ vs.\ $0.598$ (embedding ahead in 97\% of paired resamples) and working memory $R^2 = 0.119$ vs.\
$0.055$ (99\%). The full capacity of IDRNN latents thus remains to be tested in human datasets that favor low-dimensional subject representations, include many participants and contain long sequences of behaviour.

\clearpage

\section{Dezfouli et al. 2019 latent representations}
\label{sec:dezfouli_latents}

\begin{figure}[h!]
    \centering 
    \includegraphics[width=.9\textwidth]{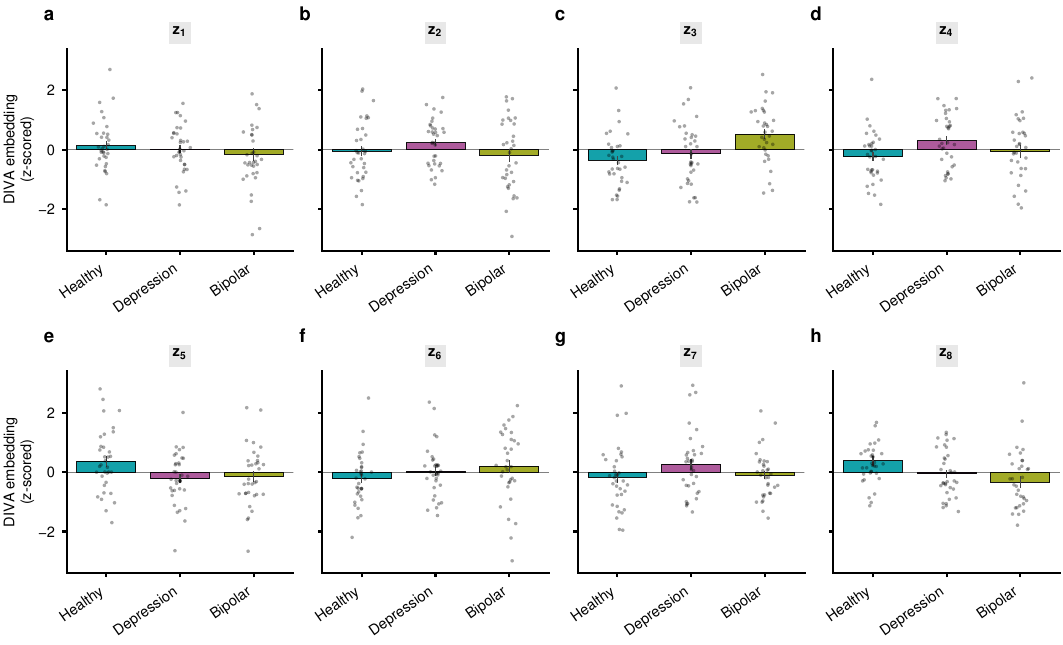}
    \vspace{0.1cm}
    \singlespacing  \caption{ \footnotesize
    \textbf{Eight-dimensional subject-embedding space and diagnostic groups.} Individual z-scored DIVA subject embedding dimensions (canonical model, $d_z = 8$), by diagnostic group. Dimension 3 separates the groups (bipolar above healthy; one-way ANOVA $\mathrm{BF}_{10} = 17.7$) and dimension 8 orders them weakly in the opposite direction ($\mathrm{BF}_{10} = 1.0$); the remaining dimensions show no group difference ($\mathrm{BF}_{10} \le 0.32$; $p$-values in Table~\ref{tab:teststats_si}). On both dimensions representations of depressed participants overlap with healthy and bipolar, in accordance with Dezfouli et al.\ \cite{dezfouli2019disentangled}. Single dimensions of one seed should not be over-interpreted, as rotations are arbitrary. The read-out of Fig.~3b uses all eight dimensions and 100 seeds.}
    \label{fig:embedding_space}
\end{figure}

\clearpage

\section{Network architecture, search settings and selected hyperparameters}

\begin{figure}[h!]
    \centering
    \includegraphics[width=.9\textwidth]{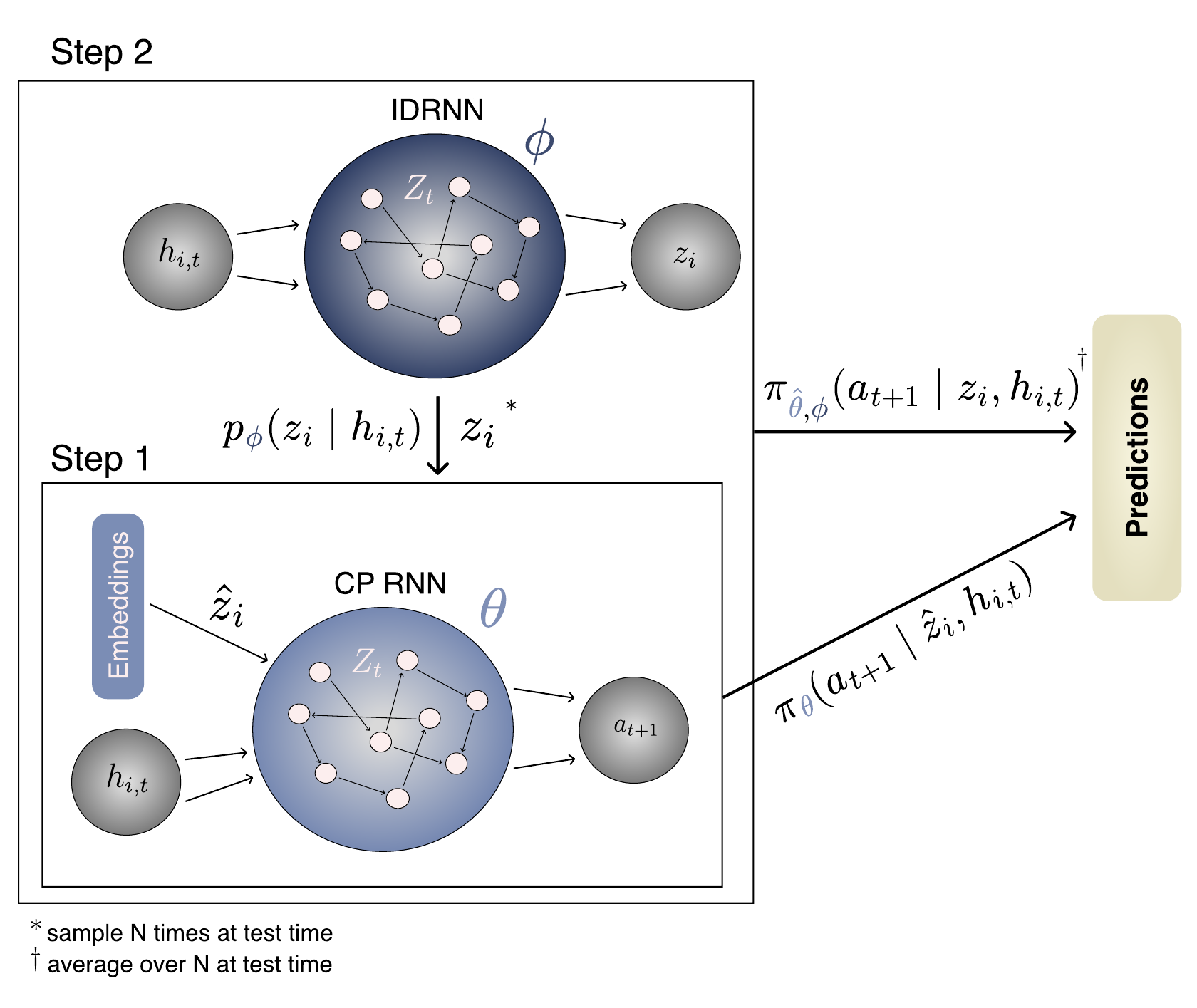}
    \vspace{0.1cm}
    \singlespacing \caption{ \footnotesize
    \textbf{Two-step training of DIVA.} Step 1 fits a shared GRU network, CPRNN, together with one free embedding $z_i$ per training participant. $z_i$ sets CPRNN's initial hidden state and is appended to its input at every trial. Step 2 freezes CPRNN and trains a second GRU network, IDRNN, that maps a participant's history to a Gaussian posterior over latent identity estimates. This posterior is trained to reflect the already learned embeddings $z_i$ and to drive the frozen CPRNN. At test time $z_i$ is inferred causally and marginalized over (via Monte Carlo sampling). The
    unconstrained RNN has the same architecture as CPRNN without $z$.}
    \label{fig:architecture_overview}
\end{figure}

\paragraph{Architecture.}
CPRNN and IDRNN are single-layer GRUs with the same number of hidden units $H$. In CPRNN,
$z_i$ enters twice: a linear transformation of $z_i$ provides the initial hidden state, and $z_i$ is concatenated
to the input at every trial. For block-structured data the
CPRNN's hidden state is re-initialised from $z_i$ at every block boundary, so that participant
identity persists across blocks only through $z_i$. The unconstrained RNN restarts from a zero state
at every block. IDRNN maps its final hidden state through two linear heads to $\mu_i$ and
$\log\sigma_i^{2}$. The first-step embeddings are
initialised from $\mathcal{N}(0, I)$. The task embedding of the multi-task models is learnable, has four
dimensions and is learned for CPRNN and IDRNN separately.

\paragraph{Dataset-specific settings.}
\emph{Inputs.} On every trial, the networks receive the previous trial's choice and reward. The first trial of
every block receives a vector of zeros. The encodings and examples are given in Table~\ref{tab:input_encoding}.
\begin{table}[h!]
\centering \footnotesize
\begin{tabular}{p{1.7cm}p{5.2cm}p{7.6cm}}
\toprule
Dataset & Features & Example: previous trial $\rightarrow$ input \\
\midrule
Synthetic & arm 1 rewarded, arm 2 rewarded, arm 1 chosen, arm 2 chosen (binary) & arm 1, rewarded $\rightarrow (1, 0, 1, 0)$; arm 2, rewarded $\rightarrow (0, 1, 0, 1)$ \\
Dezfouli & choice (0 = arm 1, 1 = arm 2), reward (0 or 1) & arm 2, rewarded $\rightarrow (1, 1)$; arm 1, unrewarded $\rightarrow (0, 0)$ \\
Multi-task & choice one-hot over four options, reward in points divided by 100 & 2-armed task, option 2, 47 points $\rightarrow (0, 1, 0, 0, 0.47)$; restless task, option 3, 49 points $\rightarrow (0, 0, 1, 0, 0.49)$ \\
\bottomrule
\end{tabular}
\caption{\footnotesize Input encodings. For each dataset, the features the networks receive on every trial, and
example inputs produced by a given previous trial. The first trial of every block receives a vector of zeros.}
\label{tab:input_encoding}
\end{table}
In the horizon task, the four forced choices enter as inputs in the same way but are not used in evaluation.

\emph{IDRNN sequence.} For the Dezfouli and multi-task data, IDRNN runs as one continuous sequence over all of a participant's trials, so the posterior accumulates evidence across blocks and tasks. The synthetic data consist of a single block.

\emph{Prediction loss in step 2.} For the multi-task data the per-block mean cross-entropy is averaged with equal weight per block, so that the 200-trial restless block does not dominate the 10-trial and single-choice blocks. For the other datasets it is the mean over all observed trials.

\emph{Dezfouli third stage.} An optional short joint fine-tuning of IDRNN and CPRNN with a trial-by-trial posterior (learning rate $5\times10^{-4}$) was included in the search with 0 or 400 epochs. 0 was selected in two of three folds and for the full-cohort model.

\paragraph{Search budget.}
The training durations searched were $\{200, 1000, 3000\}$ epochs for step 1 and $\{1000, 3000\}$ for step 2. The unconstrained RNN trains for up to 3000 epochs with the epoch selected by the inner cross-validation. The resulting 72-point DIVA grid (144 for Dezfouli because of the additional hyperparameter length of the third stage) was searched with Optuna\cite{akiba2019optuna}. Optuna is a hyperparameter-optimisation framework whose Tree-structured Parzen Estimator sampler (TPE)\cite{bergstra2011algorithms} uses the validation losses of the runs completed so far to propose the next configuration from the region of the grid that has performed best --- rather than sampling the grid at random or exhaustively. We used it because evaluating the entire hyperparameter grid is computationally prohibitive. The budget was 16 runs per outer fold for the synthetic data and 80 for Dezfouli. This was adapted empirically, as it turned out that we had to search for good hyperparameter settings for longer in the Dezfouli dataset. Because the multi-task models are an order of magnitude more expensive to train, their candidate hyperparameter set was sampled with 16 random configurations per fold (same 72-point candidate set as for the other datasets) instead of an Optuna search. The selected values fall in the same region as for the other datasets ($\lambda = 0.2$ in six of nine folds, 3000 step-1 epochs in all). The per-fold winners for all datasets are listed in Table~\ref{tab:hyperparameters}. They were retrained from 30 seeds
(synthetic) 100 seeds (Dezfouli) or 15 seeds (multi-task) for the held-out likelihoods.

\begin{table}[h!]
\centering \footnotesize
\begin{tabular}{lllccccc}
\toprule
Dataset & Model & Fit & $d_z$ & $\lambda$ & $H$ & step-1 ep. & step-2 ep. \\
\midrule
Synthetic (10 datasets) & DIVA & per fold\textsuperscript{a} & 1 & 0.2 & 10 & 3000 & 3000\textsuperscript{b} \\
                        & DIVA & full cohort & 1 & 0.2 & 10 & 3000 & 3000 \\
                        & RNN   & per fold\textsuperscript{a} & -- & -- & 10\textsuperscript{c} & -- & $\le 3000$ \\
                        & RNN   & full cohort & -- & -- & 10\textsuperscript{d} & -- & 3000 \\
\addlinespace
Dezfouli & DIVA & fold 0 & 8 & 0.2 & 10 & 3000 & 1000 \\
         & DIVA & fold 1 & 8 & 0.2 & 5  & 3000 & 3000 \\
         & DIVA & fold 2 & 8 & 0.2 & 10 & 3000 & 3000\textsuperscript{e} \\
         & DIVA & full cohort & 8 & 0.2 & 10 & 3000 & 3000 \\
         & RNN   & all fits    & -- & -- & 15 & -- & $\le 3000$ \\
\addlinespace
Multi-task, 2-armed  & DIVA & fold 0 & 3 & 0.2   & 5  & 3000 & 3000 \\
                     & DIVA & fold 1 & 3 & 0.2   & 10 & 3000 & 3000 \\
                     & DIVA & fold 2 & 3 & 0.05  & 15 & 3000 & 3000 \\
Multi-task, restless & DIVA & fold 0 & 3 & 0.2   & 15 & 3000 & 1000 \\
                     & DIVA & fold 1 & 3 & 0.2   & 15 & 3000 & 1000 \\
                     & DIVA & fold 2 & 3 & 0.05  & 15 & 3000 & 3000 \\
Multi-task, horizon  & DIVA & fold 0 & 3 & 0.2   & 15 & 3000 & 1000 \\
                     & DIVA & fold 1 & 3 & 0.2   & 10 & 3000 & 3000 \\
                     & DIVA & fold 2 & 3 & 0.001 & 10 & 3000 & 3000 \\
Multi-task, 3 tasks  & DIVA & full cohort & 3 & 0.2 & 10 & 3000 & 1000 \\
Multi-task           & RNN   & all fits    & -- & -- & 15 & -- & $\le 3000$ \\
\bottomrule
\end{tabular}
\caption{\footnotesize Selected hyperparameters. $d_z$ fixed a priori except for the Dezfouli data (Section~\ref{sec:dz_ablation}; their other hyperparameters were selected at $d_z = 3$); $\lambda$ distillation weight;
$H$ hidden units, shared by IDRNN and CPRNN; step-1 and step-2 epochs as selected by the inner
cross-validation. Per-fold rows are the outer-fold winners behind the held-out likelihoods; full-cohort
rows are the models behind the latent-space analyses. Multi-task held-out likelihoods come from one
model per task with three outer folds each.
\textsuperscript{a}30 outer folds (10 datasets $\times$ 3 folds); modal values shown.
\textsuperscript{b}20 of 30 folds; the remaining folds selected 1000.
\textsuperscript{c}19 of 30 folds; 15 in 10 folds and 5 in 1 fold.
\textsuperscript{d}8 of 10 datasets; 15 for the other two.
\textsuperscript{e}Plus 400 epochs of the optional third training stage.}
\label{tab:hyperparameters}
\end{table}

\clearpage

\section{Session coverage and the extraction of participant representations}
\label{sec:coverage}

\begin{figure}[h!]
    \centering \includegraphics[width=.9\textwidth]{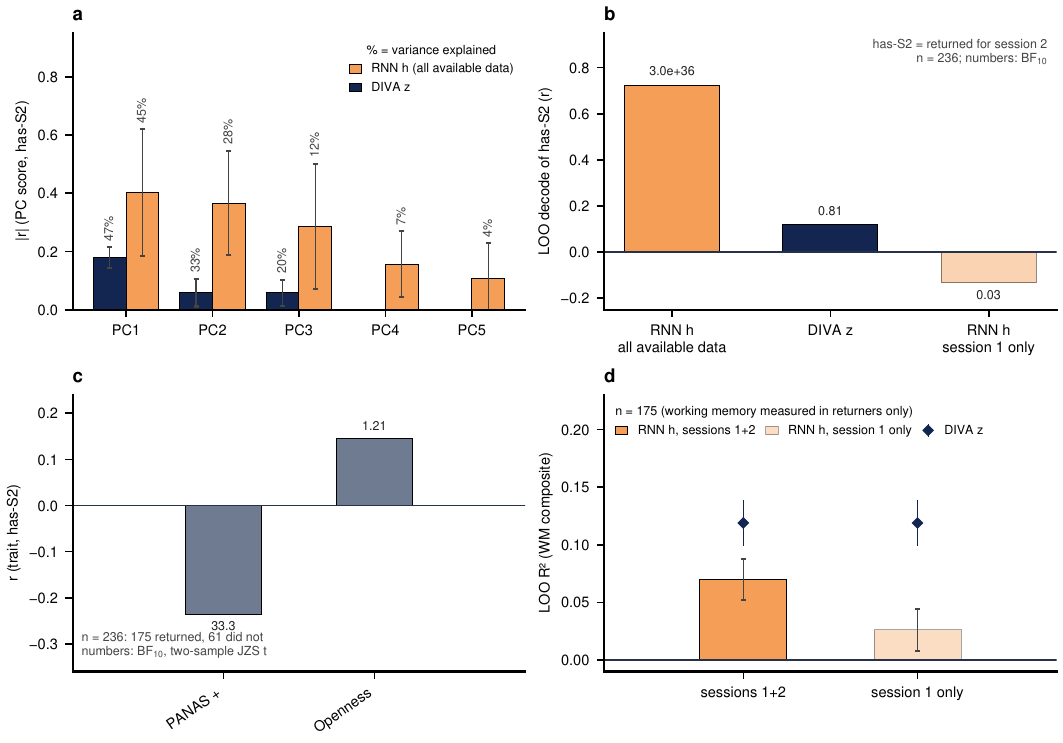}
    \vspace{0.1cm}
    \singlespacing  \caption{ \footnotesize
    \textbf{Session coverage is encoded in the RNN's hidden-state average and shapes its readouts.} has-S2 denotes whether a participant returned for session 2 (175 of 236 did).
    \textbf{a}, Absolute Pearson correlation between principal-components of the participant representations and has-S2, for the RNN's all-available-data average $\bar{h}$ (PC1--5) and DIVA's $\hat{z}_i$ (PC1--3). Bars and error bars are mean and SD over 10 model seeds, numbers indicate the variance explained by
    each component.
    \textbf{b}, Leave-one-out decodability of has-S2. Here, to illustrate that the regression used in the main text can capture the binary has-S2 information, we predict has-S2 using ridge regression. The reported $r$ is then the point-biserial correlation between the leave-one-out prediction and has-S2 ($n = 236$). Numbers are one-sided $\mathrm{BF}_{10}$ (one-sided $p < 0.001$ for the RNN's all-available-data average, $0.034$ for DIVA's $z$ and $0.980$ for the RNN's session-1 average). 
    \textbf{c}, People that did not return for a second session tended to report higher positive affect in the first session. The bars show the point-biserial correlation between each trait and has-S2. Numbers are two-sample JZS $\mathrm{BF}_{10}$ of a two-sample Welch's $t$-test for returners versus non-returners ($p$-values can be found in Table~\ref{tab:teststats_si}).
    \textbf{d}, Leave-one-out $R^{2}$ of the working-memory composite under two extraction regimes: RNN $h$ as bars, DIVA $z$ as diamonds ($n = 175$). Working memory was measured in returners only, so for these participants all available data comprise both sessions. DIVA's two values coincide because $z$ does not depend on extraction. Error bars in \textbf{d} are SDs over 500 train-resample bootstraps.}
    \label{fig:coverage_confound}
\end{figure}

\paragraph{Why extraction matters for one architecture and not the other.}
Participants in the multi-task dataset from Witte, Thalmann $\And$ Schulz\cite{witte_model-based_2025} were invited to two sessions, and 61 of the 236 who completed session 1 did not return for session 2. Both models, DIVA and RNN, were trained on all pooled behaviour, so both are equally informed. They differ in how a participant becomes a representation. DIVA consolidates each participant into a trained latent $\hat{z}$ during learning. Nothing is extracted afterwards. The RNN has no participant-specific parameter, so its representation must be computed post hoc. Here, we do this via the trial-averaged hidden state $\bar h$ over some set of that participant's trials, reduced to the dimensionality of $\hat{z}$ by PCA. Which trials enter that average is an analysis choice, and in a cohort with unequal session coverage it is a consequential one (\autoref{fig:coverage_confound}). We compare three regimes: \emph{all available data} (each participant averaged over every trial they contributed, $n = 236$), \emph{session 1 only} (the set of trials that each participant shares, $n = 236$; the convention of the main text) and \emph{returners, sessions 1+2} (participants who completed both sessions, $n = 175$).

\paragraph{The RNN's hidden-state average encodes who returned.}
Under all available data, the return indicator (has-S2) correlates with the RNN's first three principal components ($|r| \approx 0.40$, $0.37$ and $0.29$, \autoref{fig:coverage_confound}a) and is decodable from $\bar h$ with near certainty (leave-one-out $r = 0.72$; \autoref{fig:coverage_confound}b; all tests of this section are listed in Table~\ref{tab:teststats_si}). It is not decodable from DIVA's $z$ ($r = 0.12$) nor from the RNN's session-1-only average ($r = -0.13$, at the leave-one-out null). Returning is not random: non-returners report higher positive affect (point-biserial $r = -0.24$ with returning) and slightly lower openness ($r = 0.14$; \autoref{fig:coverage_confound}c). Hence, has-S2 is decodable from the hidden states of RNN if these are extracted over both sessions and also correlates with some personality traits. However, has-S2 is not decodable from hidden states extracted purely from the first session (see \autoref{fig:coverage_confound}b), indicating that it is not a behavioural readout, but rather an artefact of summarising two sessions.

\paragraph{Readouts under the three hidden state extraction regimes.}
\autoref{fig:coverage_confound}d demonstrates that the RNN's readouts move with the extraction regime. With all available data it decodes the working-memory composite at $R^2 = 0.070$; with session 1 only, this readout drops to $0.026$. Because working memory was measured in returners only, both values come from the same 175 participants, so the drop reflects how the hidden states are extracted rather than which participants are included. DIVA's working-memory readout ($R^2 = 0.119$) is invariant to extraction by construction. None of the questionnaire measures was decodable by either model under any regime, including the returners cohort ($R^2 \le 0.002$ throughout; not shown).

\begin{figure}[h!]
    \centering \includegraphics[width=.6\textwidth]{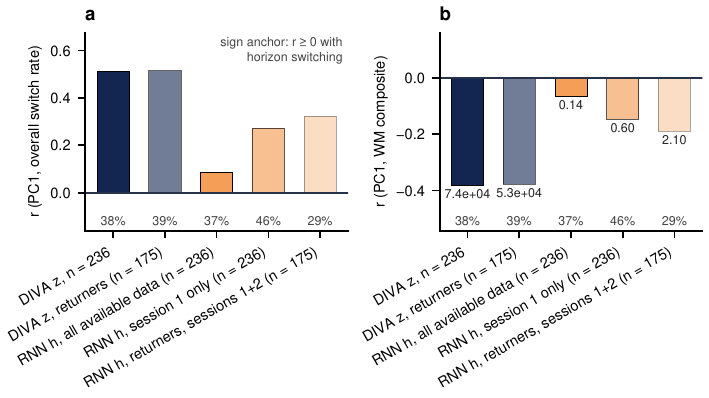}
    \vspace{0.1cm}
    \singlespacing  \caption{ \footnotesize
    \textbf{The exploration axis is DIVA's first principal component in every scenario and never the RNN's.} The consensus axis is defined as the first principal component of the pooled, per-seed standardised participant representations (10 seeds). Behaviour fixes only its sign ($r \geq 0$ with the switch rate in the horizon task). Bars give the Pearson correlation of this component with \textbf{a}, the overall switch rate across all three tasks (as in main-text Fig.~4d) and \textbf{b}, the working-memory composite, for five extraction scenarios: DIVA $z$ on all session-1 participants ($n = 236$) and on returners ($n = 175$); RNN $h$ with all available data ($n = 236$), session 1 only ($n = 236$) and returners with both sessions ($n = 175$). In \textbf{b}, working memory is available for $n = 175$ in every scenario, i.e. without the two participants who completed only session 2, who are included in Fig.~4c ($n = 177$). Numbers in \textbf{b} are two-sided $\mathrm{BF}_{10}$ ($p$-values in Table~\ref{tab:teststats_si}). The grey labels give the variance explained by the first component.}
    \label{fig:pc1_axis_scenarios}
\end{figure}

\paragraph{The RNN never develops a working-memory--exploration axis; DIVA always does.}
The readouts above ask how much information a supervised readout can extract from each representation. The main text makes a stronger claim about DIVA: that its dominant latent dimension, found without reference to any measure, is an exploration axis that carries working memory. Because session coverage is encoded in the RNN's hidden-state average, we checked that neither this claim nor the absence of such an axis in the RNN depends on the cohort or on the extraction. We defined the axis identically for both models and in every scenario, as the first principal component of the pooled per-seed representations, with behaviour used only to fix its sign, and computed it in all five cohort-by-extraction scenarios (\autoref{fig:pc1_axis_scenarios}). DIVA's first component tracked the overall switch rate ($r = 0.51$) and working memory in both of its scenarios ($\mathrm{BF}_{10} = 7.4\times10^{4}$ and $5.3\times10^{4}$). The RNN's first component tracked switching with session-1 extraction and in returners ($r = 0.27$ and $0.32$; $0.09$ with all available data), but the evidence that it carried working memory was at most anecdotal in each of its three scenarios ($\mathrm{BF}_{10} = 0.14$, $0.60$ and $2.1$ for all available data, session 1 only and returners). DIVA's working-memory--exploration axis is therefore invariant to cohort and extraction, and the RNN's lack of one is not an extraction artefact.

\begin{figure}[h!]
    \centering \includegraphics[width=.3\textwidth]{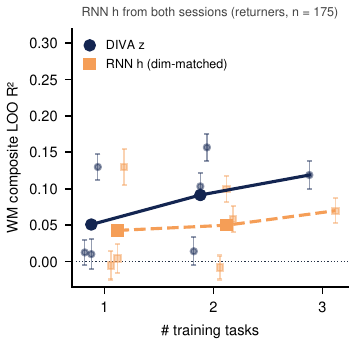}
    \vspace{0.1cm}
    \singlespacing  \caption{ \footnotesize
    \textbf{Task scaling of the working-memory readout with the RNN's hidden state averaged over both sessions.} Same analysis as main-text Fig.~4e, but with the RNN's representation extracted from both sessions instead of session 1 only. Working memory was measured in returners only ($n = 175$). Each small symbol is the seed-averaged leave-one-out $R^{2}$ of a model trained on one task constellation (three single-task, three two-task and one three-task constellation), with error bars giving the SD over 500 train-resample bootstraps. Lines connect the means over constellations at each number of training tasks. DIVA's readout is higher than the RNN's at every number of training tasks.}
    \label{fig:datascaling_regimes}
\end{figure}

\paragraph{Task scaling under the RNN's most favourable extraction.}
The main text reports that DIVA retains its working-memory readout as tasks are added during training, whereas the RNN's readout is occluded (Fig.~4e). Because the RNN's working-memory readout depends on the extraction, we repeated this analysis with the RNN's hidden state averaged over both sessions, the regime in which its readout is highest (\autoref{fig:datascaling_regimes}). In this regime the RNN's readout rose slightly with the number of training tasks ($R^2 = 0.043$, $0.050$ and $0.070$ for one, two and three tasks, averaged over constellations), while DIVA's remained higher at every task count ($0.051$, $0.091$ and $0.119$). The occlusion of the RNN's readout is therefore contingent on the extraction, whereas DIVA's advantage holds in both regimes. 

\paragraph{Convention adopted in the main text.}
The comparison we want to report is between architectures, not between extraction schemes. Session-1 extraction is the one regime in which every participant's RNN summary covers the identical block set, so that session coverage cannot be decoded from it (\autoref{fig:coverage_confound}b) and no participant has to be excluded. We therefore \emph{extract} the RNN's representation from session-1 blocks in the main text, while the models are always \emph{trained} on all available data. The cost is that the RNN's working-memory readout is lower under session-1 extraction than with both sessions ($0.026$ vs.\ $0.070$), so the main-text readout comparison understates what we can decode from the RNN given more hidden states. Even with both sessions, however, the RNN's readout stays below DIVA's ($0.070$ vs.\ $0.119$), and its first principal component never carries working memory.

\clearpage
\section{Choice of the latent dimensionality}
\label{sec:dz_ablation}
\begin{figure}[h!]
    \centering \includegraphics[width=\textwidth]{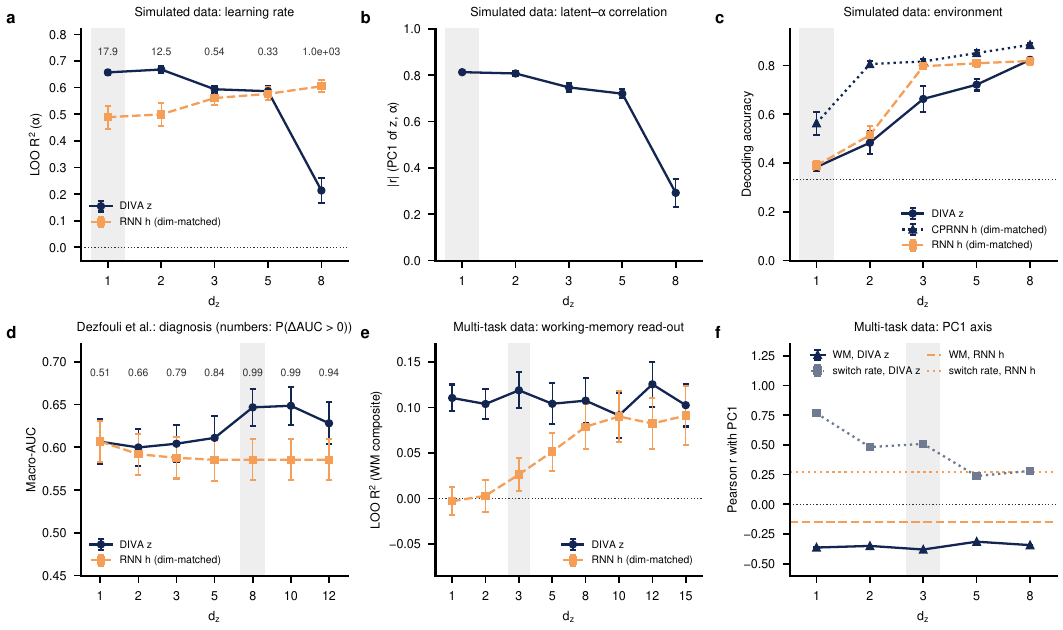}
    \vspace{0.1cm}
    \singlespacing  \caption{ \footnotesize
    \textbf{Decoding analyses as a function of the latent dimensionality $d_z$.} All full-cohort models were retrained with $d_z \in \{1, 2, 3, 5, 8\}$ and additionally $d_z \in \{10, 12\}$ for the Dezfouli dataset and $d_z \in \{10, 12, 15\}$ for the multi-task dataset. Hyperparameters were otherwise unchanged. The grey band marks the published $d_z$. The RNN hidden state is projected to $d_z$ principal components inside every read-out fold (dim-matched).
    \textbf{a}, Simulated data: leave-one-out $R^2$ for the learning rate on 200 held-out agents of each dataset (five seeds per dataset). Points indicate the mean $\pm$ s.e.m.\ over ten datasets. Numbers indicate the paired $\mathrm{BF}_{10}$ for DIVA vs.\ RNN ($p = 0.003$, $0.004$, $0.267$, $0.703$ and $< 0.001$ for $d_z = 1, 2, 3, 5, 8$).
    \textbf{b}, $|r|$ between the learning rate and the first principal component of the DIVA latent (mean $\pm$ s.e.m.\ over datasets).
    \textbf{c}, Environment decoding accuracy (as main-text Fig.~2d). The dotted line marks chance, $1/3$.
    \textbf{d}, Dezfouli et al.\ data: diagnosis macro-AUC (as Fig.~3b; 100 seeds per architecture, so that $d_z = 8$ is identical to Fig.~3b). Points indicate the mean $\pm$ s.d.\ over 1,000 training-set bootstrap resamples. Numbers indicate the exceedance probability $P(\Delta\mathrm{AUC} > 0)$ of the paired difference.
    \textbf{e}, Multi-task data: leave-one-out $R^2$ for the working-memory composite (as Fig.~4b). Error bars indicate the s.d.\ of a training-set bootstrap ($B = 500$).
    \textbf{f}, Correlation of the cross-seed PC1 (see Methods) of the DIVA representation with openness, the working-memory composite and the overall switch rate (as Fig.~4c, d).}
    \label{fig:dz_ablation}
\end{figure}

The dimensionality $d_z$ of the participant representation was fixed a priori for the synthetic dataset and the multi-task dataset ($d_z = 1$ for the simulated data, $d_z = 3$ for the multi-task data; see Methods) and was not tuned. For the Dezfouli et al.\ data, we initially chose $d_z = 3$ as well, but then changed to $d_z = 8$, because the analysis in this section showed that the diagnostic read-out profits from additional latent dimensions (see below). To examine how much the decoding results depend on this choice, we retrained the full-cohort models of every dataset with varying latent dimensionality $d_z$ (at minimum the values that the hyperparameter search considers and expanding until a clear trend was visible), keeping every other hyperparameter at its published value, and repeated every decoding analysis of the main text (Figs.~2b--d, 3b and 4b--d; \autoref{fig:dz_ablation}). The unconstrained RNN was not retrained. As in the main text, its trial-averaged hidden state is projected to $d_z$ principal components inside every read-out fold, so that the comparison remains dimension-matched at every $d_z$. The simulated data were evaluated on the 200 held-out simulated participants of each of the ten datasets (five seeds per dataset), the Dezfouli et al.\ data with 100 seeds and the multi-task data with ten seeds per $d_z$, with the read-out procedures, bootstraps and Bayes factors of the corresponding main-text panels.

\paragraph{Simulated data.} The generative individual difference is a one-dimensional learning rate. We asked whether $\hat{z}$ recovers it at every $d_z$. The leave-one-out $R^2$ for $\alpha$ was flat for $d_z \le 5$ ($0.66 \pm 0.01$, $0.67 \pm 0.01$, $0.59 \pm 0.01$ and $0.59 \pm 0.02$ for $d_z = 1, 2, 3, 5$; mean $\pm$ s.e.m.\ over datasets) and collapsed at $d_z = 8$ ($0.21 \pm 0.05$), whereas the dimension-matched RNN read-out improved with the number of components ($0.49, 0.50, 0.56, 0.58, 0.61$). DIVA decoded $\alpha$ better than the RNN at $d_z = 1$ and $2$, the two were indistinguishable at $d_z = 3$ and $5$ and the RNN was better at $d_z = 8$ (paired over datasets; all tests of this section are listed in Table~\ref{tab:teststats_si}). The correlation between $\alpha$ and the first principal component of $\hat{z}$ followed the same course ($|r| = 0.81, 0.81, 0.75, 0.72, 0.29$). We also asked whether surplus latent dimensions stay free of task information. They do not: environment decoding from $z$ was close to chance ($1/3$) only at $d_z = 1$ ($0.38$) and rose to $0.48$, $0.66$, $0.72$ and $0.82$ at $d_z = 2, 3, 5, 8$ (CPRNN hidden state $0.56$--$0.88$). Hence, for the simulated data the latent is both maximally informative about the individual difference and free of environment information only when $d_z$ matches the true dimensionality of individual differences. Increasing latent dimensions leads to increasing amounts of task variance being encoded in $\hat{z}$. This suggests that our design works in a regime where $z$ is information bottlenecked by its dimension, which is exactly what we intended. At $d_z = 8$ the distillation into IDRNN no longer recovers the learning rate (the first-step embeddings themselves still do: leave-one-out $R^2 = 0.47$ on the training agents at $d_z = 8$, $0.48$ at $d_z = 1$).

\paragraph{Dezfouli et al.\ data.} We asked whether the diagnostic signal in $z$ and DIVA's small advantage over the RNN depend on $d_z$. Note that we searched over more latent dimensions than in the other datasets, because we searched until a clear trend was evident. Diagnosis was decodable from $z$ at every $d_z$ (macro-AUC $0.61, 0.60, 0.60, 0.61, 0.65, 0.65, 0.63$ for $d_z = 1, 2, 3, 5, 8, 10, 12$; all 95\,\% intervals above chance), and from the dimension-matched RNN hidden state as well ($0.61, 0.59, 0.59, 0.59, 0.59, 0.59, 0.59$). The two read-outs responded differently to $d_z$: the RNN's did not profit from additional components, whereas DIVA's was flat up to $d_z = 5$ and plateauing between $d_z = 8$ and $d_z = 10$. Accordingly, the advantage of DIVA grew with $d_z$ ($\Delta\mathrm{AUC} = 0.000, 0.008, 0.017, 0.026, 0.061, 0.063, 0.043$; $P(\Delta\mathrm{AUC} > 0) = 0.51, 0.66, 0.79, 0.84, 0.99, 0.99, 0.94$). Only at $d_z = 8$ and $d_z = 10$ did the 95\% interval of the difference exclude zero ($[0.010, 0.113], [0.010, 0.114]$). The gain in both of these came from the depression group: its one-vs-rest AUC in both dimensinalities rose to $0.58$ for $\hat{z}$ (95\% interval $[0.47, 0.64]$, while it ranged from $0.46$ to only $0.52$ at the other $d_z$). The one-vs-rest AUC of the RNN stayed at chance at every $d_z$ ($0.42$--$0.46$). The exceedance probability of DIVA's one-vs-rest AUC vs RNN's one-vs-rest AUC in the depression class was $P(\Delta\mathrm{AUC} > 0) = 0.995$ for both $d_z = 8$ and $d_z = 10$ ($1000$ resamples). The macro-AUC difference of \autoref{fig:dz_ablation}d ($P = 0.99$) averages this gain with the healthy and bipolar classes, which both models' read-outs separate equally well. Hence the above-chance decodability of the diagnosis is robust to $d_z$, and the comparison of the two architectures is inconclusive at $d_z \le 5$, including the a-priori choice $d_z = 3$, but not at $d_z = 8$ and $d_z = 10$. In the main text, we adopt $d_z = 8$, the smaller of the two winning dimensions. With eight latent dimensions DIVA's read-out exceeds the RNN's in 99\,\% of paired resamples and carries diagnostic information about the depression group that the dimension-matched RNN read-out does not at any $d_z$.

\paragraph{Multi-task data.} We asked whether the working-memory readout and the working-memory--exploration axis depend on $d_z$, and whether DIVA's advantage over the RNN only reflects comparing both models at low dimensionality. Because the RNN's hidden state has 15 units, we extended the multi-task grid to $d_z = 10$, $12$ and $15$. Note that at $d_z = 15$ the RNN readout uses its full hidden state. The working-memory composite was decodable from $\hat{z}$ at every $d_z$, without a trend ($R^2 = 0.110, 0.104, 0.119, 0.104, 0.107, 0.091, 0.125$ and $0.102$ for $d_z = 1, 2, 3, 5, 8, 10, 12, 15$). The dimension-matched RNN readout instead grew with the number of components up to $d_z = 8$ ($-0.003, 0.003, 0.026, 0.051, 0.079$) and plateaued thereafter ($0.090, 0.082, 0.091$). DIVA's readout was therefore clearly higher at $d_z \le 5$, whereas from $d_z = 8$ onwards the two readouts differed by only $0.001$--$0.043$, comparable to their bootstrap s.d.\ ($0.02$--$0.03$). With its full hidden state the RNN reached $R^2 = 0.091$, against $0.102$ for DIVA at the same dimensionality. The first principal component of $\hat{z}$ correlated negatively with working memory at every $d_z$ ($r = -0.31$ to $-0.38$), whereas there was no clear evidence of correlation for the RNN's hidden state ($r = -0.15$, $\mathrm{BF}_{10} = 0.60$; independent of $d_z$ because the RNN was not retrained). The correlation of DIVA's first component with the overall switch rate declined from $0.77$ at $d_z = 1$ to $0.48$--$0.51$ at $d_z = 2$--$3$ and $0.24$--$0.28$ at $d_z \ge 5$: with a single latent dimension the representation is close to the switch rate itself, while with more dimensions the dominant axis separates from overall switching without losing its relation to working memory. Hence DIVA's working-memory readout and its working-memory--exploration axis are robust to $d_z$. DIVA's readout advantage over the RNN, by contrast, holds only at low dimensionality: given eight or more components, the RNN's hidden state carries a similar amount of working-memory information, but, unlike DIVA's latent, does not organise it along its dominant dimension.

\paragraph{Predictive performance.} We here asked whether fixing $d_z$ to be small costs predictive accuracy, i.e.\ whether the held-out likelihood of the main-text comparisons (Figs.~2a, 3a and 4a) would favour a larger $d_z$. We retrained the per-fold models at every $d_z$, keeping each fold's other hyperparameters at their selected values.  
In no dataset did a larger latent predict better. In the simulated data the held-out NLL was $99.6$, $99.6$, $99.8$, $99.9$ and $100.7$ (summed over 200 trials, mean over datasets) for $d_z = 1, 2, 3, 5, 8$, indistinguishable from the RNN ($99.9$) up to $d_z = 5$ and worse at $d_z = 8$. Relative to the main-text $d_z = 1$, $d_z = 3$ and $5$ cost $0.2$--$0.3$ nats per agent and $d_z = 8$ cost $1.1$. In the Dezfouli et al.\ data the NLL per trial was $0.325$, $0.327$, $0.323$, $0.328$, $0.338$, $0.340$ and $0.343$: flat up to $d_z = 5$ and gradually becoming worse with increasing dimensionality. Every smaller $d_z$ predicted better than $d_z = 8$, the dimensionality reported in the main text, by $0.010$--$0.016$. DIVA remained better than the hierarchical cognitive model ($0.370$) and than CPRNN at every $d_z$, and the RNN ($0.295$) remained better than DIVA. In the multi-task data the NLL per trial was $0.542$, $0.552$, $0.552$, $0.561$ and $0.570$: $d_z = 1$ predicted better than the main-text $d_z = 3$ ($-0.010$), $d_z = 2$ the same ($0.000$) and $d_z = 5$ and $8$ worse ($+0.008$ and $+0.018$). DIVA remained better than the hierarchical cognitive model ($0.599$) and CPRNN, and worse than the RNN ($0.521$), at every $d_z$. Hence the a-priori rule of choosing the smallest $d_z$ consistent with the hypothesised individual-difference structure does not trade predictive accuracy for interpretability: the smallest latent predicted as well as or better than any larger one, suggesting that the true dimension of individual differences may be 1 instead of 3; or that the policy model can interpret lower-dimensional latents better into behavioural predictions. Notably, the ordering of the models in Figs.~2a, 3a and 4a is the same at every $d_z \le 5$. For the Dezfouli et al.\ data, the larger latent of the main text ($d_z = 8$) thus trades some predictive accuracy for a better diagnostic read-out (\autoref{fig:dz_ablation}d).

\begin{figure}[h!]
    \centering \includegraphics[width=\textwidth]{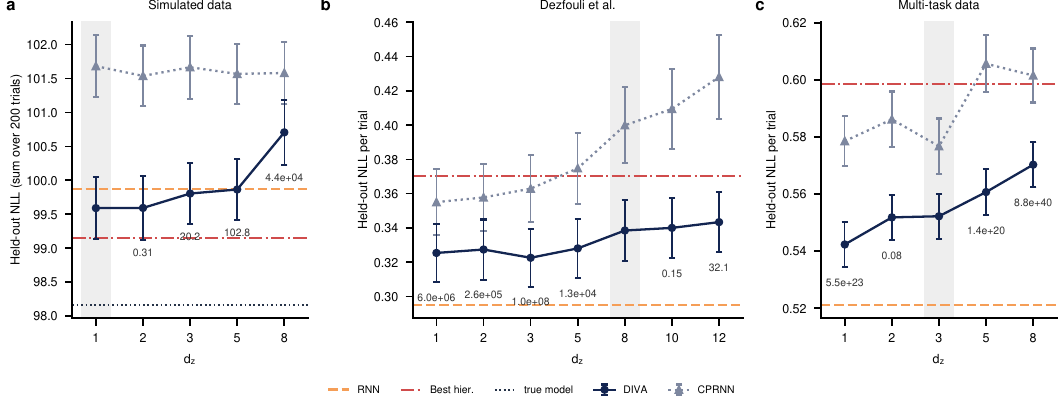}
    \vspace{0.1cm}
    \singlespacing  \caption{ \footnotesize
    \textbf{Held-out predictive performance as a function of the latent dimensionality $d_z$.} DIVA and its common-process read-out (CPRNN, evaluated with $z = 0$) were retrained with $d_z \in \{1, 2, 3, 5, 8\}$ and additionally $d_z \in \{10, 12\}$ for the Dezfouli dataset. Hyperparameters were otherwise unchanged. The grey band marks the published $d_z$. The unconstrained RNN and the best hierarchical cognitive model do not depend on $d_z$ (horizontal lines). Numbers below the DIVA points give the paired $\mathrm{BF}_{10}$ for a difference between DIVA at that $d_z$ and at the published $d_z$ (paired $t$-tests: in \textbf{a}, $p = 0.955$ for $d_z = 2$, $p = 0.002$ for $d_z = 3$ and $p < 0.001$ for $d_z = 5$ and $8$; in \textbf{b}, $p = 0.453$ for $d_z = 10$ and $p < 0.001$ for every other $d_z$; in \textbf{c}, $p = 0.579$ for $d_z = 2$ and $p < 0.001$ for every other $d_z$).
    \textbf{a}, Simulated data: NLL summed over 200 trials on the 200 held-out agents of each dataset (five seeds per dataset). Points indicate the mean $\pm$ s.e.m.\ over ten datasets; the dotted line marks the generative model under its true parameters.
    \textbf{b}, Dezfouli et al.\ data: NLL per trial of held-out participants (ten seeds per fold). Points indicate the mean $\pm$ s.e.m.\ over $n = 101$ participants.
    \textbf{c}, Multi-task data: NLL per trial of held-out participants, one model per task and fold (five seeds per fold), pooled over the three tasks as in main-text Fig.~4a. Points indicate the mean $\pm$ s.e.m.\ over $n = 238$ participants.}
    \label{fig:dz_ablation_nll}
\end{figure}

\clearpage
\section{Test statistics}
\label{sec:teststats}
Table~\ref{tab:teststats} lists every statistical test reported in the main text, and Table~\ref{tab:teststats_si} every test reported in this Supplementary Information, with their full statistics. Sample sizes, dispersion, Bayes factors and $p$-values are also given in the figures and their captions. The main text and the sections above refer to the tests and report effect sizes only. Statistics of the form $t(\mathrm{df})$ are paired $t$-tests on per-participant (Dezfouli, multi-task) or per-dataset (simulated data) held-out likelihoods, $R^2$ or accuracies; $r$ are Pearson correlations; $F$ the one-way ANOVA; the AUC rows are a training-set bootstrap (95\% percentile intervals); the $R^2$ rows are leave-one-out ridge readouts. Differences and confidence intervals are first-named minus second-named quantity. Bayes factors are Jeffreys--Zellner--Siow (paired $t$-tests and correlations, two-sided; the multi-task $R^2$ readouts use a one-sided Pearson Bayes factor on predicted versus observed values) except for panel~3c, where they are BIC approximations of the one-way ANOVA. $p$-values of correlations are two-sided and derived from $r$ and $n$. $p$-values of the $\eta^2$ are values from the one-way ANOVA $F$-test. $p$-values of the $R^2$ readouts are permutation $p$-values. Effect-size dispersions ($\pm$) are the bootstrap s.d.\ used in the corresponding figure.

\begingroup\scriptsize\setlength{\tabcolsep}{3pt}
\begin{longtable}{lp{5.3cm}rp{3.0cm}lll}
\caption{Test statistics for all comparisons reported in the main text. Fig.: main-text figure and panel; $n$: participants (Dezfouli, multi-task), datasets (simulated panels a, b, d) or simulated agents (simulated panels c, e).}\label{tab:teststats}\\
\toprule
Fig. & Comparison & $n$ & Statistic & $p$ & 95\% CI & $\mathrm{BF}_{10}$ \\
\midrule
\endfirsthead
\toprule
Fig. & Comparison & $n$ & Statistic & $p$ & 95\% CI & $\mathrm{BF}_{10}$ \\
\midrule
\endhead
\midrule\multicolumn{7}{r}{\textit{continued on next page}}\\
\endfoot
\bottomrule
\endlastfoot
\midrule
\multicolumn{7}{l}{\textit{Fig.~2, simulated data}}\\
2a & DIVA $-$ CPRNN & 10 & $t(9) = -33.89$ & $<0.001$ & $[-3.53, -3.09]$ & $6.1\times10^{7}$ \\
2a & DIVA $-$ RNN & 10 & $t(9) = 1.77$ & $0.110$ & $[-0.04, 0.31]$ & $0.99$ \\
2a & best (FQ) hier. $-$ DIVA & 10 & $t(9) = -26.42$ & $<0.001$ & $[-1.29, -1.09]$ & $8.6\times10^{6}$ \\
2a & simplified (Q) hier. $-$ simplified (Q) CP & 10 & $t(9) = -26.87$ & $<0.001$ & $[-3.92, -3.31]$ & $9.8\times10^{6}$ \\
2a & best (FQ) hier. $-$ best (FQ) CP & 10 & $t(9) = -29.66$ & $<0.001$ & $[-2.04, -1.75]$ & $2.1\times10^{7}$ \\
2b & $\alpha$-decoding $R^2$, DIVA $-$ RNN & 10 & $t(9) = 5.79$ & $<0.001$ & $[0.11, 0.25]$ & $125$ \\
2c & $r(z, \alpha)$, each of the ten datasets & 200 & $|r| = 0.77$--$0.87$ & $<0.001$ & -- & $\ge 2.7\times10^{37}$ \\
2d & environment decoding, DIVA $z$ $-$ RNN & 10 & $t(9) = -0.55$ & $0.598$ & $[-0.03, 0.02]$ & $0.35$ \\
2d & environment decoding, CPRNN $h$ $-$ DIVA $z$ & 10 & $t(9) = 3.94$ & $0.003$ & $[0.08, 0.28]$ & $14.9$ \\
2e & $r(\alpha, \text{regret})$, observed & 200 & $r = -0.04$ & $0.60$ & -- & $0.10$ \\
2e & $r(\alpha, \text{regret})$, env.\ $+$ noise & 200 & $r = -0.43$ & $<0.001$ & -- & $4.6\times10^{7}$ \\
\midrule
\multicolumn{7}{l}{\textit{Fig.~3, Dezfouli et al.\ data}}\\
3a & DIVA $-$ CPRNN ($d_z = 8$) & 101 & $t(100) = -12.20$ & $<0.001$ & $[-0.078, -0.056]$ & $2.9\times10^{18}$ \\
3a & RNN $-$ DIVA & 101 & $t(100) = -8.09$ & $<0.001$ & $[-0.050, -0.030]$ & $5.4\times10^{9}$ \\
3a & DIVA $-$ best hier. & 101 & $t(100) = -3.48$ & $<0.001$ & $[-0.056, -0.015]$ & $29.0$ \\
3a & RNN $-$ best hier. & 101 & $t(100) = -7.50$ & $<0.001$ & $[-0.095, -0.055]$ & $3.3\times10^{8}$ \\
3a & best hier.\ $-$ best CP & 101 & $t(100) = -6.17$ & $<0.001$ & $[-0.223, -0.115]$ & $7.5\times10^{5}$ \\
3a & simplified hier.\ $-$ simplified CP & 101 & $t(100) = -2.30$ & $0.023$ & $[-0.004, -0.000]$ & $1.36$ \\
3b & macro-AUC, DIVA $z$ ($d_z = 8$, 100 seeds; 1,000 training-set resamples; chance $0.5$) & 101 & $\mathrm{AUC} = 0.647 \pm 0.022$ & -- & $[0.595, 0.678]$ & -- \\
3b & macro-AUC, RNN $h$ (PC-8, 100 seeds; 1,000 training-set resamples; chance $0.5$) & 101 & $\mathrm{AUC} = 0.586 \pm 0.024$ & -- & $[0.532, 0.620]$ & -- \\
3b & $\Delta$AUC, DIVA $-$ RNN $h$ (paired resamples) & 101 & $\Delta = 0.061 \pm 0.026$; $P(\Delta>0) = 0.99$ & -- & $[0.010, 0.113]$ & -- \\
3b & $\Delta$AUC depression (one-vs-rest), DIVA $-$ RNN $h$ (paired resamples; $0.580 \pm 0.041$ vs.\ $0.423 \pm 0.061$) & 101 & $\Delta = 0.157 \pm 0.065$; $P(\Delta>0) = 0.995$ & -- & $[0.042, 0.299]$ & -- \\
3c & $\eta^2$ diagnosis $\to$ perseverance, observed & 101 & $\eta^2 = 0.131$, $F(2, 98) = 7.40$ & $0.001$ & -- & $12.1$ \\
3c & same, env.\ $+$ noise ($d_z = 8$, canonical model) & 101 & $\eta^2 = 0.138$, $F(2, 98) = 7.85$ & $0.0007$ & -- & $18.0$ \\
\midrule
\multicolumn{7}{l}{\textit{Fig.~4, multi-task data}}\\
4a & DIVA $-$ CPRNN & 238 & $t(237) = -13.79$ & $<0.001$ & $[-0.035, -0.026]$ & $7.7\times10^{28}$ \\
4a & DIVA $-$ best CP & 238 & $t(237) = -30.29$ & $<0.001$ & $[-0.102, -0.089]$ & $5.8\times10^{79}$ \\
4a & DIVA $-$ simplified CP & 238 & $t(237) = -30.45$ & $<0.001$ & $[-0.144, -0.127]$ & $1.5\times10^{80}$ \\
4a & RNN $-$ DIVA & 238 & $t(237) = -17.22$ & $<0.001$ & $[-0.030, -0.024]$ & $1.8\times10^{40}$ \\
4a & DIVA $-$ best hier. & 238 & $t(237) = -14.38$ & $<0.001$ & $[-0.058, -0.044]$ & $6.9\times10^{30}$ \\
4a & RNN $-$ best hier. & 238 & $t(237) = -19.65$ & $<0.001$ & $[-0.086, -0.070]$ & $1.6\times10^{48}$ \\
4a & best hier.\ $-$ best CP & 238 & $t(237) = -15.02$ & $<0.001$ & $[-0.050, -0.039]$ & $9.4\times10^{32}$ \\
4a & simplified hier.\ $-$ simplified CP & 238 & $t(237) = -12.80$ & $<0.001$ & $[-0.035, -0.026]$ & $4.5\times10^{25}$ \\
4b & LOO $R^2$ working memory (composite), DIVA & 175 & $R^2 = 0.119 \pm 0.020$ & $\le 0.0001$ & -- & $9.4\times10^{3}$ \\
4b & LOO $R^2$ working memory (composite), RNN & 175 & $R^2 = 0.026 \pm 0.018$ & $0.017$ & -- & $2.0$ \\
4b & LOO $R^2$ symmetry span, DIVA & 175 & $R^2 = 0.117 \pm 0.018$ & $\le 0.0001$ & -- & $7.6\times10^{3}$ \\
4b & LOO $R^2$ updating, DIVA & 175 & $R^2 = 0.117 \pm 0.023$ & $\le 0.0001$ & -- & $8.3\times10^{3}$ \\
4c & $r$(PC1, working memory composite) & 177 & $r = -0.38$ & $<0.001$ & -- & $7.0\times10^{4}$ \\
4c & $r$(PC1, symmetry span) & 177 & $r = -0.36$ & $<0.001$ & -- & $1.9\times10^{4}$ \\
4c & $r$(PC1, updating) & 177 & $r = -0.40$ & $<0.001$ & -- & $2.2\times10^{5}$ \\
4d & $r$(PC1, switch rate) & 238 & $r = 0.51$ & $<0.001$ & -- & $1.2\times10^{14}$ \\
4f & $r$(2-armed regret, horizon regret), observed ($\pm$ s.d.\ of a subject bootstrap, $B = 2{,}000$) & 236 & $r = 0.41 \pm 0.06$ & $<0.001$ & $[0.29, 0.51]$ & $1.0\times10^{8}$ \\
4f & same, DIVA, env.\ $+$ noise & 238 & $r = 0.32 \pm 0.07$ & $<0.001$ & $[0.17, 0.45]$ & $3.3\times10^{4}$ \\
4f & observed $-$ env.\ $+$ noise (difference of correlations; paired $t$ on $z$-score products) & 236 & $t(235) = 1.21$ & $0.227$ & $[-0.05, 0.22]$ & $0.15$ \\
4f & $\Delta r$, observed $-$ env.\ $+$ noise (paired subject bootstrap, $B = 2{,}000$) & 236 & $\Delta r = 0.09 \pm 0.06$; $P(\Delta r > 0) = 0.92$ & -- & $[-0.04, 0.22]$ & -- \\
\end{longtable}
\endgroup

\begingroup\scriptsize\setlength{\tabcolsep}{3pt}
\begin{longtable}{lp{5.3cm}rp{3.0cm}lll}
\caption{Test statistics for all comparisons reported in this Supplementary Information, in the order of the sections. Fig.: supplementary figure and panel ("not shown": reported in the text only); $n$: participants, datasets (simulated data, paired over datasets) or simulated agents; effect sizes in parentheses (first- vs.\ second-named quantity). Conventions as in Table~\ref{tab:teststats}; in addition, Welch rows are two-sample tests (returners/non-returners) with a two-sample JZS Bayes factor, and the has-S2 decodability rows are one-sided. Bootstrapped read-outs report the bootstrap mean $\pm$ s.d., the 95\% percentile interval (CI column) and the exceedance probability $P(\Delta > 0)$; descriptive rows carry no test.}\label{tab:teststats_si}\\
\toprule
Fig. & Comparison & $n$ & Statistic & $p$ & 95\% CI & $\mathrm{BF}_{10}$ \\
\midrule
\endfirsthead
\toprule
Fig. & Comparison & $n$ & Statistic & $p$ & 95\% CI & $\mathrm{BF}_{10}$ \\
\midrule
\endhead
\midrule\multicolumn{7}{r}{\textit{continued on next page}}\\
\endfoot
\bottomrule
\endlastfoot
\multicolumn{7}{l}{\textit{Section~\ref{sec:predictive_value}, predictive value of the latent (Fig.~S1; held-out trials of the training participants)}}\\
S1 & Synthetic, CPRNN $-$ step-1 model (0.506 vs 0.488) & 1000 & $t(999) = 11.52$ & $<0.001$ & $[0.015, 0.021]$ & $3.5\times10^{25}$ \\
S1 & Dezfouli (last 20\% of each block), CPRNN $-$ step-1 model (0.291 vs 0.259) & 101 & $t(100) = 7.01$ & $<0.001$ & $[0.023, 0.041]$ & $3.4\times10^{7}$ \\
S1 & Dezfouli (held-out blocks), CPRNN $-$ step-1 model (0.340 vs 0.300) & 101 & $t(100) = 6.53$ & $<0.001$ & $[0.028, 0.052]$ & $3.7\times10^{6}$ \\
S1 & Multi-task, CPRNN $-$ step-1 model (0.505 vs 0.447) & 238 & $t(237) = 17.45$ & $<0.001$ & $[0.052, 0.065]$ & $1.0\times10^{41}$ \\
S1 & Synthetic, RNN $-$ step-1 model (0.482 vs 0.488) & 1000 & $t(999) = -7.49$ & $<0.001$ & $[-0.007, -0.004]$ & $2.4\times10^{10}$ \\
S1 & Dezfouli (held-out blocks), RNN $-$ step-1 model (0.303 vs 0.300) & 101 & $t(100) = 0.87$ & $0.388$ & $[-0.004, 0.011]$ & $0.16$ \\
S1 & Dezfouli (last 20\% of each block), RNN $-$ step-1 model (0.259 vs 0.259) & 101 & $t(100) = -0.02$ & $0.982$ & $[-0.005, 0.005]$ & $0.11$ \\
S1 & Multi-task, step-1 model $-$ RNN (0.447 vs 0.468) & 238 & $t(237) = -9.15$ & $<0.001$ & $[-0.026, -0.017]$ & $1.9\times10^{14}$ \\
S1 & Restless task, RNN $-$ step-1 model (0.684 vs 0.703) & 238 & $t(237) = -5.29$ & $<0.001$ & $[-0.026, -0.012]$ & $3.4\times10^{4}$ \\
S1 & 2-armed task, RNN $-$ step-1 model (0.453 vs 0.416) & 238 & $t(237) = 10.36$ & $<0.001$ & $[0.030, 0.044]$ & $7.9\times10^{17}$ \\
S1 & Horizon task (all free choices), RNN $-$ step-1 model (0.329 vs 0.295) & 238 & $t(237) = 8.81$ & $<0.001$ & $[0.026, 0.042]$ & $1.9\times10^{13}$ \\
S1 & Dezfouli held-out blocks, trials 1--10, RNN $-$ step-1 model (0.424 vs 0.381; not shown) & 101 & $t(100) = 4.78$ & $<0.001$ & $[0.025, 0.060]$ & $2.6\times10^{3}$ \\
S1 & same, trials 11--50 (0.306 vs 0.306) & 101 & $t(100) = 0.11$ & $0.916$ & $[-0.008, 0.008]$ & $0.11$ \\
S1 & same, trials $>$50 (0.274 vs 0.278) & 99 & $t(98) = -0.90$ & $0.371$ & $[-0.013, 0.005]$ & $0.16$ \\
S1 & same, gap after trial 50 $-$ gap on trials 1--10 ($-0.004$ vs 0.043) & 99 & $t(98) = -5.06$ & $<0.001$ & $[-0.065, -0.029]$ & $7.4\times10^{3}$ \\
S1 & Horizon task, first free choice of six-choice games, RNN $-$ step-1 model (0.441 vs 0.393; not shown) & 238 & $t(237) = 6.12$ & $<0.001$ & $[0.032, 0.063]$ & $2.1\times10^{6}$ \\
S1 & same games, free choices 2--6 (0.292 vs 0.262) & 238 & $t(237) = 7.12$ & $<0.001$ & $[0.022, 0.039]$ & $5.3\times10^{8}$ \\
S1 & Multi-task, horizon scored on the first free choice only, step-1 model $-$ RNN (0.510 vs 0.528; not shown) & 238 & $t(237) = -7.20$ & $<0.001$ & $[-0.023, -0.013]$ & $8.4\times10^{8}$ \\
\midrule
\multicolumn{7}{l}{\textit{Section~\ref{sec:pertask_joint}, per-task versus joint training (Fig.~S2; held-out participants)}}\\
S2 & CPRNN, joint $-$ per-task (0.553 vs 0.578) & 238 & $t(237) = -11.04$ & $<0.001$ & $[-0.030, -0.021]$ & $1.0\times10^{20}$ \\
S2 & DIVA, joint $-$ per-task (0.565 vs 0.548) & 238 & $t(237) = 10.06$ & $<0.001$ & $[0.013, 0.020]$ & $9.6\times10^{16}$ \\
S2 & RNN, joint $-$ per-task (0.550 vs 0.521) & 238 & $t(237) = 33.93$ & $<0.001$ & $[0.027, 0.031]$ & $1.6\times10^{89}$ \\
\midrule
\multicolumn{7}{l}{\textit{Section~\ref{sec:amortisation}, step-1 embeddings versus step-2 posteriors (Fig.~S3)}}\\
S3a & $\alpha$ decoding, $\hat z$ $-$ RNN $h$ (1 PC) (0.43 vs 0.41) & 20 & $t(19) = 1.22$ & $0.237$ & $[-0.02, 0.07]$ & $0.45$ \\
S3a & $\alpha$ decoding, $\mu$ $-$ $\hat z$ (0.53 vs 0.43) & 20 & $t(19) = 13.44$ & $<0.001$ & $[0.08, 0.11]$ & $2.3\times10^{8}$ \\
S3a & $\alpha$ decoding, $\mu$ $-$ RNN $h$ (1 PC) (0.53 vs 0.41) & 20 & $t(19) = 5.28$ & $<0.001$ & $[0.07, 0.17]$ & $597$ \\
S3b & $\alpha$ decoding, $\mu$ $-$ $\hat z$, $d_z = 1$ (0.68 vs 0.48) & 10 & $t(9) = 13.33$ & $<0.001$ & $[0.17, 0.24]$ & $4.3\times10^{4}$ \\
S3b & same, $d_z = 2$ (0.69 vs 0.62) & 10 & $t(9) = 8.24$ & $<0.001$ & $[0.05, 0.09]$ & $1.3\times10^{3}$ \\
S3b & same, $d_z = 3$ (0.63 vs 0.55) & 10 & $t(9) = 6.96$ & $<0.001$ & $[0.05, 0.10]$ & $405$ \\
S3b & same, $d_z = 5$ (0.62 vs 0.54) & 10 & $t(9) = 4.99$ & $<0.001$ & $[0.04, 0.12]$ & $52.1$ \\
S3b & same, $d_z = 8$ (0.23 vs 0.47) & 10 & $t(9) = -6.82$ & $<0.001$ & $[-0.32, -0.16]$ & $356$ \\
S3b & variance in $\hat z$ explained by $\mu$ (leave-one-out $R^2$), $d_z = 1$ $-$ $d_z = 8$ ($0.60$ vs.\ $0.03$; not shown) & 10 & $t(9) = 31.45$ & $<0.001$ & $[0.53, 0.62]$ & $3.4\times10^{7}$ \\
S3b & same, $d_z = 1$ $-$ $d_z = 2$ ($0.60$ vs.\ $0.37$) & 10 & $t(9) = 12.79$ & $<0.001$ & $[0.19, 0.27]$ & $3.1\times10^{4}$ \\
S3b & same, $d_z = 2$ $-$ $d_z = 3$ ($0.37$ vs.\ $0.21$) & 10 & $t(9) = 14.34$ & $<0.001$ & $[0.14, 0.19]$ & $7.4\times10^{4}$ \\
S3b & same, $d_z = 3$ $-$ $d_z = 5$ ($0.21$ vs.\ $0.10$) & 10 & $t(9) = 10.05$ & $<0.001$ & $[0.08, 0.12]$ & $5.2\times10^{3}$ \\
S3b & same, $d_z = 5$ $-$ $d_z = 8$ ($0.10$ vs.\ $0.03$) & 10 & $t(9) = 13.57$ & $<0.001$ & $[0.07, 0.09]$ & $4.9\times10^{4}$ \\
S3b & $N = 100$ agents: $\alpha$ decoding, $\mu$ $-$ $\hat z$, $d_z = 1$ (0.64 vs 0.46) & 10 & $t(9) = 8.77$ & $<0.001$ & $[0.13, 0.22]$ & $2.0\times10^{3}$ \\
S3b & same, $d_z = 3$ (0.55 vs 0.56) & 10 & $t(9) = -0.40$ & $0.702$ & $[-0.11, 0.07]$ & $0.33$ \\
S3b & $\alpha$ decoding from $\hat z$, $N = 100$ $-$ $N = 200$ models (same 100 agents), $d_z = 1$ (0.46 vs 0.46) & 10 & $t(9) = 0.21$ & $0.837$ & $[-0.06, 0.08]$ & $0.32$ \\
S3b & same, $d_z = 3$ (0.56 vs 0.54) & 10 & $t(9) = 1.22$ & $0.255$ & $[-0.02, 0.08]$ & $0.56$ \\
S3c & $\alpha$ decoding, $\mu$ (first 10 trials) $-$ $\hat z$, $d_z = 1$ (0.11 vs 0.48) & 10 & $t(9) = -19.41$ & $<0.001$ & $[-0.41, -0.33]$ & $7.6\times10^{5}$ \\
S3c & same, first 20 trials (0.21 vs 0.48) & 10 & $t(9) = -12.49$ & $<0.001$ & $[-0.32, -0.22]$ & $2.6\times10^{4}$ \\
S3c & same, first 50 trials (0.38 vs 0.48) & 10 & $t(9) = -4.84$ & $<0.001$ & $[-0.15, -0.05]$ & $44.0$ \\
S3c & same, first 100 trials (0.55 vs 0.48) & 10 & $t(9) = 4.23$ & $0.002$ & $[0.03, 0.11]$ & $21.3$ \\
S3c & $\alpha$ decoding, $\mu$ (first 10 trials) $-$ $\hat z$, $d_z = 3$ (0.11 vs 0.55) & 10 & $t(9) = -23.26$ & $<0.001$ & $[-0.49, -0.40]$ & $3.1\times10^{6}$ \\
S3c & same, first 20 trials (0.20 vs 0.55) & 10 & $t(9) = -21.62$ & $<0.001$ & $[-0.39, -0.32]$ & $1.8\times10^{6}$ \\
S3c & same, first 50 trials (0.36 vs 0.55) & 10 & $t(9) = -14.81$ & $<0.001$ & $[-0.22, -0.17]$ & $9.5\times10^{4}$ \\
S3c & same, first 100 trials (0.51 vs 0.55) & 10 & $t(9) = -3.72$ & $0.005$ & $[-0.07, -0.02]$ & $11.3$ \\
S3d & variance in $\hat z$ explained by $\mu$ (leave-one-out $R^2$), Dezfouli et al.\ ($d_z = 8$; mean $\pm$ s.d.\ over 30 seeds; not shown) & 101 & $R^2 = 0.10 \pm 0.04$ & -- & -- & -- \\
S3d & same, multi-task data (10 seeds; not shown) & 236 & $R^2 = 0.16 \pm 0.08$ & -- & -- & -- \\
S3d & $\Delta$AUC diagnosis, $\hat z$ $-$ $\mu$ ($d_z = 8$; 0.650 vs 0.598; paired resamples, $B = 1{,}000$) & 101 & $\Delta = 0.045 \pm 0.025$; $P(\Delta>0) = 0.97$ & -- & $[0.001, 0.104]$ & -- \\
S3d & $\Delta R^2$ working memory (composite), $\hat z$ $-$ $\mu$ (0.119 vs 0.055; paired resamples, $B = 500$) & 175 & $\Delta = 0.073 \pm 0.095$; $P(\Delta>0) = 0.99$ & -- & $[0.014, 0.128]$ & -- \\
\midrule
\multicolumn{7}{l}{\textit{Section~\ref{sec:dezfouli_latents}, Dezfouli et al.\ latent representations (Fig.~S4)}}\\
S4 & $\eta^2$ diagnosis $\to$ DIVA embedding dimension 3 (canonical model, $d_z = 8$; one-way ANOVA) & 101 & $\eta^2 = 0.138$, $F(2, 98) = 7.83$ & $0.0007$ & -- & $17.7$ \\
S4 & same, dimension 8 & 101 & $\eta^2 = 0.087$, $F(2, 98) = 4.69$ & $0.011$ & -- & $1.0$ \\
S4 & same, dimensions 1, 2 and 4--7 & 101 & $\eta^2 = 0.014$--$0.067$, $F(2, 98) \le 3.50$ & $\ge 0.034$ & -- & $\le 0.32$ \\
\midrule
\midrule
\multicolumn{7}{l}{\textit{Section~\ref{sec:coverage}, session coverage and extraction (multi-task data; Figs.~S6--S8)}}\\
S6a & $|r|$(PC1 score, has-S2), RNN $h$ all available data; mean $\pm$ s.d.\ over 10 seeds (PC1 45\% var.) & 236 & $|r| = 0.40 \pm 0.22$ & -- & -- & -- \\
S6a & same, PC2 (28\% var.) & 236 & $|r| = 0.37 \pm 0.18$ & -- & -- & -- \\
S6a & same, PC3 (12\% var.) & 236 & $|r| = 0.29 \pm 0.22$ & -- & -- & -- \\
S6b & has-S2 decodability, RNN $h$ (all available data), LOO $r$ (one-sided) & 236 & $r = 0.72$ & $<0.001$ & -- & $3.0\times10^{36}$ \\
S6b & has-S2 decodability, DIVA $z$, LOO $r$ (one-sided) & 236 & $r = 0.12$ & $0.034$ & -- & $0.81$ \\
S6b & has-S2 decodability, RNN $h$ (session 1 only), LOO $r$ (one-sided) & 236 & $r = -0.13$ & $0.980$ & -- & $0.027$ \\
S6c & positive affect (PANAS$+$), returners $-$ non-returners (Welch; point-biserial $r = -0.24$) & 175/61 & $t(90.3) = -3.41$ & $<0.001$ & $[-0.76, -0.20]$ & $33.3$ \\
S6c & openness, same ($r = 0.15$) & 175/61 & $t(92.8) = 2.09$ & $0.040$ & $[0.01, 0.56]$ & $1.21$ \\
S6d & LOO $R^2$ working memory (composite), RNN $h$, all available data & 175 & $R^2 = 0.070 \pm 0.018$ & $\le 0.0001$ & -- & $100$ \\
S6d & LOO $R^2$ working memory (composite), RNN $h$, session 1 only & 175 & $R^2 = 0.026 \pm 0.018$ & $0.016$ & -- & $2.02$ \\
S6d & LOO $R^2$ working memory (composite), DIVA $z$ & 175 & $R^2 = 0.119 \pm 0.020$ & $\le 0.0001$ & -- & $9.4\times10^{3}$ \\
S7a & $r$(PC1, overall switch rate), DIVA $z$ & 236 & $r = 0.51$ & $<0.001$ & -- & $1.4\times10^{14}$ \\
S7a & same, DIVA $z$, returners & 175 & $r = 0.51$ & $<0.001$ & -- & $2.3\times10^{10}$ \\
S7a & same, RNN $h$, all available data & 236 & $r = 0.09$ & $0.191$ & -- & $0.19$ \\
S7a & same, RNN $h$, session 1 only & 236 & $r = 0.27$ & $<0.001$ & -- & $570$ \\
S7a & same, RNN $h$, returners, sessions 1+2 & 175 & $r = 0.32$ & $<0.001$ & -- & $1.1\times10^{3}$ \\
S7b & $r$(PC1, working memory composite), DIVA $z$ (all session-1 participants) & 175 & $r = -0.38$ & $<0.001$ & -- & $7.4\times10^{4}$ \\
S7b & same, DIVA $z$, returners & 175 & $r = -0.38$ & $<0.001$ & -- & $5.3\times10^{4}$ \\
S7b & same, RNN $h$, all available data & 175 & $r = -0.07$ & $0.385$ & -- & $0.14$ \\
S7b & same, RNN $h$, session 1 only & 175 & $r = -0.15$ & $0.054$ & -- & $0.60$ \\
S7b & same, RNN $h$, returners, sessions 1+2 & 175 & $r = -0.19$ & $0.012$ & -- & $2.10$ \\
\midrule
\multicolumn{7}{l}{\textit{Section~\ref{sec:dz_ablation}, choice of the latent dimensionality: decoding (Fig.~S9)}}\\
S9a & $\alpha$ decoding, DIVA $-$ RNN, $d_z = 1$ (0.66 vs 0.49) & 10 & $t(9) = 4.09$ & $0.003$ & $[0.08, 0.26]$ & $17.9$ \\
S9a & same, $d_z = 2$ (0.67 vs 0.50) & 10 & $t(9) = 3.80$ & $0.004$ & $[0.07, 0.27]$ & $12.5$ \\
S9a & same, $d_z = 3$ (0.59 vs 0.56) & 10 & $t(9) = 1.18$ & $0.267$ & $[-0.03, 0.10]$ & $0.54$ \\
S9a & same, $d_z = 5$ (0.59 vs 0.58) & 10 & $t(9) = 0.39$ & $0.703$ & $[-0.05, 0.07]$ & $0.33$ \\
S9a & same, $d_z = 8$ (0.21 vs 0.61) & 10 & $t(9) = -7.96$ & $<0.001$ & $[-0.50, -0.28]$ & $1.0\times10^{3}$ \\
S9b & $|r|$(PC1 of $z$, $\alpha$), $d_z = 1, 2, 3, 5, 8$ (mean $\pm$ s.e.m.\ over datasets) & 10 & $|r| = 0.81 \pm 0.01$, $0.81 \pm 0.01$, $0.75 \pm 0.02$, $0.72 \pm 0.02$, $0.29 \pm 0.06$ & -- & -- & -- \\
S9c & environment decoding accuracy, DIVA $z$ $-$ chance ($1/3$), $d_z = 1$ (0.38) & 10 & $t(9) = 2.93$ & $0.017$ & $[0.011, 0.089]$ & $4.13$ \\
S9c & environment decoding accuracy, DIVA $z$, $d_z = 2, 3, 5, 8$ (mean $\pm$ s.e.m.) & 10 & $0.48 \pm 0.05$, $0.66 \pm 0.05$, $0.72 \pm 0.02$, $0.82 \pm 0.01$ & -- & -- & -- \\
S9c & environment decoding accuracy, CPRNN $h$ (PC-$d_z$), $d_z = 1, 2, 3, 5, 8$ & 10 & $0.56$, $0.81$, $0.82$, $0.85$, $0.88$ & -- & -- & -- \\
S9 & $\alpha$ decoding from the step-1 embedding (training agents), $d_z = 8$ vs $d_z = 1$ (not shown) & 10 & $R^2 = 0.47 \pm 0.02$ vs $0.48 \pm 0.01$ & -- & -- & -- \\
S9d & macro-AUC, DIVA $z$, $d_z = 1$ (100 seeds per architecture, 1,000 training-set resamples; chance $0.5$) & 101 & $\mathrm{AUC} = 0.607 \pm 0.026$ & -- & $[0.542, 0.636]$ & -- \\
S9d & macro-AUC, RNN $h$ (PC-1), $d_z = 1$ & 101 & $\mathrm{AUC} = 0.607 \pm 0.024$ & -- & $[0.556, 0.635]$ & -- \\
S9d & macro-AUC, DIVA $z$, $d_z = 2$ & 101 & $\mathrm{AUC} = 0.600 \pm 0.022$ & -- & $[0.553, 0.630]$ & -- \\
S9d & macro-AUC, RNN $h$ (PC-2), $d_z = 2$ & 101 & $\mathrm{AUC} = 0.592 \pm 0.024$ & -- & $[0.542, 0.623]$ & -- \\
S9d & macro-AUC, DIVA $z$, $d_z = 3$ & 101 & $\mathrm{AUC} = 0.604 \pm 0.022$ & -- & $[0.555, 0.636]$ & -- \\
S9d & macro-AUC, RNN $h$ (PC-3), $d_z = 3$ & 101 & $\mathrm{AUC} = 0.588 \pm 0.024$ & -- & $[0.535, 0.621]$ & -- \\
S9d & macro-AUC, DIVA $z$, $d_z = 5$ & 101 & $\mathrm{AUC} = 0.611 \pm 0.026$ & -- & $[0.554, 0.650]$ & -- \\
S9d & macro-AUC, RNN $h$ (PC-5), $d_z = 5$ & 101 & $\mathrm{AUC} = 0.585 \pm 0.024$ & -- & $[0.533, 0.620]$ & -- \\
S9d & macro-AUC, DIVA $z$, $d_z = 8$ & 101 & $\mathrm{AUC} = 0.647 \pm 0.022$ & -- & $[0.595, 0.678]$ & -- \\
S9d & macro-AUC, RNN $h$ (PC-8), $d_z = 8$ & 101 & $\mathrm{AUC} = 0.586 \pm 0.024$ & -- & $[0.532, 0.620]$ & -- \\
S9d & macro-AUC, DIVA $z$, $d_z = 10$ & 101 & $\mathrm{AUC} = 0.649 \pm 0.022$ & -- & $[0.595, 0.682]$ & -- \\
S9d & macro-AUC, RNN $h$ (PC-10), $d_z = 10$ & 101 & $\mathrm{AUC} = 0.586 \pm 0.024$ & -- & $[0.532, 0.620]$ & -- \\
S9d & macro-AUC, DIVA $z$, $d_z = 12$ & 101 & $\mathrm{AUC} = 0.628 \pm 0.025$ & -- & $[0.571, 0.666]$ & -- \\
S9d & macro-AUC, RNN $h$ (PC-12), $d_z = 12$ & 101 & $\mathrm{AUC} = 0.585 \pm 0.024$ & -- & $[0.532, 0.620]$ & -- \\
S9d & $\Delta$AUC, DIVA $-$ RNN $h$, $d_z = 1$ (paired resamples) & 101 & $\Delta = 0.000 \pm 0.016$; $P(\Delta>0) = 0.51$ & -- & $[-0.032, 0.033]$ & -- \\
S9d & same, $d_z = 2$ & 101 & $\Delta = 0.008 \pm 0.020$; $P(\Delta>0) = 0.66$ & -- & $[-0.026, 0.050]$ & -- \\
S9d & same, $d_z = 3$ & 101 & $\Delta = 0.017 \pm 0.023$; $P(\Delta>0) = 0.79$ & -- & $[-0.032, 0.062]$ & -- \\
S9d & same, $d_z = 5$ & 101 & $\Delta = 0.026 \pm 0.027$; $P(\Delta>0) = 0.84$ & -- & $[-0.029, 0.079]$ & -- \\
S9d & same, $d_z = 8$ & 101 & $\Delta = 0.061 \pm 0.026$; $P(\Delta>0) = 0.99$ & -- & $[0.010, 0.113]$ & -- \\
S9d & same, $d_z = 10$ & 101 & $\Delta = 0.063 \pm 0.027$; $P(\Delta>0) = 0.99$ & -- & $[0.010, 0.114]$ & -- \\
S9d & same, $d_z = 12$ & 101 & $\Delta = 0.043 \pm 0.028$; $P(\Delta>0) = 0.94$ & -- & $[-0.012, 0.098]$ & -- \\
S9d & one-vs-rest AUC depression, DIVA $z$, $d_z = 8$ & 101 & $\mathrm{AUC} = 0.580 \pm 0.041$ & -- & $[0.471, 0.637]$ & -- \\
S9d & one-vs-rest AUC depression, RNN $h$ (PC-8), $d_z = 8$ & 101 & $\mathrm{AUC} = 0.423 \pm 0.061$ & -- & $[0.284, 0.506]$ & -- \\
S9d & $\Delta$AUC depression (one-vs-rest), DIVA $-$ RNN $h$, $d_z = 8$ & 101 & $\Delta = 0.157 \pm 0.065$; $P(\Delta>0) = 0.995$ & -- & $[0.042, 0.299]$ & -- \\
S9d & one-vs-rest AUC depression, DIVA $z$, $d_z = 10$ & 101 & $\mathrm{AUC} = 0.582 \pm 0.043$ & -- & $[0.471, 0.644]$ & -- \\
S9d & one-vs-rest AUC depression, RNN $h$ (PC-10), $d_z = 10$ & 101 & $\mathrm{AUC} = 0.423 \pm 0.061$ & -- & $[0.285, 0.506]$ & -- \\
S9d & $\Delta$AUC depression (one-vs-rest), DIVA $-$ RNN $h$, $d_z = 10$ & 101 & $\Delta = 0.159 \pm 0.065$; $P(\Delta>0) = 0.995$ & -- & $[0.038, 0.294]$ & -- \\
S9e & LOO $R^2$ working memory (composite), DIVA, $d_z = 1$ & 175 & $R^2 = 0.110 \pm 0.015$ & $\le 0.0001$ & -- & $4.4\times10^{3}$ \\
S9e & same, $d_z = 2$ & 175 & $R^2 = 0.104 \pm 0.017$ & $\le 0.0001$ & -- & $2.2\times10^{3}$ \\
S9e & same, $d_z = 3$ & 175 & $R^2 = 0.119 \pm 0.020$ & $\le 0.0001$ & -- & $9.4\times10^{3}$ \\
S9e & same, $d_z = 5$ & 175 & $R^2 = 0.104 \pm 0.023$ & $\le 0.0001$ & -- & $2.4\times10^{3}$ \\
S9e & same, $d_z = 8$ & 175 & $R^2 = 0.107 \pm 0.025$ & $\le 0.0001$ & -- & $3.2\times10^{3}$ \\
S9e & same, $d_z = 10$ & 175 & $R^2 = 0.091 \pm 0.024$ & $\le 0.0001$ & -- & $685$ \\
S9e & same, $d_z = 12$ & 175 & $R^2 = 0.125 \pm 0.025$ & $\le 0.0001$ & -- & $2.4\times10^{4}$ \\
S9e & same, $d_z = 15$ & 175 & $R^2 = 0.102 \pm 0.023$ & $\le 0.0001$ & -- & $2.0\times10^{3}$ \\
S9e & LOO $R^2$ working memory (composite), RNN (PC-$d_z$), $d_z = 1$ & 175 & $R^2 = -0.003 \pm 0.015$ & $0.321$ & -- & -- \\
S9e & same, $d_z = 2$ & 175 & $R^2 = 0.003 \pm 0.017$ & $0.184$ & -- & $0.23$ \\
S9e & same, $d_z = 3$ & 175 & $R^2 = 0.026 \pm 0.018$ & $0.016$ & -- & $2.02$ \\
S9e & same, $d_z = 5$ & 175 & $R^2 = 0.051 \pm 0.021$ & $<0.001$ & -- & $24.6$ \\
S9e & same, $d_z = 8$ & 175 & $R^2 = 0.079 \pm 0.024$ & $\le 0.0001$ & -- & $339$ \\
S9e & same, $d_z = 10$ & 175 & $R^2 = 0.090 \pm 0.028$ & $\le 0.0001$ & -- & $760$ \\
S9e & same, $d_z = 12$ & 175 & $R^2 = 0.082 \pm 0.028$ & $\le 0.0001$ & -- & $312$ \\
S9e & same, $d_z = 15$ (full hidden state) & 175 & $R^2 = 0.091 \pm 0.032$ & $\le 0.0001$ & -- & $722$ \\
S9f & $r$(PC1, working memory composite), $d_z = 1$ & 177 & $r = -0.36$ & $<0.001$ & -- & $2.0\times10^{4}$ \\
S9f & same, $d_z = 2$ & 177 & $r = -0.35$ & $<0.001$ & -- & $7.7\times10^{3}$ \\
S9f & same, $d_z = 3$ & 177 & $r = -0.38$ & $<0.001$ & -- & $7.0\times10^{4}$ \\
S9f & same, $d_z = 5$ & 177 & $r = -0.31$ & $<0.001$ & -- & $770$ \\
S9f & same, $d_z = 8$ & 177 & $r = -0.34$ & $<0.001$ & -- & $4.8\times10^{3}$ \\
S9f & $r$(PC1, switch rate), $d_z = 1$ & 238 & $r = 0.77$ & $<0.001$ & -- & $5.0\times10^{43}$ \\
S9f & same, $d_z = 2$ & 238 & $r = 0.48$ & $<0.001$ & -- & $2.0\times10^{12}$ \\
S9f & same, $d_z = 3$ & 238 & $r = 0.51$ & $<0.001$ & -- & $1.2\times10^{14}$ \\
S9f & same, $d_z = 5$ & 238 & $r = 0.24$ & $<0.001$ & -- & $72.6$ \\
S9f & same, $d_z = 8$ & 238 & $r = 0.28$ & $<0.001$ & -- & $1.3\times10^{3}$ \\
\midrule
\multicolumn{7}{l}{\textit{Section~\ref{sec:dz_ablation}, choice of the latent dimensionality: held-out NLL (Fig.~S10)}}\\
S10a & DIVA $-$ RNN, simulated, $d_z = 1$ (99.6 vs 99.9) & 10 & $t(9) = -2.26$ & $0.050$ & $[-0.56, 0.00]$ & $1.75$ \\
S10a & same, $d_z = 2$ (99.6 vs 99.9) & 10 & $t(9) = -2.16$ & $0.059$ & $[-0.57, 0.01]$ & $1.55$ \\
S10a & same, $d_z = 3$ (99.8 vs 99.9) & 10 & $t(9) = -0.46$ & $0.654$ & $[-0.39, 0.26]$ & $0.34$ \\
S10a & same, $d_z = 5$ (99.9 vs 99.9) & 10 & $t(9) = -0.05$ & $0.962$ & $[-0.31, 0.29]$ & $0.31$ \\
S10a & same, $d_z = 8$ (100.7 vs 99.9) & 10 & $t(9) = 4.55$ & $0.001$ & $[0.42, 1.25]$ & $31.1$ \\
S10a & DIVA $d_z = 2$ $-$ DIVA $d_z = 1$ (published) & 10 & $t(9) = 0.06$ & $0.955$ & $[-0.09, 0.09]$ & $0.31$ \\
S10a & DIVA $d_z = 3$ $-$ DIVA $d_z = 1$ & 10 & $t(9) = 4.19$ & $0.002$ & $[0.10, 0.33]$ & $20.2$ \\
S10a & DIVA $d_z = 5$ $-$ DIVA $d_z = 1$ & 10 & $t(9) = 5.60$ & $<0.001$ & $[0.16, 0.39]$ & $103$ \\
S10a & DIVA $d_z = 8$ $-$ DIVA $d_z = 1$ & 10 & $t(9) = 13.38$ & $<0.001$ & $[0.93, 1.31]$ & $4.4\times10^{4}$ \\
S10b & DIVA $d_z = 1$ $-$ DIVA $d_z = 8$ (published), Dezfouli et al. & 101 & $t(100) = -6.63$ & $<0.001$ & $[-0.017, -0.009]$ & $6.0\times10^{6}$ \\
S10b & DIVA $d_z = 2$ $-$ DIVA $d_z = 8$ & 101 & $t(100) = -5.92$ & $<0.001$ & $[-0.015, -0.007]$ & $2.6\times10^{5}$ \\
S10b & DIVA $d_z = 3$ $-$ DIVA $d_z = 8$ & 101 & $t(100) = -7.24$ & $<0.001$ & $[-0.020, -0.012]$ & $1.0\times10^{8}$ \\
S10b & DIVA $d_z = 5$ $-$ DIVA $d_z = 8$ & 101 & $t(100) = -5.20$ & $<0.001$ & $[-0.014, -0.006]$ & $1.3\times10^{4}$ \\
S10b & DIVA $d_z = 10$ $-$ DIVA $d_z = 8$ & 101 & $t(100) = 0.75$ & $0.453$ & $[-0.003, 0.006]$ & $0.15$ \\
S10b & DIVA $d_z = 12$ $-$ DIVA $d_z = 8$ & 101 & $t(100) = 3.51$ & $<0.001$ & $[0.002, 0.008]$ & $32.1$ \\
S10b & DIVA $-$ best hier., $d_z = 1$ & 101 & $t(100) = -4.55$ & $<0.001$ & $[-0.065, -0.025]$ & $1.1\times10^{3}$ \\
S10b & DIVA $-$ best hier., $d_z = 2$ & 101 & $t(100) = -4.18$ & $<0.001$ & $[-0.064, -0.023]$ & $287$ \\
S10b & DIVA $-$ best hier., $d_z = 3$ & 101 & $t(100) = -4.80$ & $<0.001$ & $[-0.068, -0.028]$ & $2.7\times10^{3}$ \\
S10b & DIVA $-$ best hier., $d_z = 5$ & 101 & $t(100) = -4.23$ & $<0.001$ & $[-0.062, -0.023]$ & $336$ \\
S10b & DIVA $-$ best hier., $d_z = 8$ & 101 & $t(100) = -3.11$ & $0.002$ & $[-0.052, -0.012]$ & $9.97$ \\
S10b & DIVA $-$ best hier., $d_z = 10$ & 101 & $t(100) = -2.91$ & $0.004$ & $[-0.051, -0.010]$ & $5.84$ \\
S10b & DIVA $-$ best hier., $d_z = 12$ & 101 & $t(100) = -2.66$ & $0.009$ & $[-0.047, -0.007]$ & $3.10$ \\
S10b & DIVA $-$ CPRNN, every $d_z$ & 101 & $t(100) \le -8.48$ & $<0.001$ & -- & $\ge 3.6\times10^{10}$ \\
S10b & RNN $-$ DIVA, every $d_z$ & 101 & $t(100) \le -7.09$ & $<0.001$ & -- & $\ge 4.7\times10^{7}$ \\
S10c & DIVA $d_z = 1$ $-$ DIVA $d_z = 3$ (published), multi-task & 238 & $t(237) = -12.21$ & $<0.001$ & $[-0.011, -0.008]$ & $5.5\times10^{23}$ \\
S10c & DIVA $d_z = 2$ $-$ DIVA $d_z = 3$ & 238 & $t(237) = -0.56$ & $0.579$ & $[-0.002, 0.001]$ & $0.085$ \\
S10c & DIVA $d_z = 5$ $-$ DIVA $d_z = 3$ & 238 & $t(237) = 11.09$ & $<0.001$ & $[0.007, 0.010]$ & $1.4\times10^{20}$ \\
S10c & DIVA $d_z = 8$ $-$ DIVA $d_z = 3$ & 238 & $t(237) = 17.43$ & $<0.001$ & $[0.016, 0.020]$ & $8.8\times10^{40}$ \\
S10c & DIVA $-$ best hier., every $d_z$ & 238 & $t(237) \le -7.78$ & $<0.001$ & -- & $\ge 2.8\times10^{10}$ \\
S10c & DIVA $-$ CPRNN, every $d_z$ & 238 & $t(237) \le -9.35$ & $<0.001$ & -- & $\ge 7.2\times10^{14}$ \\
S10c & RNN $-$ DIVA, every $d_z$ & 238 & $t(237) \le -18.46$ & $<0.001$ & -- & $\ge 2.1\times10^{44}$ \\
\end{longtable}
\endgroup

\clearpage
\bibliography{references}